\documentclass[10pt,twocolumn,letterpaper]{article}

\usepackage[pagenumbers]{cvpr} 

\definecolor{cvprblue}{rgb}{0.21,0.49,0.74}
\usepackage[pagebackref,breaklinks,colorlinks,allcolors=cvprblue]{hyperref}
\usepackage{makecell}
\usepackage{xcolor}
\usepackage{float}
\usepackage[skins,breakable]{tcolorbox}
\usepackage{cuted}   
\usepackage{caption} 
\usepackage{multirow}
\usepackage{tabularx}
\usepackage{wrapfig}
\def\confName{CVPR}
\def\confYear{2027}

\title{SEE-Attn: Simple, Effective, and Efficient Attention \\
for MiniMax-H3 Video Generation}

\author{%
  Yunfeng Wu\textsuperscript{1,2}\quad
  Liwei Xu\textsuperscript{1}\quad
  Jun Sun\textsuperscript{3}\quad
  Liang Dong\textsuperscript{4}\quad
  Jinxi Li\textsuperscript{5}\\[2pt]
  Zijun Huang\textsuperscript{6}\quad
  Junyu Yu\textsuperscript{5}\quad
  Jing Wang\textsuperscript{5}\quad
  Lan Wangli\textsuperscript{5}\quad
  Songhua Liu\textsuperscript{1,}\setcounter{footnote}{1}%
  \thanks{Corresponding author (\texttt{liusonghua@sjtu.edu.cn}).}\\[4pt]
  {\normalfont\small
    \textsuperscript{1}\,School of Artificial Intelligence, Shanghai Jiao Tong University\qquad
    \textsuperscript{2}\,The University of Hong Kong}\\
  {\normalfont\small
    \textsuperscript{3}\,Nanjing University\qquad
    \textsuperscript{4}\,Carnegie Mellon University}\\
  {\normalfont\small
    \textsuperscript{5}\,Huawei Technologies Ltd.\qquad
    \textsuperscript{6}\,University of Southern California}%
}
\hypersetup{pdfauthor={Yunfeng Wu, Liwei Xu, Jun Sun, Liang Dong, Jinxi Li, Zijun Huang, Junyu Yu, Jing Wang, Lan Wangli, Songhua Liu}}

\begin{document}
\maketitle

\vspace{-0.5cm}

\begin{strip}
    \centering
    \includegraphics[width=\textwidth]{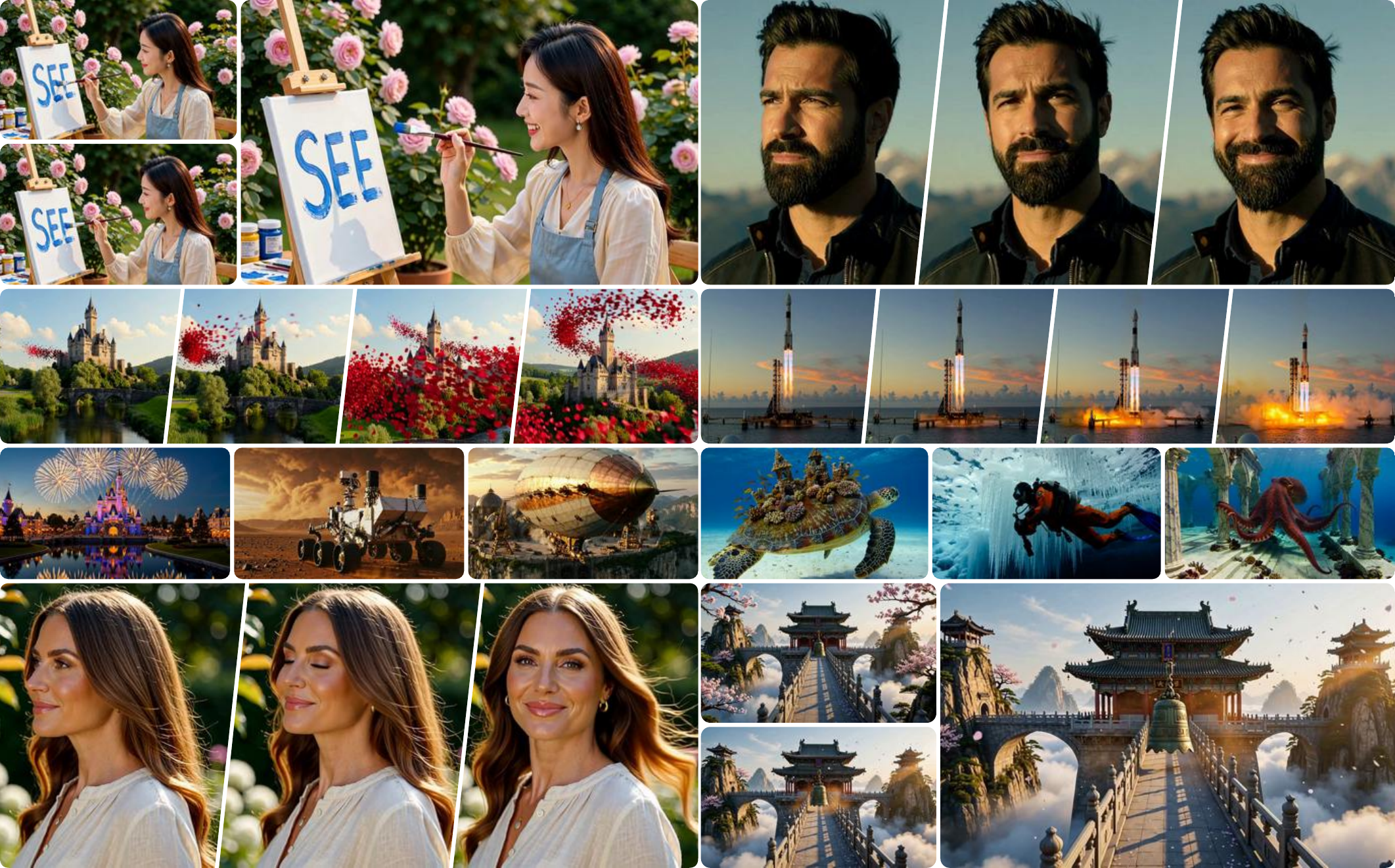}

    \captionsetup{hypcap=false}
        \vspace{-0.2cm}
    \captionof{figure}{
    Visually appealing text-to-video results generated by our \textbf{See-Attn}. The examples cover
    a diverse range of scenes, including close-up portraits, large motions,
    science-fiction effects, and landscapes. 
    }
        \vspace{-0.1cm}
    \label{fig:teaser}
    \captionsetup{hypcap=true}
\end{strip}

\vspace{-0.7cm}

\begin{abstract}

Video diffusion models (VDMs) have achieved remarkable progress
in generating high-quality videos, but the quadratic cost of
attention over long spatiotemporal sequences limits inference
efficiency. Sparse attention methods reduce this cost by skipping
less important interactions; yet, their efficient implementations
often rely on specialized kernels that require adaptation across
hardware backends. 
To address these challenges, we propose in this paper an attention mechanism termed SEE-Attn. At the core of SEE-Attn lies a dedicated linear and sparse attention mechanism that can be implemented using only regular matrix operations and the standard attention interface. 
Specifically, we introduce a power-enhanced feature
mapping for the linear attention branch, which, according to our theoretical analysis, increases the relative contribution of stronger positive feature interactions to query–key similarity. Moreover, we retain sparse within-window interactions to compute exact attention in important local spatiotemporal regions. 
Since different attention heads exhibit different spatial and temporal sensitivities based on our observation, we assign them to spatial and temporal groups, each with a tailored window partitioning strategy. To mitigate grid artifacts, we further design a block-wise window shift schedule for the temporal heads that diversifies cross-window interactions while keeping the implementation simple without relying on backend-specific kernel optimization. 
Experiments demonstrate that SEE-Attn outperforms recent state-of-the-art methods in overall generation quality and achieves the lowest single-block latency on various hardware backends including NVIDIA A100 GPUs and Ascend 910B3 NPUs. 
Codes will be available. 




\end{abstract}

\section{Introduction}
\label{sec:intro}


Video diffusion models (VDMs) have made substantial progress in
generating high-quality videos with coherent visual content and
motion~\cite{kong2024hunyuanvideo,wu2025hunyuanvideo15,
wan2025wan,yang2025cogvideox,hacohen2024ltxvideo,
zheng2025opensora2,wu2025freeswimrevisitingslidingwindowattention,wu2026vibeultrahighresolutionvideosynthesis}. MiniMax-H3~\cite{minimax2026h3} further
demonstrates strong joint audio-video generation capabilities.
However, generating long, high-resolution videos requires
processing extensive sequences of spatiotemporal tokens, making
attention computationally expensive due to its quadratic
complexity.

\begin{figure}[t]
    \centering
    \includegraphics[width=\linewidth]{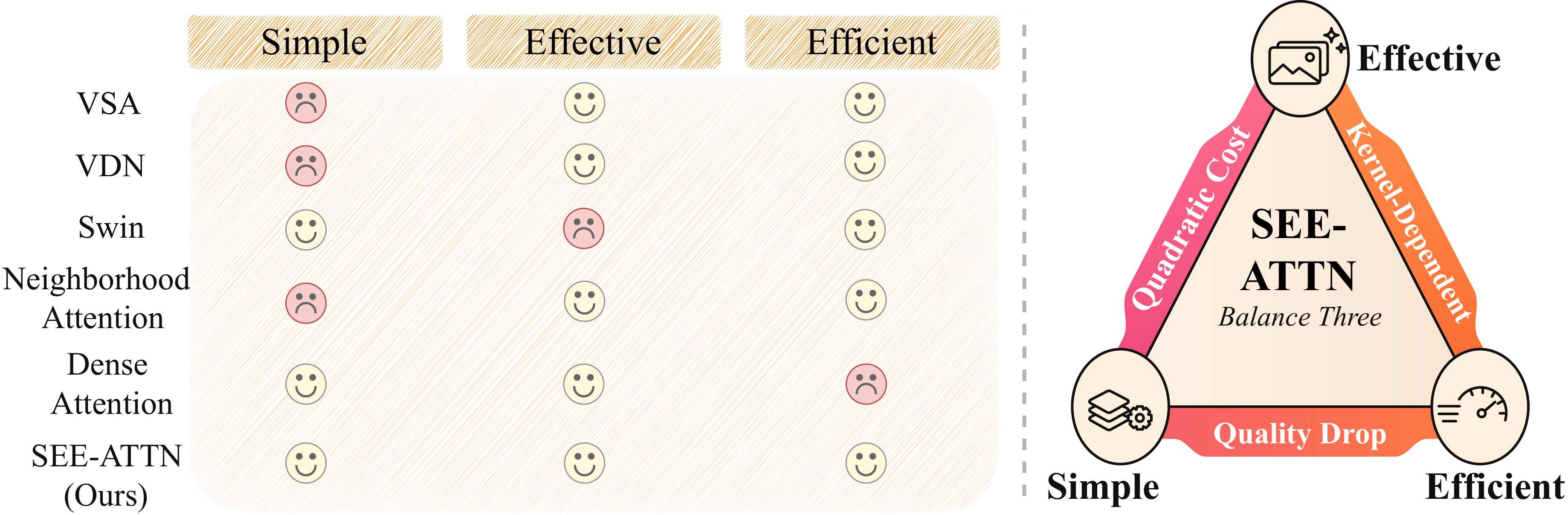}
    \vspace{-0.3cm}
\caption{
     Comparison of attention designs\textbf{ (Left)}. SEE-Attn aims
    to balance simplicity, effectiveness, and efficiency \textbf{(Right)}.
}
    \label{fig:design}
    \vspace{-0.6cm}
\end{figure}

To reduce the cost of dense attention, Sparse attention
methods~\cite{svg2025,yang2025svg2,li2025radial,vsa2025,han2026veda,zhang2025sta,attentionsurgery2026}
exploit redundancy in video sequences and skip less important
interactions. For example, VSA~\cite{vsa2025} dynamically
selects important KV blocks for fine-grained attention, while a
gated coarse branch aggregates information from the remaining
tokens. Video DeltaNet~\cite{xi2026videodeltanet} combines local
softmax attention with bidirectional linear memory, whose
frame-wise updates involve matrix inversion. Their high-performance implementations often rely on specialized kernel optimizations. Window-based attention, such as Swin~\cite{liu2021swin}, offers
a simpler implementation, although its local windows limit
direct long-range interactions. Neighborhood attention
~\cite{hassani2023neighborhood} extends local interactions
through sliding neighborhoods but also benefits from specialized
kernels. Thus, balancing implementation simplicity, generation quality,
and computational efficiency remains challenging, as illustrated
in Fig.~\ref{fig:design} (Left).

To address these challenges, we introduce \textbf{SEE-Attn}, a
simple, effective, and efficient attention mechanism for
MiniMax-H3~\cite{minimax2026h3} video generation. As illustrated
in Fig.~\ref{fig:design} (right), SEE-Attn is designed to
balance these three goals. It builds on regular matrix
operations and standard attention interfaces, avoiding dedicated
sparse attention kernels and facilitating adaptation across
hardware backends.

Specifically, we introduce a power-enhanced feature
mapping for the linear attention branch, applying a
squared ReLU mapping to queries and keys. This increases
the relative contribution of stronger positive feature
interactions to query-key similarity, emphasizing
dominant responses to enhance fine details. Complementing
this branch, we retain exact attention within selected
local spatiotemporal windows to preserve fine-grained
token interactions. Together, the two branches capture
broader contextual information and important local
dependencies, respectively.

Our observations show that attention heads exhibit different
spatial and temporal sensitivities. We therefore divide them
into spatial and temporal groups, each with a tailored window
partitioning strategy. Spatial heads attend to the full spatial
extent within a local temporal neighborhood, while temporal
heads attend across all frames within local spatial windows.
To mitigate boundary discontinuities and grid-like artifacts
caused by fixed spatial windows, we introduce a block-wise
cyclic shift schedule for temporal heads. This enables
cross-window interactions across layers while keeping the
implementation simple and avoiding backend-specific kernels.

We conduct extensive experiments against MiniMax-H3
~\cite{minimax2026h3}, VSA~\cite{zhang2025vsa}, Sol-H3~\cite{li2026solh3} and VDN~\cite{xi2026videodeltanet}. As shown in
Fig.~\ref{fig:teaser}, our method generates videos with strong
semantic coherence and fine-grained visual details. On
VBench~\cite{huang2024vbench}, our method outperforms recent state-of-the-art methods in overall generation quality and achieves the lowest single-block latency on various hardware backends including NVIDIA A100 GPUs and Ascend 910B3 NPUs. 

Our contributions are summarized as follows:
\begin{itemize}
    \item Conceptually, we delve into a simple, effective, and efficient
    attention framework tailored to MiniMax-H3~\cite{minimax2026h3}, which is designed to facilitate deployment across
    hardware backends without dedicated kernels.

    \item Technically, we introduce Power-Enhanced Linear Attention,
    whose core aggregation requires only two matrix multiplications
    and emphasizes stronger responses. We further design Progressively Shifted Spatiotemporal Attention with Cyclic Window Shifting, which can be achieved using standard dense attention operations.

    \item Experimentally, extensive results show that our framework
    outperforms recent state-of-the-art baselines in video generation
    quality. Its use of widely supported operations also facilitates
    adaptation across different hardware backends.
\end{itemize}

\section{Related Work}

\subsection{Video Diffusion Models}

Recent progress in video generation has been driven by large-scale
generative models, including the CogVideo
family~\cite{hong2022cogvideo,yang2025cogvideox},
HunyuanVideo~\cite{kong2024hunyuanvideo,wu2025hunyuanvideo15},
Wan~\cite{wan2025wan}, LongCat-Video~\cite{longcat2025},
SANA-Video~\cite{chen2025sanavideo},
Cosmos~3~\cite{nvidia2026cosmos3}, and
JoyAI-Echo~\cite{joy2026echo}. Meanwhile,
MiniMax-H3~\cite{minimax2026h3} extends video generation
to the joint modeling of video and audio. These models have advanced
the generation of visually detailed and temporally coherent
videos, with recent approaches increasingly adopting diffusion
transformers to model dependencies across space and time.

As video resolution and duration increase, the number of
spatiotemporal tokens grows substantially, making attention
computation a major challenge for training and inference.
This has motivated the exploration of efficient attention
mechanisms in video generation. In this work, we
use MiniMax-H3~\cite{minimax2026h3} as the backbone and investigate a simple, effective, and efficient attention for its long spatiotemporal sequences.

\subsection{Efficient Attention for Video Diffusion}

To reduce attention costs in video diffusion models, prior work
has explored window-based, sparse, linear, and hybrid attention.
Window-based methods such as Swin Transformer~\cite{liu2021swin}
enable cross-window interactions through shifted windows. Sparse
methods exploit spatiotemporal redundancy by computing attention
over selected tokens or blocks. For example, Sparse VideoGen
~\cite{svg2025} identifies spatial and temporal sparsity patterns,
VSA~\cite{vsa2025} introduces trainable block-sparse attention,
and Veda~\cite{han2026veda} distills full-attention patterns to
guide sparse tile selection. Their efficient implementations
often use specialized kernels that may require adaptation across
hardware backends.

Linear and hybrid attention provide another approach to
long-sequence modeling. SANA-Video~\cite{chen2025sanavideo} uses
linear attention for efficient video generation, while Video
DeltaNet~\cite{xi2026videodeltanet} combines local softmax
attention with bidirectional recurrent linear memory.
SLA~\cite{zhang2025sla,zhang2026sla2} combines sparse and linear attention
according to interaction importance, both rely on specialized
GPU kernels for efficient execution. Our method combines head-specific local softmax attention with
complementary linear aggregation, using dense attention and
matrix operations without a dedicated sparse attention kernel.
\vspace{-0.2cm}
\section{Method}
\label{sec:method}

\subsection{Preliminaries of Linear Attention}
\label{sec:preliminaries}

Standard softmax attention computes pairwise interactions
between queries and keys, resulting in quadratic complexity
with respect to the sequence length. Linear attention replaces
the softmax similarity with a decomposable kernel defined by a
nonnegative feature map $\phi(\cdot)$. Its output is
\begin{equation}
    \operatorname{LinAttn}(Q,K,V)
    =
    \frac{
        \phi(Q)\bigl(\phi(K)^\top V\bigr)
    }{
        \max\!\left(
            \phi(Q)\bigl(\phi(K)^\top\mathbf{1}\bigr),
            \epsilon
        \right)
    },
    \label{eq:linear_attention}
\end{equation}
where the maximum is applied element-wise and
$\epsilon=10^{-15}$ ensures numerical stability. By computing
$\phi(K)^\top V$ first, linear attention avoids constructing
the pairwise attention matrix and scales linearly with sequence
length for fixed feature dimensions. The choice of $\phi$
determines the resulting similarity kernel and its information
selection behavior.

\begin{figure*}[t]
    \centering
    \includegraphics[width=\textwidth]{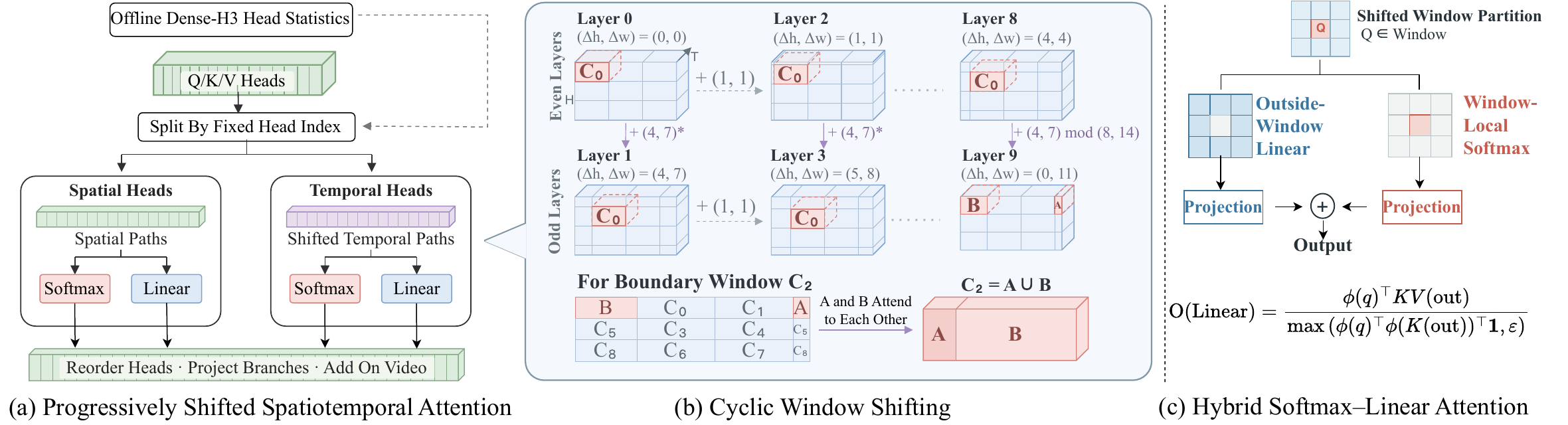}
    \vspace{-0.4cm}
    \caption{
        Overview of our designed attention.
        (a) Attention heads are divided into spatial and temporal
        groups using offline statistics from dense MiniMax-H3~\cite{minimax2026h3}.
        Each group combines a local softmax branch with a linear
        attention branch.
        (b) Spatial windows of temporal heads are progressively
        shifted across layers. Cyclic shifting allows locations
        across window boundaries to interact within the same
        window.
        (c) For each window, softmax attention computes local
        interactions, while linear attention aggregates
        information outside the window by subtracting local
        statistics from global statistics. The two branch outputs
        are projected and combined.
    }
    \label{fig:methods}
        \vspace{-0.4cm}
\end{figure*}


\subsection{Power-Enhanced Linear Attention}
\label{sec:power_linear_attention}

Linear attention reduces long-sequence modeling costs by
factorizing similarities through feature maps.
Building on the ReLU mapping used in SANA~\cite{xie2025sana}
and prior work on power-based feature maps~\cite{meng2025polaformer},
we introduce Power-Enhanced Linear Attention (PLA) to
encourage more selective information aggregation.

\vspace{-0.2cm}

\paragraph{Squared feature mapping.}
PLA applies an element-wise square to the ReLU features
of queries and keys:
\begin{equation}
    \phi_{\mathrm{ReLU}}(x)=\operatorname{ReLU}(x),
    \qquad
    \phi(x)=\operatorname{ReLU}(x)^2.
    \label{eq:feature_map}
\end{equation}
For a query $\mathbf q$ and a key $\mathbf k$, let
$r_c=\operatorname{ReLU}(q_c)\operatorname{ReLU}(k_c)$
denote their nonnegative interaction in channel $c$.
The corresponding kernels are
\begin{equation}
    \begin{aligned}
        \kappa_{\mathrm{ReLU}}(\mathbf q,\mathbf k)
        &=\sum_c r_c,\\
        \kappa_{\mathrm{PLA}}(\mathbf q,\mathbf k)
        &=\phi(\mathbf q)^\top\phi(\mathbf k)
        =\sum_c r_c^2.
    \end{aligned}
    \label{eq:power_kernel}
\end{equation}
For $r_i>r_j>0$, squaring increases the contribution
ratio from $r_i/r_j$ to $(r_i/r_j)^2$, giving stronger
positive interactions greater relative weight in
query--key similarity.

\vspace{-0.2cm}

\paragraph{Complementary linear aggregation.}
PLA aggregates video information outside the region
handled by the local softmax branch.
Let $\mathcal V$ denote the set of video token indices
and $\mathcal L_i\subseteq\mathcal V$ the local softmax
region for query $\mathbf q_i$.
For any $\mathcal A\subseteq\mathcal V$, define the
key--value and key statistics as
\begin{equation}
    \mathbf S_{\mathcal A}
    =
    \sum_{j\in\mathcal A}
    \phi(\mathbf k_j)\mathbf v_j^\top,
    \qquad
    \mathbf z_{\mathcal A}
    =
    \sum_{j\in\mathcal A}\phi(\mathbf k_j).
    \label{eq:pla_statistics}
\end{equation}
The global statistics are shared across queries, and
the local region is excluded by subtracting its
statistics before normalization:
\begin{equation}
    \mathbf o_i^{\mathrm{lin}}
    =
    \frac{
        \phi(\mathbf q_i)^\top
        \bigl(
            \mathbf S_{\mathcal V}
            -\mathbf S_{\mathcal L_i}
        \bigr)
    }{
        \max\!\left(
            \phi(\mathbf q_i)^\top
            \bigl(
                \mathbf z_{\mathcal V}
                -\mathbf z_{\mathcal L_i}
            \bigr),
            \epsilon
        \right)
    }.
    \label{eq:masked_linear_attention}
\end{equation}
Here, $\epsilon=10^{-15}$ stabilizes the denominator;
optional text statistics are omitted for clarity.
The statistics and query readouts are computed using
standard matrix multiplications and reductions,
without constructing a pairwise attention mask or
requiring a custom sparse attention kernel.

\subsection{Progressively Shifted Spatiotemporal Attention}
\label{sec:head_aware_attention}



Linear attention scales linearly with sequence length and
efficiently aggregates information across video tokens. However,
important local interactions still require the
pairwise modeling provided by softmax attention. Video tokens exhibit dependencies along both spatial and temporal
dimensions. Our analysis of the pretrained model shows that different
attention heads focus on different local regions, with varying
sensitivity to spatial and temporal interactions. We therefore
divide them into temporal and spatial heads, as illustrated in
Fig.~\ref{fig:methods}(a).

\vspace{-0.2cm}

\paragraph{Temporal heads.}
For heads that are more sensitive to temporal interactions,
we partition the spatial token grid of each frame into nine
non-overlapping windows. For example, a latent grid of
$42\times24$ tokens is divided into nine windows, each
containing $14\times8$ tokens. Tokens within the same spatial
window attend to one another across all temporal chunks. This
design provides exact softmax attention over long temporal
ranges while restricting the spatial extent of each attention
computation. Since attention within each window is computed
using standard dense operations, the design does not require
a dedicated attention kernel.

\vspace{-0.2cm}

\paragraph{Cyclic Window Shifting.}
A fixed spatial partition repeatedly assigns the same locations
to each temporal window, preventing direct softmax interactions
across windows. Even after fine-tuning, this can cause boundary
discontinuities and visible grid-like artifacts. Swin
Transformer~\cite{liu2021swin} addresses a similar issue by
shifting windows across layers. However, we observe that its
alternating fixed shifts can still produce irregular structures
in our setting discussed in Sec.~\ref{sec:ablation}. Inspired by this approach, we introduce Cyclic
Window Shifting (CWS), which progressively changes the spatial
window offsets of temporal heads across layers. This allows
locations in different windows to receive exact softmax
attention in subsequent layers.

Let $H\times W$ be the spatial size of the latent token grid,
and let $h=H/3$ and $w=W/3$ be the height and width of each
window. At layer $l$, the vertical and horizontal offsets are
computed separately as
\begin{equation}
    \begin{aligned}
        \Delta_h^{(l)}
        &=
        \left(
            \left\lfloor \frac{l}{2} \right\rfloor
            +
            (l \bmod 2)
            \left\lfloor \frac{h}{2} \right\rfloor
        \right) \bmod h, \\
        \Delta_w^{(l)}
        &=
        \left(
            \left\lfloor \frac{l}{2} \right\rfloor
            +
            (l \bmod 2)
            \left\lfloor \frac{w}{2} \right\rfloor
        \right) \bmod w.
    \end{aligned}
    \label{eq:window_shift}
\end{equation}
The spatial partition is shifted cyclically by
$(\Delta_h^{(l)}, \Delta_w^{(l)})$. After shifting, boundary
regions that do not form complete windows are regrouped: the
left and right regions in the same row, and the top and bottom
regions in the same column, are combined into attention blocks,
as illustrated in Fig.~\ref{fig:methods}(b). This regrouping enables interactions between locations that
would otherwise lie in separate local regions, while preserving
the number of attention blocks. The latter keeps the block
structure consistent across layers and simplifies scheduling.
After attention, the outputs are mapped back to their original
spatial positions. Together with progressive shifting, this
reduces boundary discontinuities and visible grid-like
artifacts.

\vspace{-0.2cm}

\paragraph{Spatial heads.}
For heads that are more sensitive to spatial interactions, we follow the chunk-based structure of
MiniMax-H3~\cite{minimax2026h3} and partition the video into
chunks of five latent frames. Each video query attends to tokens in its current chunk and the immediately preceding and following
chunks, preserving dense spatial interactions within a limited
temporal neighborhood. We also include the first and last
frames as anchors, together with non-video global tokens, in
the attention context. Queries from anchor frames and global
tokens attend to the full sequence.

For both head groups, the power-enhanced linear branch
aggregates complementary information beyond the local softmax
attention region, as illustrated in Fig.~\ref{fig:methods}(c). The softmax and linear outputs are normalized
separately, processed by their respective gates and projections,
and combined to form the attention output.

Overall, the local branch is expressed as dense attention over
grouped regions, while the complementary linear branch relies
on matrix multiplications and reductions. This formulation
avoids custom sparse attention kernels and can be adapted to
different backends using their supported dense operations.

\vspace{-0.1cm}

\subsection{Temporal and Spaial Head Partitioning.}

We partition the heads using spatiotemporal attention statistics
from pretrained MiniMax-H3~\cite{minimax2026h3}. For each head,
we measure its temporal span, effective temporal coverage,
same-position attention mass, spatial variance along both axes,
and effective spatial coverage. We average these statistics
over calibration prompts and sampled denoising steps, then
standardize each feature across all layer--head pairs.

Denoting the standardized features by $g_{\mathrm{span}}$,
$g_{\mathrm{time}}$, $g_{\mathrm{same}}$, $g_h$, $g_w$, and
$g_{\mathrm{space}}$, respectively, we compute
\begin{equation}
s =
\frac{g_{\mathrm{span}}+g_{\mathrm{time}}-g_{\mathrm{same}}}{3}
-
\frac{g_h+g_w+g_{\mathrm{space}}}{3}.
\label{eq:head_partition}
\end{equation}
Heads with $s\geq 0$ are assigned to the temporal group;
otherwise, they are assigned to the spatial group. This
partition remains fixed during training and inference.

\subsection{Training Objective}
\label{sec:training_objective}

We train the student using flow matching on the training data
and flow distillation from the original
MiniMax-H3~\cite{minimax2026h3}. Given a clean latent $x_0$,
Gaussian noise $\epsilon$, and a timestep $t\in[0,1]$, we
construct the noisy input and its target flow as
\begin{equation}
    x_t = t x_0 + (1-t)\epsilon,
    \qquad
    v_{\mathrm{data}} = x_0-\epsilon.
    \label{eq:noisy_input}
\end{equation}
This linear trajectory moves from noise at $t=0$ to clean data
at $t=1$, with velocity $v_{\mathrm{data}}$.

The student and teacher receive the same $x_t$ and $t$, and
predict flows $v_\theta$ and $v_T$, respectively. The training
objective combines the data and teacher supervision:
\begin{equation}
    \mathcal{L}
    =
    \mathbb{E}_{x_0,\epsilon,t}\!\left[
        \lambda_{\mathrm{FM}}
        \|v_\theta-v_{\mathrm{data}}\|_2^2
        +
        \lambda_{\mathrm{distill}}
        \|v_\theta-\operatorname{sg}(v_T)\|_2^2
    \right],
    \label{eq:training_objective}
\end{equation}
where $\operatorname{sg}(\cdot)$ denotes stop-gradient, and
$\lambda_{\mathrm{FM}}$ and $\lambda_{\mathrm{distill}}$
control the contributions of the two terms. For audio--video
training, we compute the objective for both modalities and sum
their losses.

\vspace{-0.2cm}


\section{Experiments}
\label{sec:experiments}

\subsection{Settings and Implementation Details}
\label{sec:experiment_settings}

We initialize our model from the Stage B weights of
VDN~\cite{xi2026videodeltanet}. We replace its linear attention
branch with Power-Based Linear Attention (PLA) and its softmax
attention branch with Progressively Shifted Spatiotemporal
Attention (PSSA). We then train the model for 2,000 steps on eight Ascend 910B
devices with a global batch size of 8, using rank-64 LoRA
adapters. The training objective combines flow matching on
the training data with flow distillation from the original
MiniMax-H3~\cite{minimax2026h3}. We merge an eight step LoRA~\cite{xi2026videodeltanet} for faster inference.

For training, we use the original MiniMax-H3~\cite{minimax2026h3}
to synthesize a dataset of 5,000 videos at a resolution of
$1344\times768$. The dataset contains both 5-second videos
with 124 frames and 14-second videos with 345 frames. 

\subsection{Main Comparisons}
\label{sec:main_comparisons}

\begin{figure*}[t]
    \centering
    \includegraphics[width=0.9\textwidth]{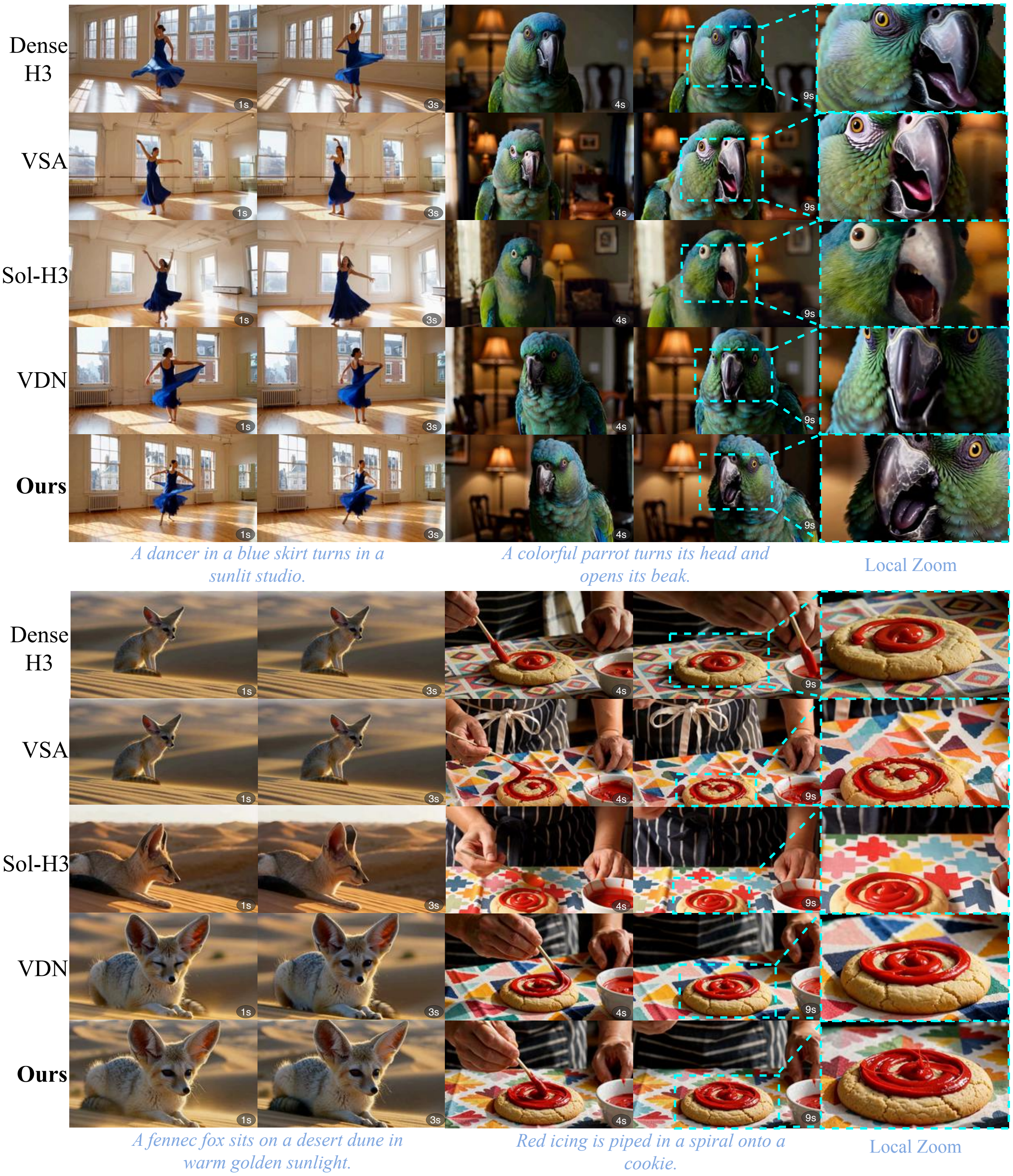}
    \vspace{-0.2cm}
    \caption{
    Qualitative comparison of videos generated by different methods based on
    MiniMax-H3~\cite{minimax2026h3}. Our method generates videos with consistent
    content and smooth motion while preserving fine-grained
    visual details, resulting in improved aesthetic quality.
    }
    \label{fig:Qualitative}
    \vspace{-0.5cm}
\end{figure*}

To evaluate the effectiveness of our framework, we compare it
with four groups of methods:
(1) the original MiniMax-H3~\cite{minimax2026h3};
(2) hardware-oriented acceleration methods, represented by
VSA (FastH3)~\cite{zhang2025vsa};
(3) the coarse-to-fine generation framework
Sol-H3~\cite{li2026solh3}, which also relies on
hardware-specific optimizations; and
(4) hybrid attention methods, represented by Video DeltaNet
(VDN)~\cite{xi2026videodeltanet}, which combines local softmax
attention with a delta-rule-based linear memory. Except for the
original MiniMax-H3, all methods are evaluated using their
corresponding few-step inference configurations.

We evaluate videos at a resolution of $1344 \times 768$ and two
lengths of 124 and 345 frames, using six VBench~\cite{huang2024vbench}
metrics: Subject Consistency, Background Consistency, Motion
Smoothness, Aesthetic Quality, Imaging Quality, and Overall
Consistency. For each metric, we sample 70 prompts and generate
five videos per prompt using different random seeds, resulting in
350 videos per metric for each video length.

\vspace{-0.2cm}
\paragraph{Quantitative Results.}

As shown in Table~\ref{tab:main_comparison}, our method achieves
competitive performance on both 124- and 325-frame videos, even
compared with MiniMax-H3~\cite{minimax2026h3}, VSA
~\cite{zhang2025vsa}, and VDN~\cite{xi2026videodeltanet}. In particular, our method
performs well in subject consistency, which reflects the
preservation of a subject's identity and appearance across
frames; aesthetic quality, which considers visual appeal such as
composition and color harmony; and imaging quality, which
captures distortions such as noise, blur, and overexposure. These
results show that our approach can accelerate video generation
while maintaining temporal consistency, coherent composition,
and rich visual details. It also remains competitive on the
other metrics and achieves the highest overall score.

\begin{table*}[t]
\centering
\footnotesize
\setlength{\tabcolsep}{4pt}
\renewcommand{\arraystretch}{1.2}

\resizebox{\textwidth}{!}{%
\begin{tabular}{c|l|cccccc|c|cc}
\toprule
\makecell[c]{\textbf{Video}\\\textbf{Length}} &
\textbf{Models} &
\makecell[c]{\textbf{Subject}\\\textbf{Consistency}} &
\makecell[c]{\textbf{Background}\\\textbf{Consistency}} &
\makecell[c]{\textbf{Motion}\\\textbf{Smoothness}} &
\makecell[c]{\textbf{Aesthetic}\\\textbf{Quality}} &
\makecell[c]{\textbf{Imaging}\\\textbf{Quality}} &
\makecell[c]{\textbf{Overall}\\\textbf{Consistency}} &
\makecell[c]{\textbf{Overall}\\\textbf{Score}} &
\makecell[c]{\textbf{GPU}\\\textbf{Time} (ms)} &
\makecell[c]{\textbf{NPU}\\\textbf{Time} (ms)} \\
\midrule

\multirow{5}{*}{\makecell[c]{124\\Frames}}
& MiniMax-H3~\cite{minimax2026h3}
    & 93.4\% & \underline{94.0\%} & \textbf{99.1\%}
    & 66.0\% & 70.6\% & 28.5\% & 75.3\%
    & 458.7 & 556.1 \\
& VSA~\cite{zhang2025vsa}
    & 93.2\% & 93.0\% & 98.8\%
    & 64.7\% & 70.1\% & 28.9\% & 74.8\%
    & $342.3^{\textcolor{green!65!black}{1.3\times}}$
    & $468.14^{\textcolor{green!65!black}{1.2\times}}$ \\
& Sol-H3~\cite{li2026solh3}
    & 92.8\% & 93.2\% & 98.8\%
    & 64.4\% & 69.8\% & 28.4\% & 74.6\%
    & -- & -- \\
& VDN~\cite{xi2026videodeltanet}
    & \underline{94.2\%} & \underline{94.0\%} & \underline{99.0\%}
    & \underline{67.3\%} & \underline{70.7\%} & \textbf{30.0\%}
    & \underline{75.9\%}
    & $342.7^{\textcolor{green!65!black}{1.3\times}}$
    & $1330.0^{0.4\times}$ \\
\cmidrule(l){2-11}
& Ours
    & \textbf{95.0\%} & \textbf{94.7\%} & 98.9\%
    & \textbf{67.4\%} & \textbf{72.2\%} & \underline{29.5\%}
    & \textbf{76.3\%}
    & $277.7^{\textcolor{green!65!black}{1.7\times}}$
    & $451.3^{\textcolor{green!65!black}{1.2\times}}$ \\

\midrule

\multirow{5}{*}{\makecell[c]{345\\Frames}}
& MiniMax-H3~\cite{minimax2026h3}
    & \textbf{91.4\%} & 89.6\% & \textbf{99.0\%}
    & 65.5\% & 70.8\% & 29.0\% & 74.2\%
    & 2019.1 & 3358.4 \\
& VSA~\cite{zhang2025vsa}
    & 86.5\% & 86.8\% & 98.7\%
    & 66.4\% & \textbf{72.5\%} & 29.0\% & 73.3\%
    & $959.0^{\textcolor{green!65!black}{2.1\times}}$
    & $2013.0^{\textcolor{green!65!black}{1.7\times}}$ \\
& Sol-H3~\cite{li2026solh3}
    & 90.0\% & 88.0\% & \underline{98.9\%}
    & 64.3\% & 68.3\% & \underline{29.2\%} & 73.1\%
    & -- & -- \\
& VDN~\cite{xi2026videodeltanet}
    & \underline{90.9\%} & \underline{91.5\%} & 98.6\%
    & \underline{67.1\%} & \underline{72.4\%} & 28.8\%
    & \underline{74.9\%}
    & $1009.8^{\textcolor{green!65!black}{2.0\times}}$
    & $3738.5^{0.9\times}$ \\
\cmidrule(l){2-11}
& Ours
    & 90.8\% & \textbf{91.6\%} & 98.6\%
    & \textbf{67.2\%} & \underline{72.4\%} & \textbf{30.1\%}
    & \textbf{75.1\%}
    & $900.0^{\textcolor{green!65!black}{2.2\times}}$
    & $1449.9^{\textcolor{green!65!black}{2.3\times}}$ \\
\bottomrule
\end{tabular}%
}
\vspace{-0.2cm}
\caption{
Quantitative comparison with MiniMax-H3~\cite{minimax2026h3}
and video generation acceleration baselines on
VBench~\cite{huang2024vbench}. The overall score is the
arithmetic mean of the six reported metrics. The best and
second-best scores are shown in bold and underlined,
respectively.
}
\label{tab:main_comparison}
\vspace{-0.2cm}
\end{table*}

\vspace{-0.2cm}
\paragraph{Qualitative Results.}
We compare our method with MiniMax-H3~\cite{minimax2026h3}
and the acceleration baselines VSA~\cite{zhang2025vsa},
Sol-H3~\cite{li2026solh3}, and VDN~\cite{xi2026videodeltanet}
using the same prompts, as shown in Fig.~\ref{fig:Qualitative}.
For the five-second videos, our method produces more vivid
colors, a clearer composition, and coherent motion in the
dancing-woman example. In the desert fox example, it renders
a more cinematic scene with richer details in the fox's fur
and the desert gullies. For the fourteen-second videos, our method captures a coherent
icing process while preserving fine details in the cookies
and icing. In the parrot example, it maintains a consistent
subject structure and renders finer details around the beak,
as shown in the enlarged views.
Overall, our method achieves visual quality comparable to
the original MiniMax-H3~\cite{minimax2026h3}, while producing more visually
appealing results with higher color saturation and richer
details than
VSA~\cite{zhang2025vsa},
Sol-H3~\cite{li2026solh3}, and VDN~\cite{xi2026videodeltanet}

\vspace{-0.2cm}

\paragraph{Efficiency Analysis.}
To evaluate efficiency across hardware backends, we benchmark
a single Transformer block on an NVIDIA A100 GPU and an Ascend
910B3 NPU, using inputs corresponding to videos at
$1344\times768$ resolution with 124 or 345 frames. Since the
models may use different numbers of sampling steps, we report
per-block latency to compare their computational efficiency
without the influence of different few-step sampling.

As shown in Tab.~\ref{tab:main_comparison}, we compare our
method with MiniMax-H3~\cite{minimax2026h3} and the
full-resolution acceleration baselines VSA~\cite{zhang2025vsa}
and VDN~\cite{xi2026videodeltanet}. On the GPU, we use the optimized kernels provided by VSA
and VDN. On the NPU, we adapt both methods using standard
PyTorch operations while preserving their inference logic.

Without a dedicated sparse attention kernel, our method achieves
the lowest per-block latency among the measured configurations
on both backends. Compared with MiniMax-H3~\cite{minimax2026h3}, it achieves speedups
of \textit{$1.7\times$} and \textit{$2.2\times$} on the GPU,
and \textit{$1.2\times$} and \textit{$2.3\times$} on the NPU,
for 124 and 345 frames, respectively.

\vspace{-0.2cm}
\subsection{User Study}

\begin{figure}[t]
    \centering
    \includegraphics[width=\linewidth]{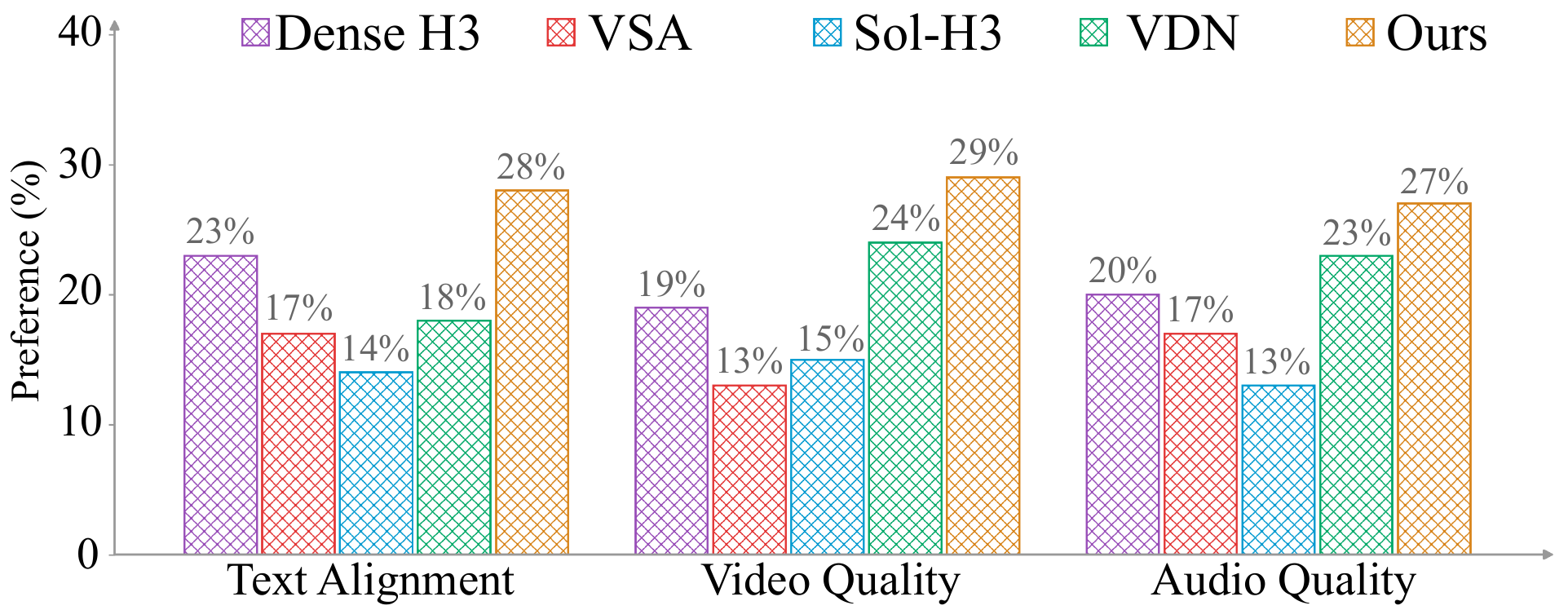}
    \vspace{-0.4cm}
\caption{Preferences across five methods and three criteria: Text Alignment, Video Quality, Audio Quality.}
    \label{fig:User}
\vspace{-0.3cm}
\end{figure}

To further evaluate subjective generation quality, particularly
audio quality, we conduct a user study comparing five methods,
including ours and the MiniMax-H3~\cite{minimax2026h3}, VSA~\cite{zhang2025vsa}, Sol-H3~\cite{li2026solh3}, and
VDN~\cite{xi2026videodeltanet}. We select 10 prompts from
VBench~\cite{huang2024vbench} and use two random seeds per
prompt, resulting in 20 cases for each method.

For each case, participants view the generated videos in a
randomized order and select the best one according to three
criteria: Text Alignment, Video Quality, and Audio Quality. A total of 50 participants
provide their preferences. As shown in Fig.~\ref{fig:User},
our method receives the highest preference across all three
criteria.


\vspace{-0.2cm}

\subsection{Ablation Study}
\label{sec:ablation}

\begin{table*}[t]
\centering
\footnotesize
\setlength{\tabcolsep}{4pt}
\renewcommand{\arraystretch}{1.2}

\resizebox{0.8\textwidth}{!}{%
\begin{tabular}{l|cccccc|c}
\toprule
\makecell[c]{\textbf{Variants}} &
\makecell[c]{\textbf{Subject}\\\textbf{Consistency}} &
\makecell[c]{\textbf{Background}\\\textbf{Consistency}} &
\makecell[c]{\textbf{Motion}\\\textbf{Smoothness}} &
\makecell[c]{\textbf{Aesthetic}\\\textbf{Quality}} &
\makecell[c]{\textbf{Imaging}\\\textbf{Quality}} &
\makecell[c]{\textbf{Overall}\\\textbf{Consistency}} &
\makecell[c]{\textbf{Overall}\\\textbf{Score}} \\
\midrule
PolaFormer~\cite{meng2025polaformer}
    & 94.8\% & 94.6\% & 98.6\%
    & 64.3\% & 69.6\% & 29.3\% & 75.2\% \\
Swin Transformer~\cite{liu2021swin}
    & 94.1\% & \underline{94.9\%} & \underline{98.8\%}
    & 65.0\% & 70.3\% & 29.0\% & 75.4\% \\
\midrule
\textit{w/} ReLU
    & 94.8\% & 94.6\% & 98.7\%
    & 64.5\% & \underline{72.1\%} & 27.2\% & 75.3\% \\
\textit{w/} PLA
    & 94.6\% & \textbf{95.2\%} & 98.7\%
    & 64.4\% & 71.9\% & 27.5\% & 75.4\% \\
\textit{w/} PSSA(Random Head)
    & 93.4\% & 94.1\% & 98.6\%
    & 64.1\% & 71.2\% & 28.4\% & 75.0\% \\
\textit{w/} PSSA(TSHP)
    & \underline{94.9\%} & 94.3\% & 98.6\%
    & \underline{65.3\%} & 71.2\% & \textbf{29.6\%}
    & \underline{75.7\%} \\
Ours
    & \textbf{95.0\%} & 94.7\% & \textbf{98.9\%}
    & \textbf{67.3\%} & \textbf{72.2\%} & \underline{29.5\%}
    & \textbf{76.3\%} \\
\bottomrule
\end{tabular}%
}
\vspace{-0.2cm}
\caption{Quantitative ablation results on 124-frame videos.
We compare SEE-Attn with alternative variants under the
same evaluation settings. The best and second-best results
are shown in bold and underlined, respectively.}
\label{tab:ablations}
\vspace{-0.2cm}
\end{table*}

\begin{figure*}[t]
    \centering
    \includegraphics[width=1\textwidth]{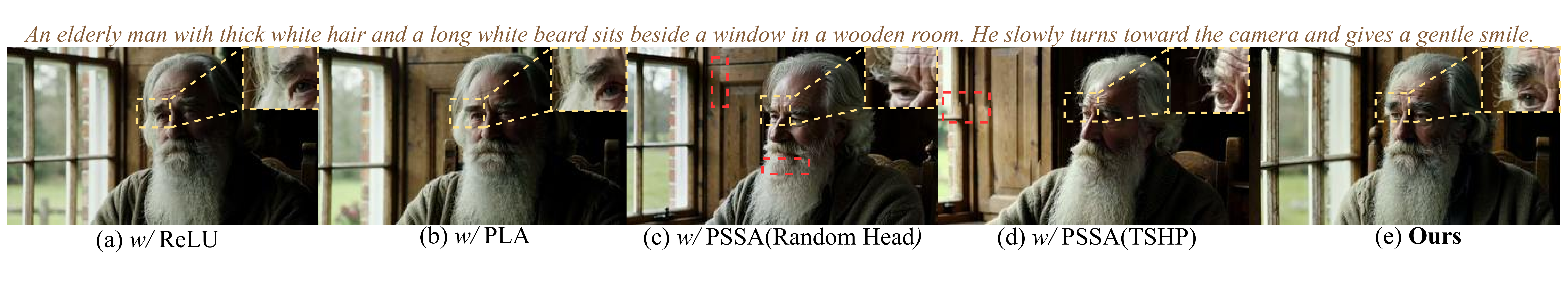}
    \vspace{-0.8cm}
\caption{Qualitative ablations under controlled settings. Red
boxes highlight structural errors; yellow boxes show enlarged
details.}
    \label{fig:ablations}
    \vspace{-0.5cm}
\end{figure*}

\begin{figure}[t]
    \centering
    \includegraphics[width=1\linewidth]{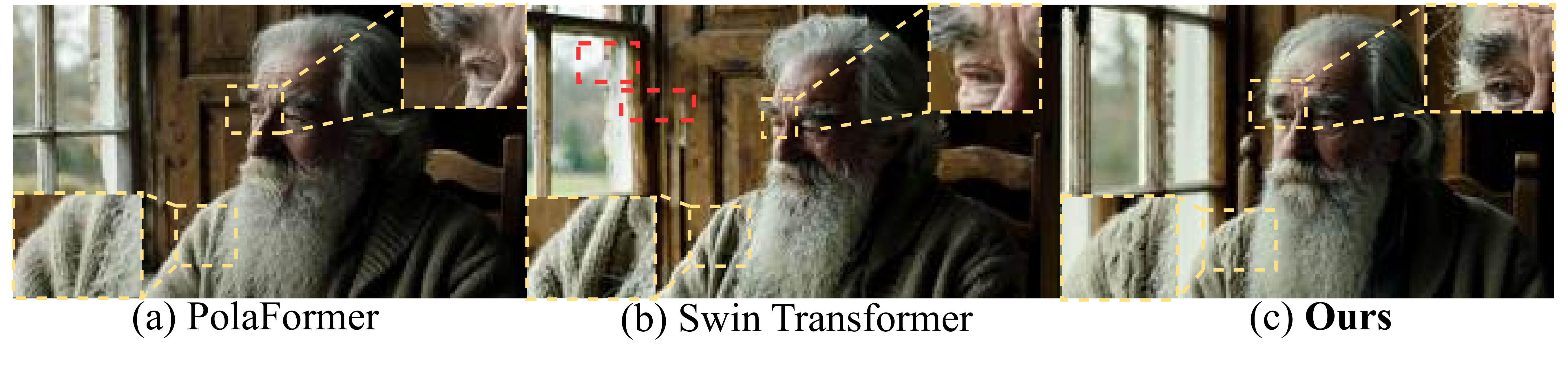}
    \vspace{-0.7cm}
    \caption{Qualitative ablations under controlled settings. Red boxes
highlight target objects; yellow boxes show enlarged details.}
    \label{fig:ablations2}
    \vspace{-0.5cm}
\end{figure}

We compare PLA with the linear attention mechanism in
PolaFormer~\cite{meng2025polaformer} and CWS in PSSA with the
shifted-window strategy of Swin Transformer~\cite{liu2021swin}.
We also conduct controlled ablations to evaluate the
contributions of PLA, PSSA, CWS, and TSHP. These experiments
primarily use 124-frame videos. For each quantitative metric,
we sample 70 cases and use five random seeds. Results are
reported in Tab.~\ref{tab:ablations}, with qualitative
comparisons shown in Fig.~\ref{fig:ablations} and
Fig.~\ref{fig:ablations2}. We draw the following conclusions
regarding the contribution of each component:


\vspace{-0.4cm}
\paragraph{PolaFormer.}
We replace our PLA module with an adapted PolaFormer linear
attention~\cite{meng2025polaformer} under matched training settings.
Its learnable power feature map introduces additional parameters, and
training takes 224.2 seconds per step, compared with 160.1 seconds for
ours (40.0\% longer). As shown in Fig.~\ref{fig:ablations2}(a) and
(c), it also produces less faithful sweater textures and less
accurate details around the elderly person's eyes and eyebrows.

\vspace{-0.4cm}

\paragraph{Swin Transformer.}
We also replace CWS with an adapted version of the shifted
window strategy from Swin Transformer~\cite{liu2021swin} under
the same settings. As shown in Fig.~\ref{fig:ablations2}(b)
and (c), the Swin-based variant renders the elderly person's
hair and wrinkles clearly, but the transitions around the
window trim and wall are less natural. This suggests that its
fixed shifting pattern may be less effective at capturing
cross-window interactions in this setting.

\vspace{-0.4cm}
\paragraph{Power-Enhanced Linear Attention (PLA).}
From Fig.~\ref{fig:ablations}(a) (\emph{w/} ReLU) to
(b) (\emph{w/} PLA), we replace the ReLU feature map with PLA,
giving stronger positive query--key interactions greater
relative weight. In the elderly-person example, PLA produces a
brighter subject and better preserves details in the eyes, hair,
and sweater. To quantify the brighter subject, we use
SAM~2~\cite{ravi2024sam2} to segment the person and average the
HSV saturation over the subject region across 10 sampled cases.
The saturation increases from 34.5\% to 36.2\%, a gain of
\textit{$1.7\%$}, with only approximately
\textit{$0.7\%$} additional computational overhead.

\vspace{-0.4cm}

\paragraph{Progressively Shifted Spatiotemporal Attention (PSSA).}
From Fig.~\ref{fig:ablations}(b) (\emph{w/} PLA) to
(c) (\emph{w/} PSSA (Random Head)), we introduce PSSA with a
random partition of spatial and temporal heads, without TSHP
or CWS. Approximately 40\% of the randomly assigned heads match
the sensitivity-based partition. This variant produces weaker
facial details, including sparser hair and a shorter face. It
also exhibits grid-like discontinuities between the face and
the cabinet, consistent with the limited exact cross-window
interactions in the absence of CWS.

\vspace{-0.4cm}

\paragraph{Temporal and Spatial Head Partitioning (TSHP).}
From Fig.~\ref{fig:ablations}(c) (\emph{w/} PSSA (Random Head))
to (d) (\emph{w/} PSSA (TSHP)), we replace the random partition
with TSHP while keeping CWS disabled. MiniMax-H3 has 50 layers
with 56 attention heads each. We analyze their spatial and
temporal sensitivities at every sampling step using 100 prompts,
provided in the appendix. Based on this analysis, we assign
1,317 heads (47.0\%) to the spatial group and 1,483 heads
(53.0\%) to the temporal group.

Under identical training settings, TSHP produces richer details
in the sweater texture and the elderly person's eyebrows and
eyes, demonstrating the benefit of sensitivity-based head
assignment. However, the structural discontinuities remain
without CWS.

\vspace{-0.4cm}

\paragraph{Cyclic Window Shifting (CWS).}
From Fig.~\ref{fig:ablations}(d) (\emph{w/} PSSA (TSHP)) to
(e) (\emph{w/} CWS), we introduce CWS, enabling locations in
different windows to receive exact attention in subsequent
layers. This restores the window trim and chair back while
improving details in the sweater texture and the elderly
person's hair and eyes. Quantitatively, the final model achieves
the best consistency, imaging quality, and aesthetic quality
among the evaluated variants.

\vspace{-0.3cm}
\section{Conclusion}
\label{sec:con}
\vspace{-0.2cm}

We presented SEE-Attn, a simple, effective, and efficient
attention framework for MiniMax-H3. Our
Power-Enhanced Linear Attention increases
the relative contribution of stronger positive feature while retaining efficient and
decomposable computation. We further introduce
Progressively Shifted Spatiotemporal Attention with
Cyclic Window Shifting to capture important local
interactions and enable cross-window communication.
By relying on widely supported dense operations rather
than dedicated sparse attention kernels, SEE-Attn achieves superior video generation quality and improved
inference efficiency on both GPU and NPU backends.

\section*{LLM Usage Statement}

ChatGPT was used as an assistive tool to improve the language and
grammar of text drafted by the authors and to refine boilerplate code
for experimental pipelines and plots. The authors developed the
research questions, experimental designs, and theoretical derivations;
conducted the model training and evaluation; and obtained and verified
the numerical results and scientific conclusions. The authors take
full responsibility for the contents of this paper.

\maketitlesupplementary


\newcommand{\std}[1]{{\color{gray}\scalebox{0.85}{$\pm #1$}}}

\section{Additional Main Experiments}
To assess both average performance and stability, we report the mean
and variance of VBench scores across test cases and random seeds.
Among the methods in Table~\ref{tab:supp_main_comparison}, See-Attn
achieves the highest mean VBench score overall and the highest mean
scores for Subject Consistency, Aesthetic Quality, and Imaging
Quality. It also records the lowest variance on each of these three
metrics.

Figures~\ref{fig:supp_case1} and~\ref{fig:supp_case2} complement the
quantitative results with qualitative comparisons against Dense
H3~\cite{minimax2026h3}, VSA~\cite{zhang2025vsa},
Sol-H3~\cite{li2026solh3}, VDN~\cite{xi2026videodeltanet},
SpargeAttention~\cite{zhang2025spargeattn}, and Sparse VideoGen
(SVG)~\cite{xi2025sparsevideogen}. SpargeAttention and SVG rely on
kernels optimized for the target hardware to achieve their reported
speedups.

In the waterfall scene, See-Attn captures the rapid downward motion
of the cascade and renders the foliage in the dense forest behind it
in greater detail than the baselines. In the metal-grate cleaning
scene, See-Attn maintains consistent framing as the man moves, keeping
his full body in view throughout the action. In the shampooing scene,
individual strands of the woman's hair are clearly distinguishable,
and richer colors give the scene a more vivid appearance. The driving
scene shows detail in both surface texture and lighting, from the
fine grain of the road to the highlights created by sunlight falling
across the car body.

Figures~\ref{fig:supp_qualitative1}, \ref{fig:supp_qualitative2}, \ref{fig:supp_qualitative3}, \ref{fig:supp_qualitative4}
and~\ref{fig:supp_qualitative5} present additional See-Attn results
across a wider range of scenes. These examples show how See-Attn
maintains subject structure and appearance across frames while
rendering fine visual details within individual frames.

\begin{table*}[t]
\centering
\footnotesize
\setlength{\tabcolsep}{4pt}
\renewcommand{\arraystretch}{1.2}

\resizebox{\textwidth}{!}{%
\begin{tabular}{c|l|cccccc|c}
\toprule
\makecell[c]{\textbf{Video}\\\textbf{Length}} &
\textbf{Models} &
\makecell[c]{\textbf{Subject}\\\textbf{Consistency}} &
\makecell[c]{\textbf{Background}\\\textbf{Consistency}} &
\makecell[c]{\textbf{Motion}\\\textbf{Smoothness}} &
\makecell[c]{\textbf{Aesthetic}\\\textbf{Quality}} &
\makecell[c]{\textbf{Imaging}\\\textbf{Quality}} &
\makecell[c]{\textbf{Overall}\\\textbf{Consistency}} &
\makecell[c]{\textbf{Overall}\\\textbf{Score}} \\
\midrule

\multirow{5}{*}{\makecell[c]{124\\Frames}}
& MiniMax-H3~\cite{minimax2026h3}
    & 93.4\%\std{5.14}
    & \underline{94.0\%}\std{3.56}
    & \textbf{99.1\%}\std{0.48}
    & 66.0\%\std{6.26}
    & 70.6\%\std{8.32}
    & 28.5\%\std{7.09}
    & 75.3\% \\
& VSA~\cite{zhang2025vsa}
    & 93.2\%\std{4.41}
    & 93.0\%\std{2.90}
    & 98.8\%\std{0.67}
    & 64.7\%\std{6.29}
    & 70.1\%\std{7.54}
    & 28.9\%\std{6.37}
    & 74.8\% \\
& Sol-H3~\cite{li2026solh3}
    & 92.8\%\std{3.76}
    & 93.2\%\std{3.70}
    & 98.8\%\std{0.64}
    & 64.4\%\std{8.94}
    & 69.8\%\std{7.51}
    & 28.4\%\std{5.90}
    & 74.6\% \\
& VDN~\cite{xi2026videodeltanet}
    & \underline{94.2\%}\std{3.68}
    & \underline{94.0\%}\std{1.54}
    & \underline{99.0\%}\std{0.49}
    & \underline{67.3\%}\std{7.15}
    & \underline{70.7\%}\std{6.91}
    & \textbf{30.0\%}\std{4.68}
    & \underline{75.9\%} \\
\cmidrule(l){2-9}
& Ours
    & \textbf{95.0\%}\std{3.64}
    & \textbf{94.7\%}\std{1.50}
    & 98.9\%\std{0.60}
    & \textbf{67.4\%}\std{6.63}
    & \textbf{72.2\%}\std{5.11}
    & \underline{29.5\%}\std{4.82}
    & \textbf{76.3\%} \\

\midrule

\multirow{5}{*}{\makecell[c]{345\\Frames}}
& MiniMax-H3~\cite{minimax2026h3}
    & \textbf{91.4\%}\std{6.81}
    & 89.6\%\std{3.37}
    & \textbf{99.0\%}\std{0.53}
    & 65.5\%\std{8.16}
    & 70.8\%\std{5.45}
    & 29.0\%\std{6.49}
    & 74.2\% \\
& VSA~\cite{zhang2025vsa}
    & 86.5\%\std{7.89}
    & 86.8\%\std{5.43}
    & 98.7\%\std{0.43}
    & 66.4\%\std{7.40}
    & \textbf{72.5\%}\std{4.58}
    & 29.0\%\std{5.02}
    & 73.3\% \\
& Sol-H3~\cite{li2026solh3}
    & 90.0\%\std{6.56}
    & 88.0\%\std{5.02}
    & \underline{98.9\%}\std{0.55}
    & 64.3\%\std{7.94}
    & 68.3\%\std{6.97}
    & \underline{29.2\%}\std{5.08}
    & 73.1\% \\
& VDN~\cite{xi2026videodeltanet}
    & \underline{90.9\%}\std{5.16}
    & \underline{91.5\%}\std{2.70}
    & 98.6\%\std{0.81}
    & \underline{67.1\%}\std{7.11}
    & \underline{72.4\%}\std{4.53}
    & 28.8\%\std{5.29}
    & \underline{74.9\%} \\
\cmidrule(l){2-9}
& Ours
    & 90.8\%\std{5.14}
    & \textbf{91.6\%}\std{3.08}
    & 98.6\%\std{0.48}
    & \textbf{67.2\%}\std{6.40}
    & \underline{72.4\%}\std{4.64}
    & \textbf{30.1\%}\std{4.31}
    & \textbf{75.1\%} \\
\bottomrule
\end{tabular}%
}
\caption{%
Quantitative comparison with MiniMax-H3~\cite{minimax2026h3}
and video generation acceleration baselines on
VBench~\cite{huang2024vbench}. The overall score is the
arithmetic mean of the six reported metrics. The best and
second-best scores are shown in bold and underlined,
respectively. 
}
\label{tab:supp_main_comparison}
\end{table*}

\begin{table*}[t]
\centering
\footnotesize
\setlength{\tabcolsep}{4pt}
\renewcommand{\arraystretch}{1.2}

\resizebox{0.9\textwidth}{!}{%
\begin{tabular}{l|cccccc|c}
\toprule
\makecell[c]{\textbf{Variants}} &
\makecell[c]{\textbf{Subject}\\\textbf{Consistency}} &
\makecell[c]{\textbf{Background}\\\textbf{Consistency}} &
\makecell[c]{\textbf{Motion}\\\textbf{Smoothness}} &
\makecell[c]{\textbf{Aesthetic}\\\textbf{Quality}} &
\makecell[c]{\textbf{Imaging}\\\textbf{Quality}} &
\makecell[c]{\textbf{Overall}\\\textbf{Consistency}} &
\makecell[c]{\textbf{Overall}\\\textbf{Score}} \\
\midrule
PolaFormer~\cite{meng2025polaformer}
    & 94.8\%\std{4.36}
    & 94.6\%\std{1.56}
    & 98.6\%\std{0.88}
    & 64.3\%\std{7.98}
    & 69.6\%\std{6.20}
    & 29.3\%\std{6.49}
    & 75.2\% \\
Swin Transformer~\cite{liu2021swin}
    & 94.1\%\std{4.72}
    & \underline{94.9\%}\std{1.54}
    & \underline{98.8\%}\std{0.76}
    & 65.0\%\std{7.61}
    & 70.3\%\std{5.81}
    & 29.0\%\std{6.23}
    & 75.4\% \\
\midrule
\textit{w/} ReLU
    & 94.8\%\std{3.86}
    & 94.6\%\std{2.84}
    & 98.7\%\std{0.91}
    & 64.5\%\std{6.58}
    & \underline{72.1\%}\std{4.38}
    & 27.2\%\std{7.66}
    & 75.3\% \\
\textit{w/} PLA
    & 94.6\%\std{3.82}
    & \textbf{95.2\%}\std{2.22}
    & 98.7\%\std{0.90}
    & 64.4\%\std{6.56}
    & 71.9\%\std{4.66}
    & 27.5\%\std{6.88}
    & 75.4\% \\
\textit{w/} PSSA(Random Head)
    & 93.4\%\std{3.93}
    & 94.1\%\std{2.19}
    & 98.6\%\std{0.92}
    & 64.1\%\std{7.10}
    & 71.2\%\std{5.11}
    & 28.4\%\std{6.53}
    & 75.0\% \\
\textit{w/} PSSA(TSHP)
    & \underline{94.9\%}\std{3.92}
    & 94.3\%\std{2.15}
    & 98.6\%\std{0.87}
    & \underline{65.3\%}\std{7.37}
    & 71.2\%\std{5.07}
    & \textbf{29.6\%}\std{6.28}
    & \underline{75.7\%} \\
Ours
    & \textbf{95.0\%}\std{3.64}
    & 94.7\%\std{1.50}
    & \textbf{98.9\%}\std{0.60}
    & \textbf{67.4\%}\std{6.63}
    & \textbf{72.2\%}\std{5.11}
    & \underline{29.5\%}\std{4.82}
    & \textbf{76.3\%} \\
\bottomrule
\end{tabular}%
}
\vspace{-0.2cm}
\caption{Quantitative ablation results on 124-frame videos.
We compare SEE-Attn with alternative variants under the
same evaluation settings. The best and second-best results
are shown in bold and underlined, respectively.}
\label{tab:supp_ablations}
\vspace{-0.2cm}
\end{table*}

\begin{figure*}[t]
    \centering
    \includegraphics[width=\textwidth]{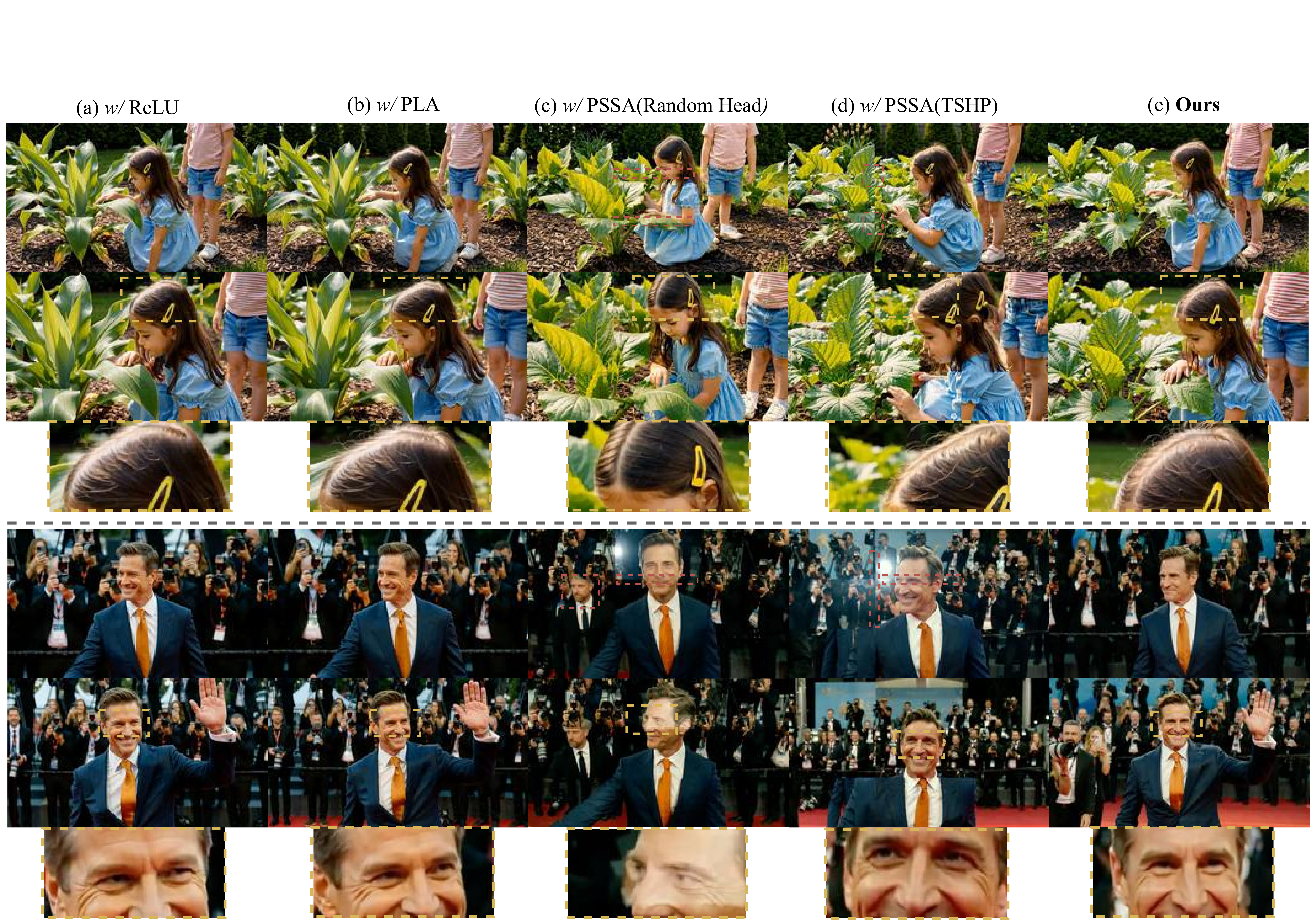}
    \caption{Qualitative ablations of Our Method.}
    \label{fig:supp_ablations}
\end{figure*}

\begin{table*}[t]
\centering
\caption{End-to-end latency in seconds on a single A100 GPU
or Ascend 910B3 NPU at $1344\times768$ resolution.
Superscripts indicate speedups relative to MiniMax-H3
on the same device at the same frame count.}
\label{tab:end_to_end_latency}
\small
\setlength{\tabcolsep}{10pt}
\renewcommand{\arraystretch}{1.2}
\resizebox{0.8\textwidth}{!}{%
\begin{tabular}{lc|cc|cc}
\toprule
\multirow{2}{*}{\textbf{Models}}
& \multirow{2}{*}{\textbf{Steps}}
& \multicolumn{2}{c|}{\textbf{124 Frames}}
& \multicolumn{2}{c}{\textbf{345 Frames}} \\
\cmidrule(lr){3-4} \cmidrule(lr){5-6}
& & \textbf{A100 (s)} & \textbf{910B3 (s)}
  & \textbf{A100 (s)} & \textbf{910B3 (s)} \\
\midrule
MiniMax-H3~\cite{minimax2026h3}
    & 50
    & 948.20 & 1428.87
    & 4952.82 & 8685.86 \\
VSA~\cite{zhang2025vsa}
    & 4
    & $285.30^{\textcolor{green!65!black}{3.3\times}}$
    & $148.88^{\textcolor{green!65!black}{9.6\times}}$
    & $505.12^{\textcolor{green!65!black}{9.8\times}}$
    & $507.49^{\textcolor{green!65!black}{17.1\times}}$ \\
VDN~\cite{xi2026videodeltanet}
    & 4
    & $312.25^{\textcolor{green!65!black}{3.0\times}}$
    & $280.03^{\textcolor{green!65!black}{5.1\times}}$
    & $532.89^{\textcolor{green!65!black}{9.3\times}}$
    & $761.41^{\textcolor{green!65!black}{11.4\times}}$ \\
\midrule
\textbf{Ours}
    & 4
    & $\mathbf{215.61}^{\textcolor{green!65!black}{4.4\times}}$
    & $\mathbf{146.50}^{\textcolor{green!65!black}{9.8\times}}$
    & $\mathbf{395.13}^{\textcolor{green!65!black}{12.5\times}}$
    & $\mathbf{405.96}^{\textcolor{green!65!black}{21.4\times}}$ \\
\bottomrule
\end{tabular}%
}

\vspace{4pt}
\end{table*}

\begin{figure*}[t]
    \centering
    \includegraphics[width=0.9\textwidth]{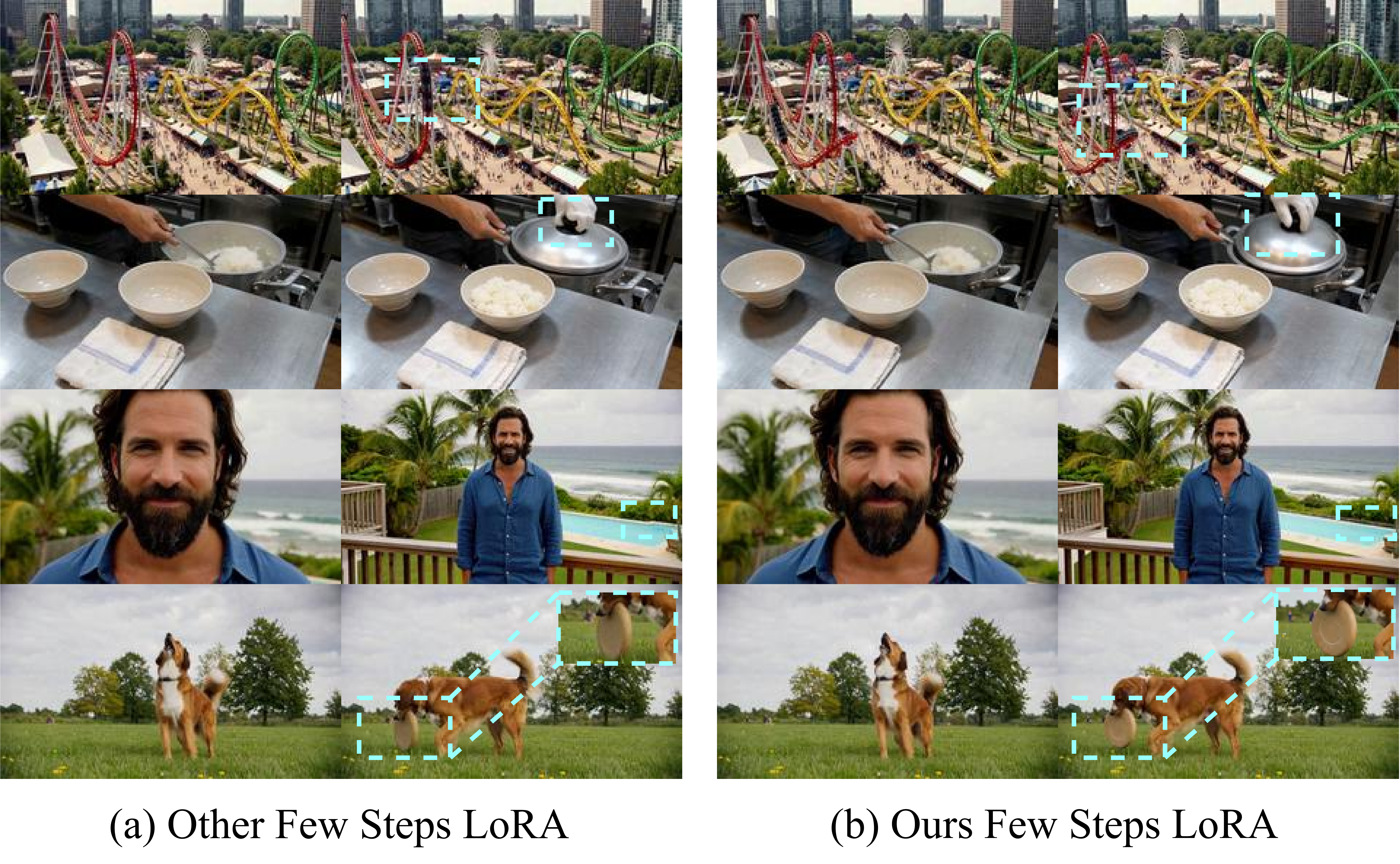}
\caption{Qualitative comparison before and after DMD, showing improved scene structure and finer visual details.}
    \label{fig:dmd_comparison}
\end{figure*}

\begin{figure}[t]
    \centering
    \includegraphics[width=\linewidth]{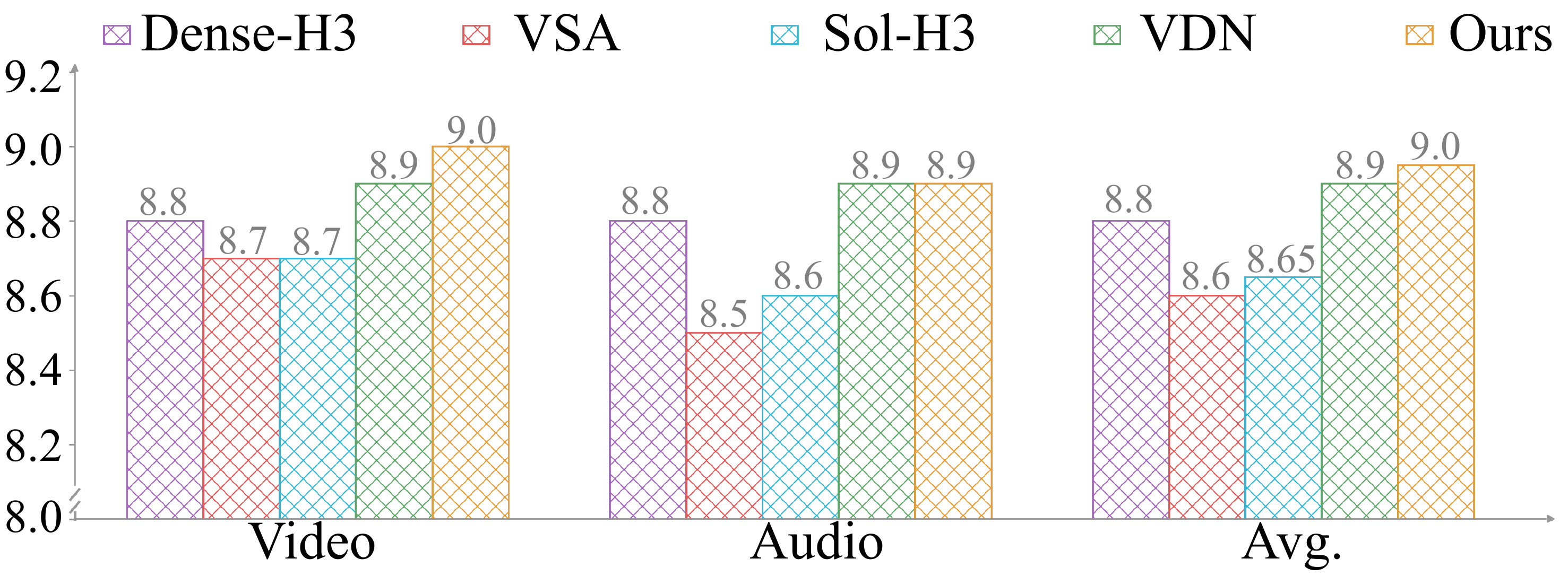}
    \caption{Scores across five methods and three criteria: Video Quality, Audio Quality, Average.}
    \label{fig:add_user}
\end{figure}

\begin{table*}[t]
\centering
\footnotesize
\setlength{\tabcolsep}{4pt}

\resizebox{0.8\textwidth}{!}{%
\begin{tabular}{l|cc|cc}
\toprule
& \multicolumn{2}{c|}{\textbf{A100}}
& \multicolumn{2}{c}{\textbf{Ascend 910B3}} \\
\textbf{Method} & 124 frames & 345 frames & 124 frames & 345 frames \\
\midrule
Dense H3
    & 9.18 / 12.12 & 20.33 / 28.43 & 8.11 / 11.55 & 17.96 / 22.51 \\
VDN
    & 9.98 / 11.31 & 25.72 / 29.37 & 8.94 / 9.72 & 22.15 / 23.60 \\
VSA
    & 11.35 / 13.89 & 28.48 / 35.25 & 17.53 / 18.64 & 51.24 / 56.02 \\
Sol-H3 (two stages)
    & 7.93 / 12.30 & 12.65 / 28.52 & 10.10 / 10.30 & 13.60 / 15.07 \\
\midrule
Ours
    & 8.23 / 11.49 & 20.58 / 29.70 & 8.51 / 10.37 & 20.84 / 25.49 \\
\bottomrule
\end{tabular}%
}

\caption{Single-device peak memory in GiB. Each cell reports
peak allocated and peak reserved memory, respectively.}
\label{tab:peak_device_memory}
\end{table*}

\section{Additional Ablation Study}

We report the mean and standard deviation of VBench scores across test
cases and random seeds in Table~\ref{tab:supp_ablations} to characterize
the performance and stability of each variant. Compared with
\textit{w/} ReLU, \textit{w/} PLA yields a modest reduction in score
variability. The qualitative examples also show more saturated colors
and more visually appealing compositions. In the example featuring the
girl, her hair appears fuller, with more clearly defined individual
strands.

With random head assignment, \textit{w/} PSSA produces more variable
scores and less distinct fine details than \textit{w/} PLA. Its temporal
heads process spatial blocks independently, making the block boundaries
visible as checkerboard artifacts in the generated videos.

In \textit{w/} PSSA (TSHP), we use empirical observations of head behavior
to match each head to a suitable local attention domain. Relative to
random assignment, TSHP improves stability across the evaluated metrics
and renders finer visual details. The girl's hair appears fuller, and
the texture of the man's face is more clearly defined. Checkerboard
artifacts remain visible in the TSHP outputs.


Adding CWS yields the full See-Attn model (\textit{w/} CWS), which
removes the checkerboard artifacts in the ablation examples and
renders the finest details in the girl's hair, the man's face, and
the suit fabric as shown in Fig.~\ref{fig:supp_ablations}. The full model also substantially reduces the
standard deviation of every reported metric.

We also compare PLA with the polarity-aware linear attention of
PolaFormer~\cite{meng2025polaformer}. In our video generation setting,
PLA is simpler to implement and more computationally efficient. The
qualitative results show more saturated colors and clearer details
with PLA, including leaf veins, individual strands of the girl's
hair, and the man's collar and eyes.

To evaluate CWS within PSSA, we compare it with the shifted-window
strategy of Swin Transformer~\cite{liu2021swin} and a video adaptation
of HilbertA~\cite{zheng2026hilberta} as shown in Fig.~\ref{fig:supp_ablations1}. We adapt HilbertA's layer-wise
window shifts, originally applied along a Hilbert-ordered sequence
of image tokens, to video. In our experiments, the fixed Swin-style
shifts leave visible grid artifacts and sometimes duplicate people
within a frame. The HilbertA adaptation suppresses the grid artifacts.
Compared with this adaptation, See-Attn renders individual strands
in both the girl's and the man's hair, palm creases, and the texture
of the tie more clearly. It also depicts the people and camera in
the background more realistically.

\begin{figure*}[t]
    \centering
    \includegraphics[width=0.9\textwidth]{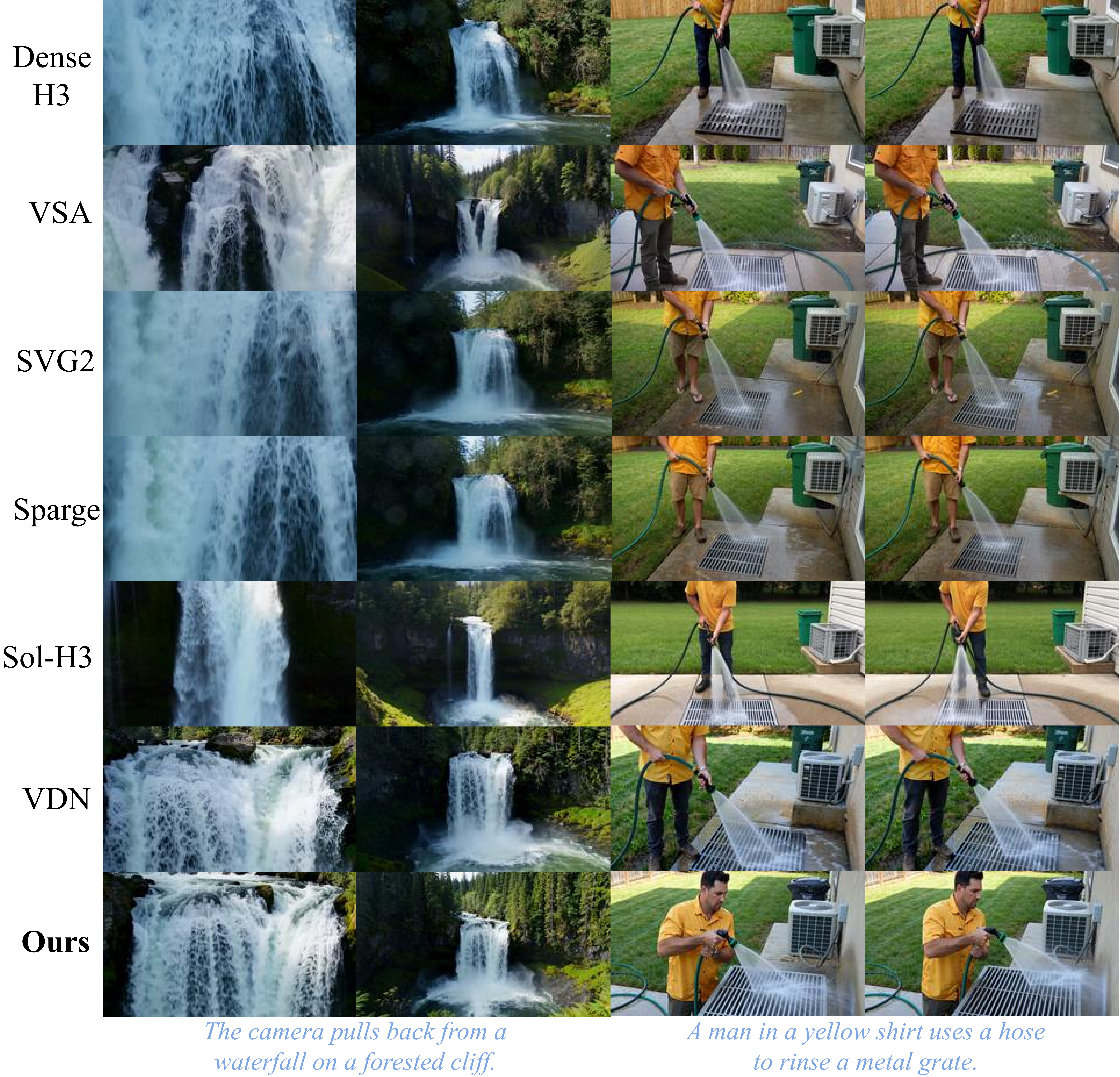}
    \caption{Qualitative comparison of videos generated by different methods based on MiniMax-H3~\cite{minimax2026h3}. Our See-Attn generates videos
with consistent content and smooth motion while preserving fine-grained visual details, resulting in improved aesthetic quality.}
    \label{fig:supp_case1}
\end{figure*}

\begin{figure*}[t]
    \centering
    \includegraphics[width=0.9\textwidth]{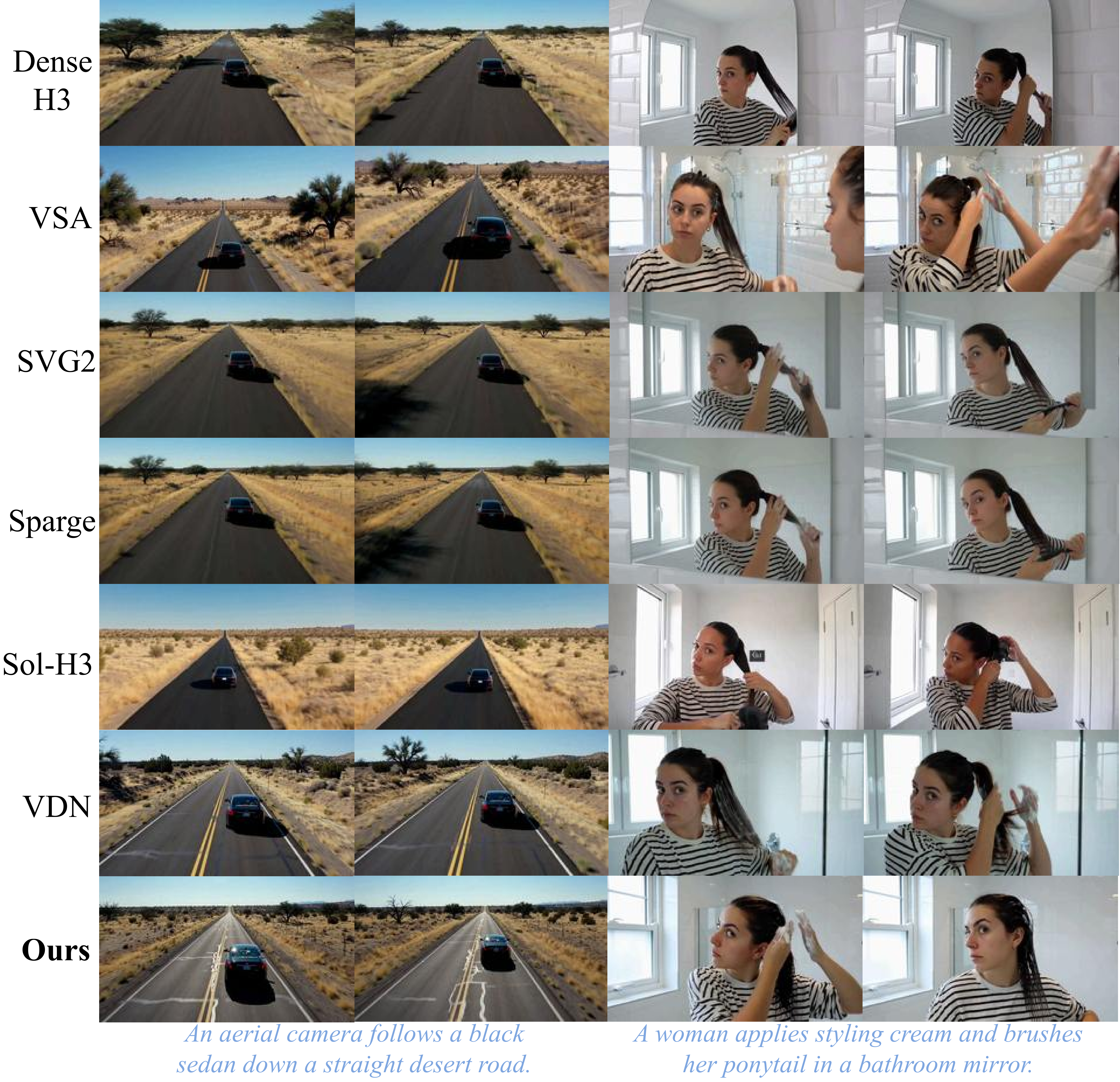}
    \caption{Qualitative comparison of videos generated by different methods based on MiniMax-H3~\cite{minimax2026h3}. Our See-Attn generates videos
with consistent content and smooth motion while preserving fine-grained visual details, resulting in improved aesthetic quality.}
    \label{fig:supp_case2}
\end{figure*}

\begin{figure*}[t]
    \centering
    \includegraphics[width=\textwidth]{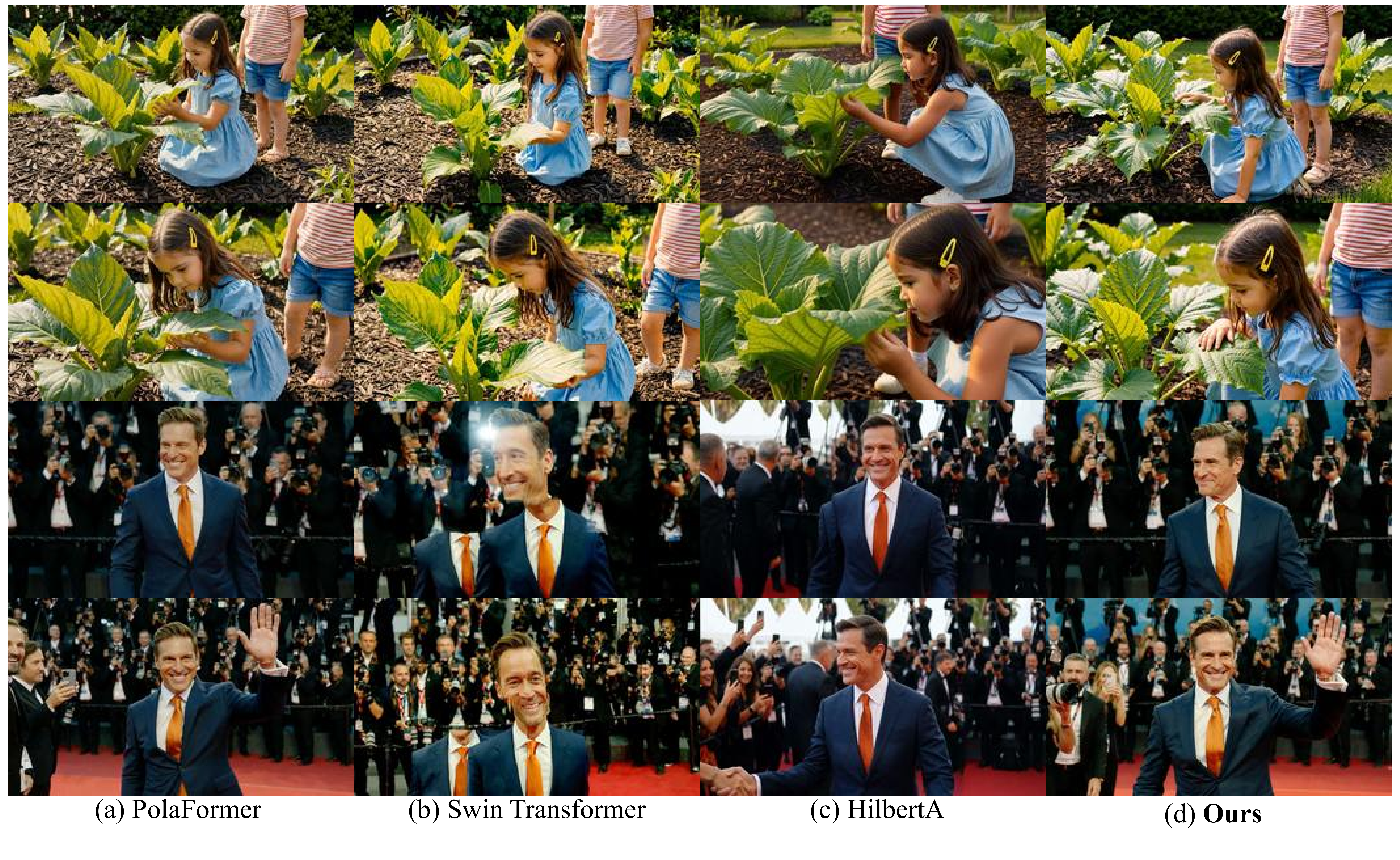}
\caption{Qualitative ablations and comparisons with alternative methods.}
    \label{fig:supp_ablations1}
\end{figure*}

\section{DMD Training}

Our pipeline supports LoRA adapters trained for other models, including
VDN's eight-step adapter. To adapt the student to our pipeline, we first
train a LoRA adapter with flow matching for 2,000 optimization steps.
We then merge the VDN adapter into the model weights and continue
training the flow-matching adapter for 50 DMD optimization steps.
The student uses four denoising steps during DMD training and at
inference. During DMD, we sample 124-frame and 345-frame clips at a $3{:}1$ ratio
by clip count, with three 124-frame clips for every 345-frame clip.
Both flow matching and DMD run on eight Ascend 910B NPUs with a global
batch size of 8.

Figure~\ref{fig:dmd_comparison} shows that DMD improves both scene
structure and fine visual detail. Before DMD, the examples exhibit a
duplicate roller-coaster car, a misshapen glove in the rice-serving
scene, and an irregularly shaped swimming pool behind the man. After
DMD, these scenes have more plausible layouts and object shapes. The
student also renders finer details, such as the surface texture of the
frisbee in the dog's mouth.

\section{Hyperparameters for Video Generation Experiments}
\label{app:video_generation_hyperparameters}

We use a classifier-free guidance (CFG) scale of $1.0$. The video and
audio latents follow separate denoising schedules with shifts of $12.0$
and $3.0$, respectively.

For video decoding, the VAE uses $256\times256$ tiles with a
$64\times64$ overlap, a clip length of 17, and \texttt{token\_drop}
set to 3. The audio VAE uses a sampling rate of 32~kHz and a hop
length of 800 samples.

We use BF16 for the denoiser, text embeddings, and VAE decoding.
Sampling states, Euler updates, and latent denormalization use FP32.

\section{Additional User Study}

In the human evaluation, we conceal the model names and randomize the
presentation order of the generated videos. We give each participant
equal weight when aggregating votes.

To complement the human evaluation, we conduct a VLM evaluation of
video and audio quality on 10 cases sampled from VBench, using two
prompts per case. With the model names hidden, GPT-6.1 Terra assigns
each generated clip separate scores for video and audio quality, each
out of 10. As shown in Fig.~\ref{fig:add_user}, our method achieves
the highest score in both categories and the highest average of
the two.

\section{Fusion of Softmax and Linear Attention}

For a video token $i$ with input representation $x_i$, let
$s_i$ and $\ell_i$ denote the softmax and linear attention
outputs, respectively. We combine the two branches as
\begin{equation}
\begin{aligned}
y_i ={}& P_{\mathrm{s}}\!\left(g_{\mathrm{s}}(x_i)\odot s_i\right) \\
       &+ P_{\mathrm{l}}\!\left(g_{\mathrm{l}}(x_i)\odot
          \operatorname{RMSNorm}(\ell_i)\right),
\end{aligned}
\end{equation}
where $g_{\mathrm{s}}$ and $g_{\mathrm{l}}$ are learned sigmoid
gates, $\odot$ denotes element-wise multiplication, and
$P_{\mathrm{s}}$ and $P_{\mathrm{l}}$ are the respective output
projections. The linear branch applies RMSNorm before gating.
The projected outputs are added element-wise, and the DiT
block's feed-forward network follows the fusion.

\section{End-to-End Latency}

To complement the single-block latency analysis in the main
text, we report end-to-end latency at two video lengths.
VSA, VDN, and Ours use same sampling steps, while the original
MiniMax-H3 uses 50 steps as the reference.
Table~\ref{tab:end_to_end_latency} reports the measured latencies
and the corresponding speedups under these configurations.

\section{Peak Memory Usage on GPU and NPU}
\label{sec:peak_memory}

We measure peak allocated and peak reserved device memory on a single
NVIDIA A100-SXM4-80GB GPU and a single Ascend 910B3 NPU for
$1344\times768$ videos of 124 and 345 frames. Dense H3, VDN, VSA, and
our method each use their existing CPU offloading configurations. For
Sol-H3, we report the maximum of each memory metric across its two
sequential stages. 

As shown in Table~\ref{tab:peak_device_memory}, our method has lower
peak allocated memory than VDN and VSA on both devices at both frame
counts. For peak reserved memory, VDN uses the least among these three
methods in all four settings, followed by our method and VSA.

\begin{figure*}[t]
    \centering
    \includegraphics[width=0.9\textwidth]{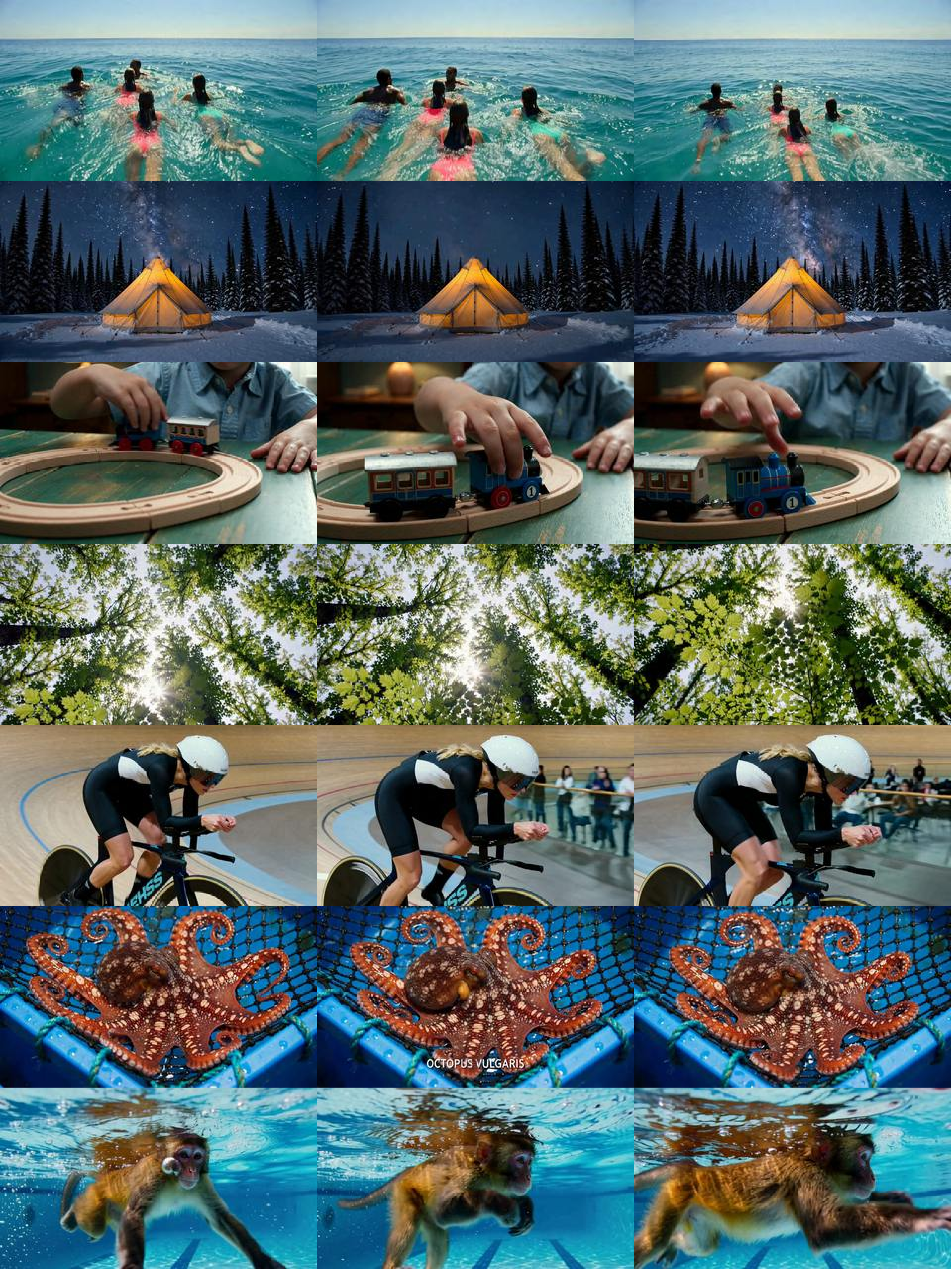}
    \caption{Qualitative results generated by our See-Attn.}
    \label{fig:supp_qualitative1}
\end{figure*}

\begin{figure*}[t]
    \centering
    \includegraphics[width=0.9\textwidth]{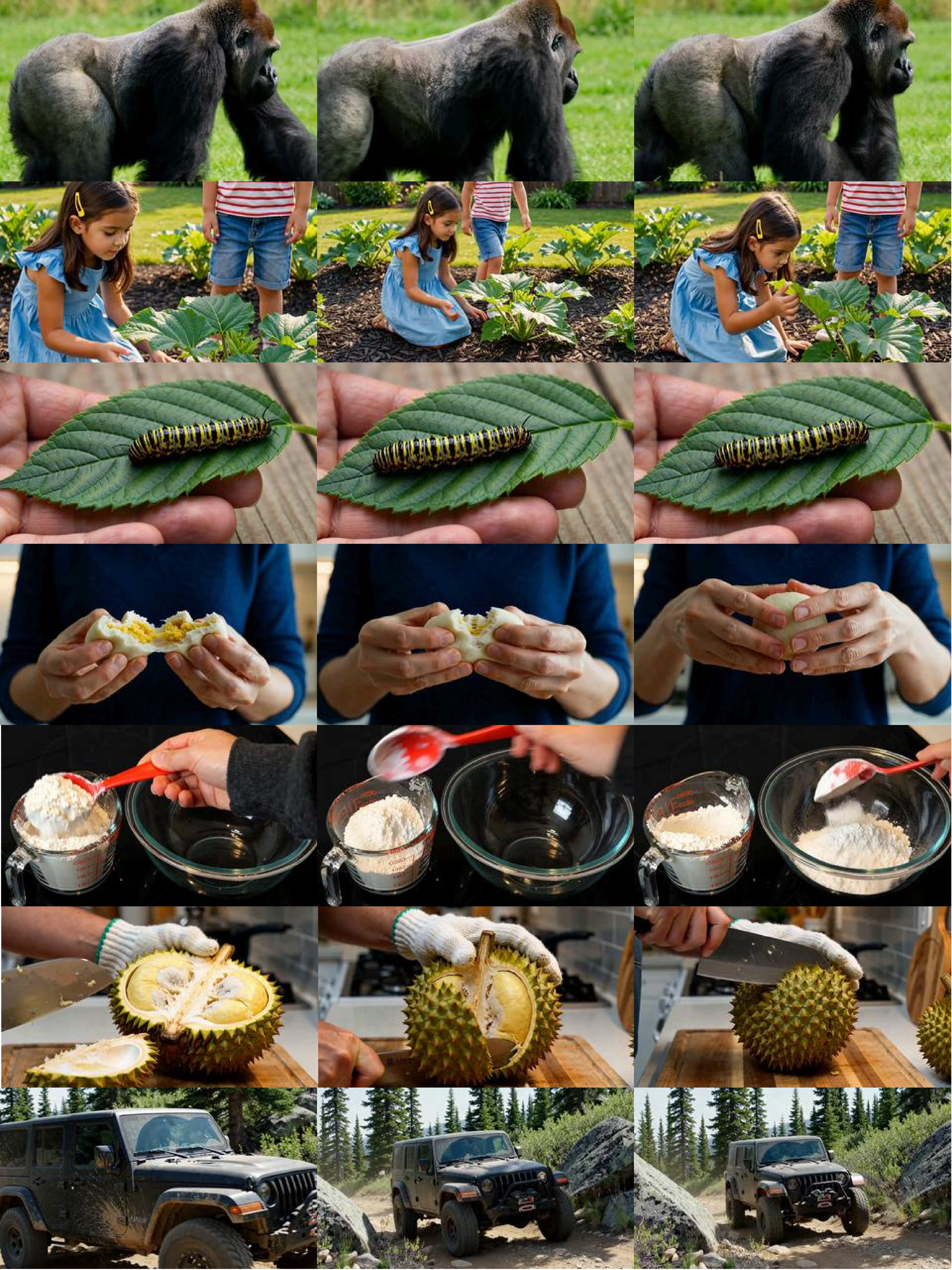}
    \caption{Qualitative results generated by our See-Attn.}
    \label{fig:supp_qualitative2}
\end{figure*}

\begin{figure*}[t]
    \centering
    \includegraphics[width=0.9\textwidth]{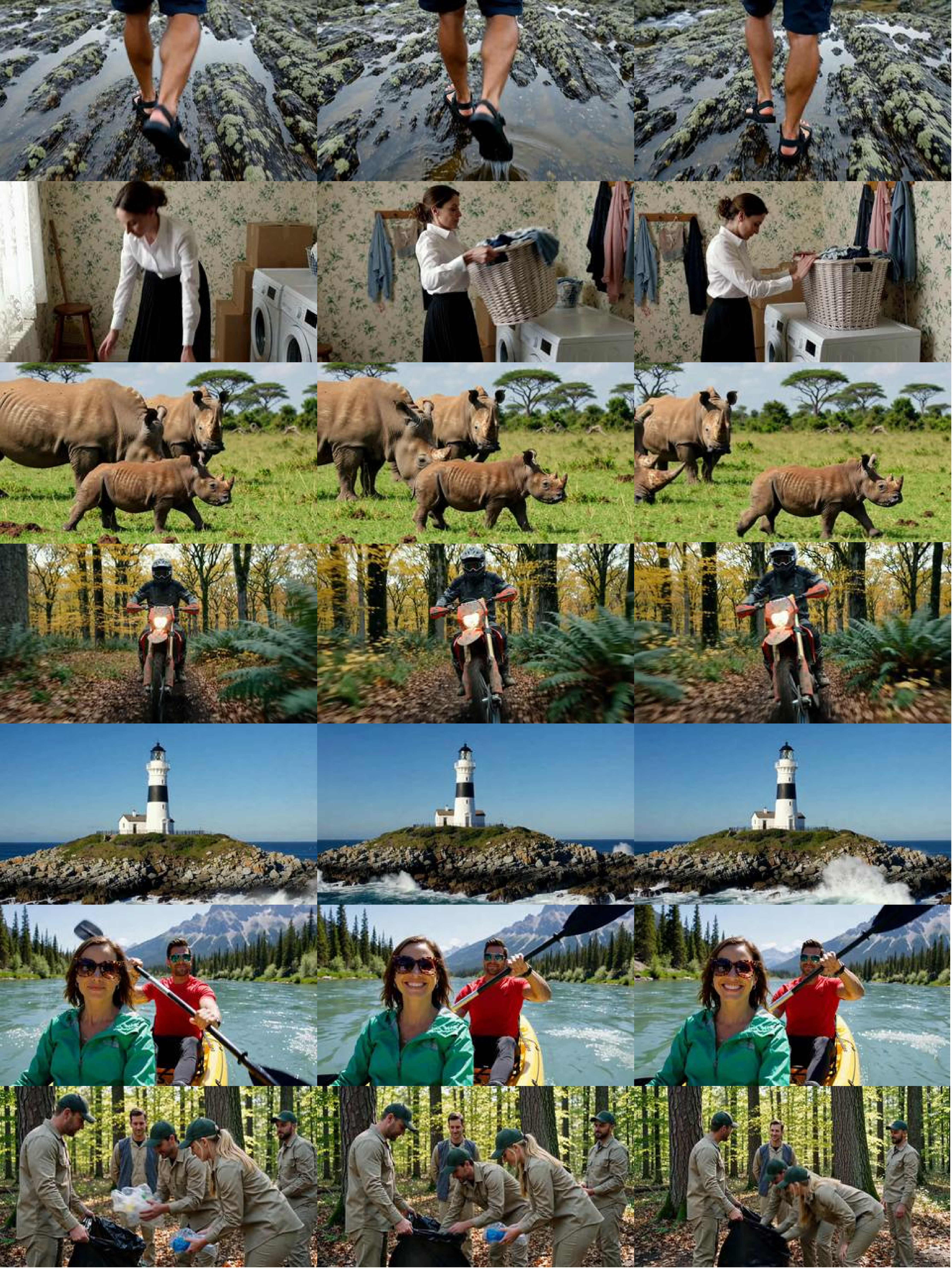}
    \caption{Qualitative results generated by our See-Attn.}
    \label{fig:supp_qualitative3}
\end{figure*}

\begin{figure*}[t]
    \centering
    \includegraphics[width=0.9\textwidth]{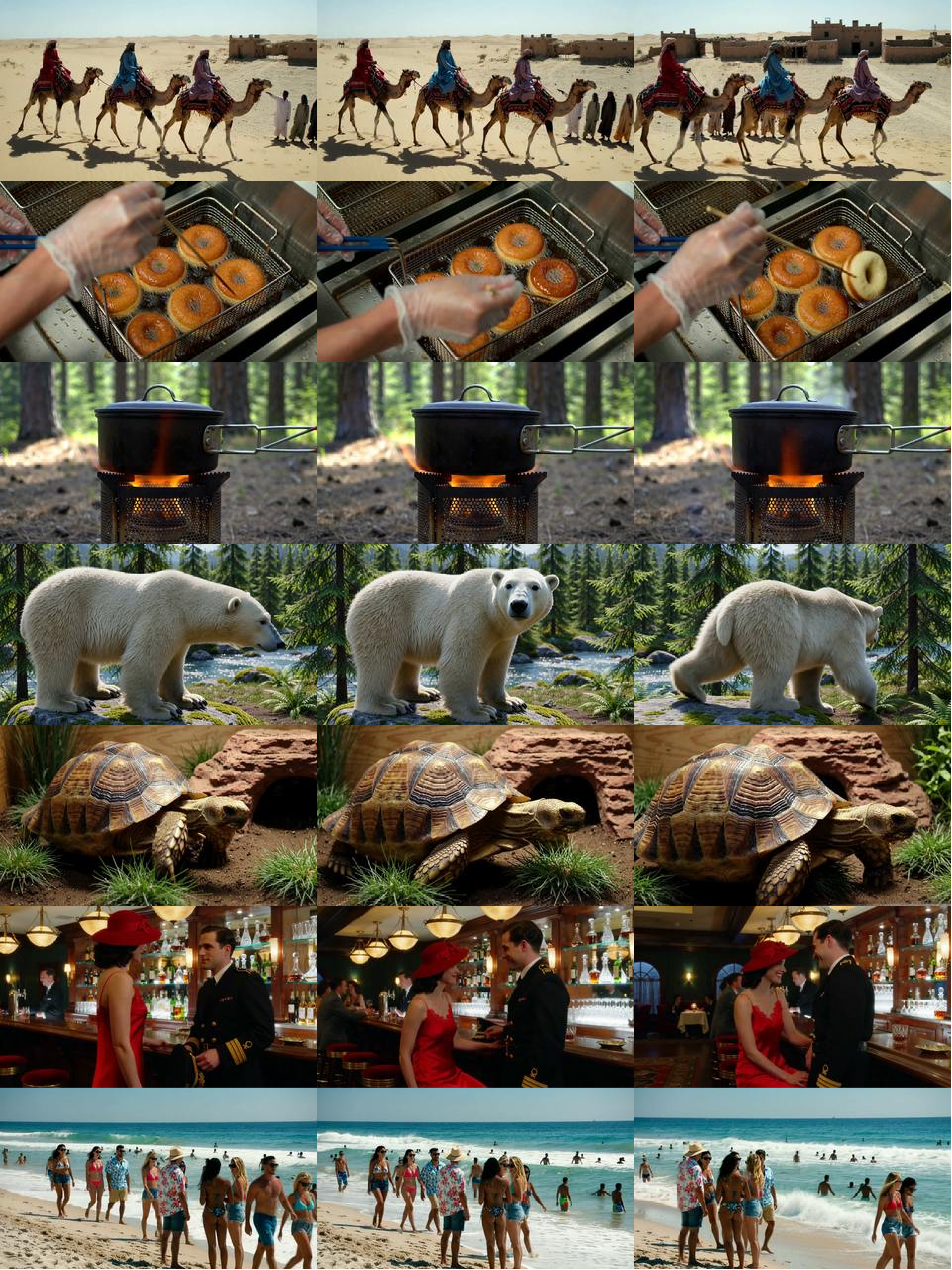}
    \caption{Qualitative results generated by our See-Attn.}
    \label{fig:supp_qualitative4}
\end{figure*}

\begin{figure*}[t]
    \centering
    \includegraphics[width=0.9\textwidth]{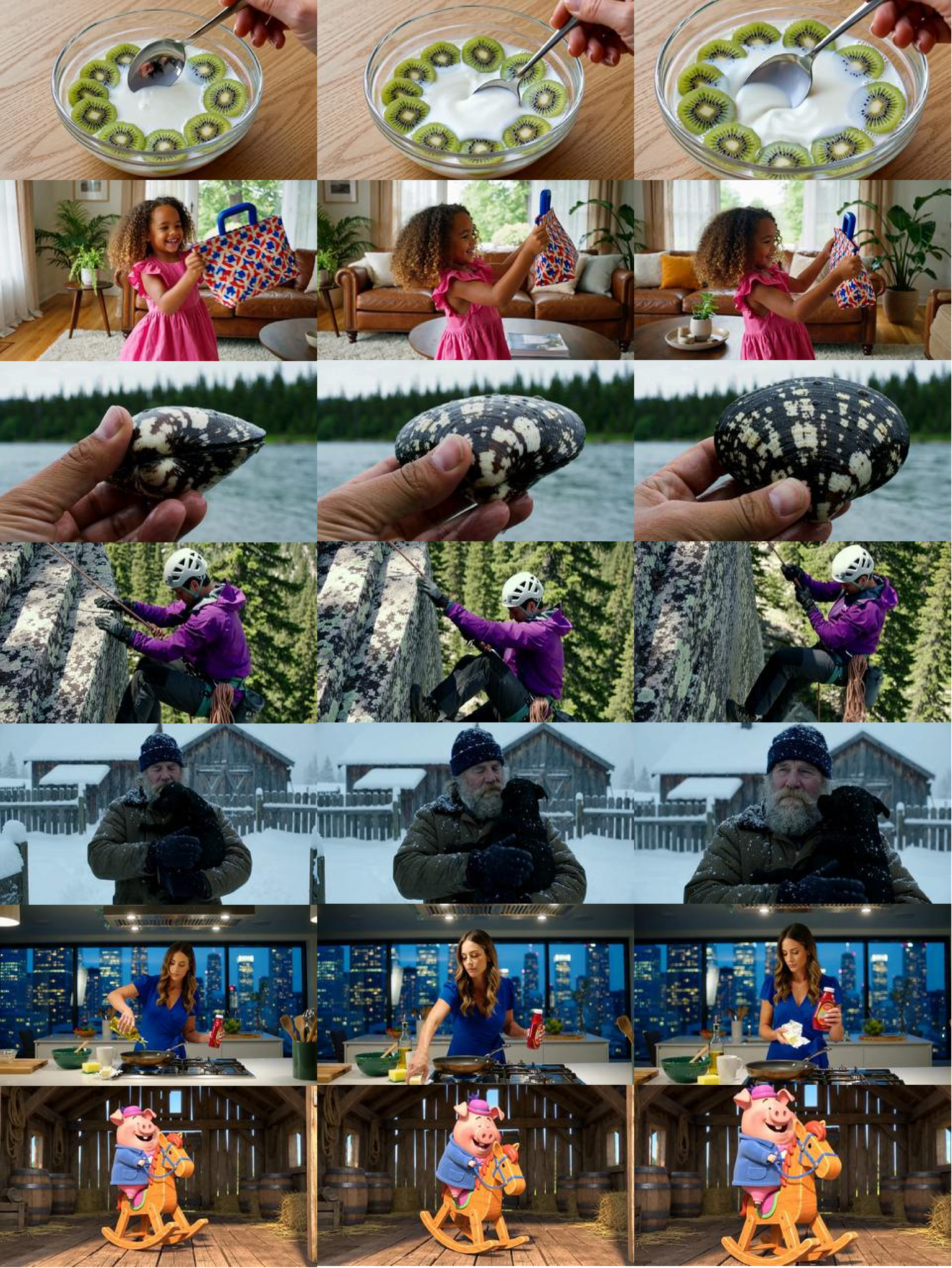}
    \caption{Qualitative results generated by our See-Attn.}
    \label{fig:supp_qualitative5}
\end{figure*}

\clearpage
\vsize=\textheight\relax\begin{tcolorbox}[
title=Prompts for Video Generation,
                  colframe=black!20,
                  colback=white,
                  coltitle=black,
                  fonttitle=\bfseries,
                  breakable]
\footnotesize
\textbf{Figure 1 – Video grid.}\\
Images are arranged starting from the top-left corner, ordered row-wise from left to right and from top to bottom. 
The prompts are listed below in the same order. 
\begin{enumerate}[leftmargin=1.2em,itemsep=2pt]
  \item Single continuous 5.167-second photorealistic cinematic shot. In a beautiful sunlit garden art studio filled with vivid pink roses, rich green leaves and colorful paint jars, a sweet-looking adult Chinese woman in her mid-twenties with long, glossy dark hair is painting at a wooden easel. She wears a softly flowing cream blouse with a pastel blue apron, and her expression is warm, focused and cheerful. Use a steady medium shot that clearly shows her face, her painting hand and the front of a small white canvas side by side. On the canvas are the three large, clear uppercase English letters SEE, painted in thick cobalt-blue brushstrokes. She carefully moves her brush to complete a short stroke on the final E, then lowers the brush slightly and smiles at her painting. Keep the word SEE facing the camera, fully visible and readable throughout the shot. Warm natural sunlight, lush saturated colors, balanced contrast, attractive cinematic composition, realistic eyes and skin texture, natural hand and hair movement, consistent face and canvas. Sound: soft brush strokes, distant birds and gentle rustling leaves. No cuts, camera shake, extra words, logos, watermarks, speech or music.

    \item Single continuous 5.167-second photorealistic cinematic portrait. A handsome adult man in his early thirties with a strong jaw, short dark hair and a neatly groomed full beard stands on a sunlit mountain overlook, wearing a dark fitted jacket over a plain shirt. In a steady medium close-up, a light breeze gently moves his hair and jacket. He turns his head slightly toward the camera and gives a relaxed, confident smile. Warm late-afternoon light brings out the natural texture of his skin and beard, with distant mountains softly out of focus. Natural facial movement, realistic eyes and consistent facial features. Sound: soft wind and distant birds. No cuts, readable text, logos, watermark, speech or music.

  \item Single continuous 5.167-second cinematic shot. An elegant stone castle stands in a lush valley as thousands of crimson rose petals swirl upward around its tallest tower. The petals form a broad graceful spiral without damaging the architecture, and warm afternoon sunlight passes through their translucent edges. A narrow river reflects the moving red pattern beneath the castle bridge. The camera slowly cranes upward from the river toward the tower, keeping the castle's complete outline visible. Sound: a soft rising wind, rustling petals, and a restrained orchestral phrase. No cuts, readable text, logos, or watermarks.

    \item Single continuous 5.167-second cinematic shot. A tall reusable rocket descends vertically toward a broad landing platform on a calm ocean at dawn. Its landing legs are fully extended, and a controlled golden engine plume illuminates rising mist beneath the vehicle. The rocket lowers steadily through the final few meters while the horizon remains level and distant clouds glow pink. The camera holds a stable wide three-quarter view from a nearby observation vessel, showing the entire rocket and platform. Sound: a deep controlled engine roar and soft ocean waves. No cuts, readable text, logos, or watermarks.

  \item Single continuous 5.167-second cinematic shot. A grand Disneyland fairy-tale castle glows beside a still lagoon at blue hour, surrounded by an illuminated amusement park. A coordinated fan of golden fireworks rises behind the highest tower and blossoms into enormous sparkling flowers, reflecting clearly across the water. Small silhouettes on the distant promenade remain secondary to the castle and sky. The camera slowly advances from the lagoon toward the castle in a perfectly steady wide shot. Sound: a few resonant firework booms and a gentle celebratory orchestral swell. No cuts, readable text, logos, or watermarks.
  
  \item Single continuous 5.167-second cinematic shot. A rugged exploration rover drives slowly across a red Martian plain toward a distant canyon as an immense dust storm gathers behind it. Its six wheels roll over small rocks, and a rotating sensor mast catches a sharp highlight from the low sun. A thin curtain of red dust flows around the vehicle without hiding its detailed mechanical structure. The camera tracks close to the ground beside the rover, keeping the full vehicle and approaching storm visible. Sound: soft machinery, gritty wind, and rolling stones. No cuts, readable text, logos, or watermarks.

  \item Single continuous 5.167-second cinematic shot. A massive copper-and-cream airship departs from a cliffside steampunk harbor at sunset. Rows of slowly turning propellers pull it forward as thick mooring ropes release and small clouds of white steam escape from brass vents. Ornate clockwork cranes and domed hangars remain visible on the stone platform behind it. The camera drifts backward beside the airship's bow, showing the entire vessel clearing the harbor and moving over a deep mountain valley. Sound: rhythmic propellers, steam hisses, and distant harbor bells. No cuts, readable text, logos, or watermarks.

  \item Single continuous 5.167-second cinematic shot. A diver in a vivid orange dry suit swims slowly beneath the translucent ceiling of a vast ice cave. Long blue icicles descend into the clear water, and the diver's torch reveals delicate bubbles trapped inside ancient layers of ice. A small stream of air bubbles rises from the mask as the diver passes through a broad illuminated opening. The camera tracks smoothly beside the diver, keeping the whole body visible within the monumental frozen space. Sound: muffled breathing bubbles and low underwater ambience. No cuts, readable text, logos, or watermarks.

  \item Single continuous 5.167-second cinematic shot. A colossal red octopus moves gracefully between the marble towers of an ancient city submerged in clear blue water. One broad arm curls around a broken arch while the others flow naturally over coral-covered steps, releasing a gentle cloud of sand. Sunbeams penetrate the water and illuminate mosaic floors beneath the creature. The camera tracks slowly through an adjacent colonnade, maintaining a wide view of the octopus and the lost city's scale. Sound: a deep underwater ambience and faint shifting stones. No cuts, readable text, logos, or watermarks.

  \item Single continuous 5.167-second photorealistic cinematic portrait. A beautiful adult woman in her late twenties with long flowing chestnut hair stands in a sunlit garden, wearing a simple cream linen blouse. In a steady medium close-up, sunlight filters through green leaves behind her while a gentle breeze moves a few strands of her hair. She turns naturally toward the camera and smiles warmly, her eyes catching the soft golden light. Natural skin texture, realistic eyes and consistent facial features, shallow depth of field with bright flowers softly blurred in the background. Sound: soft rustling leaves and distant birds. No cuts, readable text, logos, watermark, speech or music.

  \item Single continuous 5.167-second cinematic shot. An ancient mountain temple floats above dense white clouds, connected to neighboring peaks by narrow stone bridges. A colossal bronze bell suspended beneath the main pavilion swings once in slow motion, its engraved surface catching a warm beam of dawn sunlight. Golden dust and drifting cherry petals tremble in the air around the bell. The camera slowly advances along one bridge toward the pavilion, keeping the temple architecture stable and clearly defined. Sound: one immense sustained bell tone and soft high-altitude wind. No cuts, readable text, logos, or watermarks.

\end{enumerate}

\vspace{6pt}
\textbf{Figure 4 – Case Study.}
\begin{enumerate}[leftmargin=1.2em,itemsep=2pt]
  \item An adult dancer in a deep blue flowing skirt makes one slow turn on a wooden studio floor, then settles into a balanced pose. Tall windows cast broad bands of afternoon light. Full-body framing with a gentle camera arc, one continuous shot.

  \item integrated multimodal description: [Shot 1] Cinematic, a close-up, slow push-in shot focuses tightly on a vibrant parrot with iridescent blue and emerald-green feathers. The bird is positioned squarely in the center foreground, its textured plumage catching soft, warm directional light from the left. Behind it, a heavily blurred, out-of-focus background reveals the warm golden glow of a standing room lamp and the vague, dark silhouette of a wooden chair. The parrot tilts its head with quick, jerky avian movements, its sharp, curved black beak slightly parting. It swivels its vivid, yellow-ringed eye directly toward the lens, holding its gaze for a split second, and then dramatically opens its mouth wide, revealing a thick, dark, textured tongue. After this brief display, the bird abruptly snaps its beak shut, puffing the green feathers around its neck slightly as it subtly shifts its weight on an unseen perch.

overall soundscape: A quiet indoor room tone forms the baseline, overlaid with the distinct, dry clicking of the parrot's beak as it moves its head. A subtle, soft rustle of feathers is clearly heard when the bird shifts, culminating in a pronounced, raspy squawk when it opens its mouth wide, followed immediately by a sharp clack as the heavy beak snaps shut.

non diegetic music: N/A

    \item   A fennec fox sits on a wind-shaped sand dune, raises its large ears, and blinks as a thin veil of sand skims past. Warm golden light outlines its pale fur. Intimate low-angle close-up with distant dunes softly blurred, a single continuous shot.

    \item integrated multimodal description: [Shot 1] Cinematic, close-up, the camera executes a slow push-in over a brightly patterned, multi-colored geometric tablecloth. In the center of the frame rests a plain, round baked cookie. To the right of the pastry sits a small white ceramic bowl filled with glossy, vibrant red icing. The visible hands and lower torso of a baker are framed in the shot, showing the person wearing a black-and-white striped cotton apron. Soft, warm directional light from an off-screen source to the left casts gentle shadows, highlighting the woven textures of the fabric and the liquid sheen of the icing. The baker's right hand holds a small, pointed wooden stick. With careful, deliberate movements, the baker brings the icing-coated tip of the stick down onto the cookie's surface and begins to apply the sweet glaze in a continuous circular motion. The hand gracefully guides the tool around, leaving a thick, perfectly formed swirl pattern of bright red icing expanding from the center toward the edge. As the intricate swirl is completed, the baker gently lifts the stick, causing a tiny thread of icing to stretch and break, while their left hand rests softly on the colorful tablecloth to stabilize the workspace.

overall soundscape: Quiet ambient room tone is present, accompanied by the distinct, continuous rustling of a cotton apron as the baker leans slightly. In the foreground, the soft, wet, sticky sound of thick icing being manipulated and spread is clearly heard, punctuated by a faint, dull tap when the wooden stick makes direct contact with the hard crust of the cookie.

non diegetic music: Solo acoustic guitar, slow tempo, featuring a warm and gentle fingerpicked melody with no percussion, maintaining a calm, sustained acoustic resonance.
\end{enumerate}

\vspace{6pt}
\textbf{Figure 6/7 – Case Study.}
\begin{enumerate}[leftmargin=1.2em,itemsep=2pt]
  \item A dignified elderly man with a full head of thick unruly silver-white hair, very bushy eyebrows, a dense long white beard and a thick mustache sits beside a large window in an old wood-paneled room. His weathered face has deep forehead lines, pronounced crow's feet, fine wrinkles around his eyes and detailed natural skin texture. In a chest-up three-quarter portrait, he slowly turns his head a little toward the camera and gives a small warm smile. Soft side light reveals individual hairs and facial creases; the entire head and beard remain in frame, with a plain knitted cardigan and a softly blurred wooden chair behind. Sound: faint breathing, a gentle clothing rustle and quiet indoor ambience. Single continuous five-second photorealistic shot at natural speed, fixed camera. One simple action, stable subject identity, realistic material detail and consistent lighting. No cuts, montage, captions, readable text, logos, watermark, speech, or music.

\end{enumerate}

\vspace{6pt}
\textbf{Figure 8/13 -- Additional Ablation Study.}
\begin{enumerate}[leftmargin=1.2em,itemsep=2pt]
  \item integrated multimodal description: [Shot 1] Cinematic, medium shot with a slow Push In. In a brightly lit outdoor garden bed, a young girl wearing a light blue cotton dress and a bright yellow hair clip tying back her dark hair kneels in the center foreground. She is positioned next to a large, robust plant with vibrant, broad green leaves, growing directly out of a layer of dark brown wood mulch. Standing slightly behind her to the right in the midground is another young child, wearing a red-and-white striped short-sleeve shirt and denim shorts. Warm, natural afternoon sunlight shines down, casting soft, dappled shadows across the mulch and illuminating the translucent edges of the large leaves. The kneeling girl gently touches the wide green leaves with her fingers, leaning her head forward and tilting her chin to examine the textured veins closely. The child in the striped shirt shifts their weight slightly from foot to foot, quietly observing her from a few steps away. Several other lush green plants blur softly in the background as the camera inches closer, emphasizing the girl's careful, quiet inspection of the foliage.
    \newline
    overall soundscape: A tranquil outdoor ambience featuring the gentle, airy rustling of background foliage in a light breeze and the distinct, high-pitched chirping of nearby songbirds. In the foreground, the audible, crisp friction of the thick green leaf is clearly heard as the girl's fingers trace its surface, accompanied by a soft, dry crunch of wood mulch as the standing child subtly shifts their footing.
    \newline
    non diegetic music: Solo acoustic guitar, slow tempo, playing a gentle and bright pastoral melody with soft, rhythmic fingerpicking.

  \item integrated multimodal description: [Shot 1] Cinematic, medium shot, the camera executes a tracking shot, moving backward as a man in his late 30s with neatly styled hair walks confidently toward the lens along a plush red carpet. He is dressed in a sharp, tailored navy blue suit, a crisp white button-down shirt, and a vibrant orange tie. He maintains a warm, engaging smile, turning his head to acknowledge the crowd. He extends his right hand to shake hands with someone off-screen to his left, before transitioning to a friendly wave with his left hand toward the right side of the frame. The background is densely packed with a blurred crowd of spectators and photographers, their silhouettes and the screens of their raised smartphones creating a lively atmosphere, punctuated by frequent, sharp bursts of bright white camera flashes that illuminate his face and suit.
    \newline
    overall soundscape: The ambient roar of an excited crowd creates a constant background texture, mixed with the distinct, rapid-fire clicking sound of multiple camera shutters. The soft, rhythmic thuds of leather dress shoes striking the red carpet are audible in the foreground, layering with occasional indistinct, enthusiastic shouts from the fans.
    \newline
    non diegetic music: An upbeat, energetic pop instrumental track featuring a driving percussion beat and sharp, triumphant brass accents, maintaining a consistent high tempo throughout the clip.
\end{enumerate}

\vspace{6pt}
\textbf{Figure 9 -- Case Study.}
\begin{enumerate}[leftmargin=1.2em,itemsep=2pt]
  \item integrated multimodal description: [Shot 1] Cinematic, in a high-angle wide shot, the camera slowly pans right across a sprawling, vibrant amusement park bathed in bright, direct afternoon sunlight that casts crisp shadows across the grounds. A massive network of interlocking roller coasters dominates the skyline: on the left, a bright red steel coaster features a train of cars rapidly descending a steep drop; in the midground, a twisting yellow coaster track weaves through structural supports; and toward the right, a towering green coaster displays large, sweeping loop-de-loops. Scattered among the massive coasters are other colorful rides and attractions, including a slow-moving white Ferris wheel and a distant spinning carousel. The park's perimeter is densely bordered by lush, leafy green trees and the sleek glass facades of modern city buildings. Down at ground level, dozens of tiny park visitors---wearing casual, brightly colored summer clothing like t-shirts, tank tops, and shorts---stroll leisurely along the wide paved pathways, pointing up at the towering rides and clustering near attraction entrances.\newline
  overall soundscape: Loud, thrilled screams and cheers from roller coaster riders pierce the air, accompanied by the heavy, rhythmic metallic clattering and deep roaring of coaster trains speeding over steel tracks. A steady, pronounced background wash of lively crowd murmurs, shuffling footsteps on pavement, and the faint mechanical whirring of spinning rides creates a bustling, immersive park ambiance.\newline
  non diegetic music: Upbeat, fast-paced orchestral music featuring energetic brass melodies, bright glockenspiel accents, and lively snare drum rhythms, creating a festive and adventurous atmosphere.

  \item Single continuous five-second photorealistic shot at natural speed. At a simple lunch counter, a cook scoops one serving of steamed rice from a pot into a plain ceramic bowl. Frame bowl and scoop, folded cloth in front, and an uncluttered kitchen behind. Sound: Rice settling into the bowl and a quiet pot lid clink. Keep the principal action clear and the background secondary. Believable physical contact and consistent objects; no cuts, montage, captions, readable text, logos, watermark, speech, or added soundtrack.

  \item integrated multimodal description: [Shot 1] Cinematic, opening with a steady Zoom Out from a close-up of an adult on-screen male with shoulder-length wavy dark hair and a thick, bushy beard, wearing a loosely buttoned blue linen shirt. The soft, flat natural daylight from an overcast sky casts even, shadowless illumination across his expressive face. Positioned in the center of the frame, the man (S1) looks directly into the lens, his eyebrows raising enthusiastically as his facial expression shifts into a warm smile and he says, \textless{}d\textgreater{}[English] The weather here is incredibly peaceful today.\textless{}/d\textgreater{} As he speaks, the continuous widening of the focal length transitions the framing into a medium-wide shot, revealing that he is standing on an elevated wooden balcony with a sturdy railing. The expanded view uncovers a lush coastal environment stretching out behind him, featuring a bright turquoise swimming pool overlooking a dark, sprawling ocean. Tall green palm trees sway subtly near a weathered wooden fence along the property line, completing the serene daytime setting under the grey, cloud-covered sky.\newline
  overall soundscape: Gentle, rhythmic crashing of ocean waves in the background, accompanied by the soft, continuous rustling of palm fronds in the wind. The dominant foreground sound is the man's clear, warm, medium-pitched voice, with a subtle, distinct fabric rustle as his shoulders shift during his speech.\newline
  non diegetic music: N/A

  \item Single continuous five-second photorealistic shot at natural speed. In a grassy park, a medium-sized dog jumps once to catch a soft flying disc and lands on all four paws. Keep the full dog visible, grass in front, and a few distant trees behind. Sound: Paws on grass, a soft disc bite, distant park ambience. Keep the principal action clear and the background secondary. Believable physical contact and consistent objects; no cuts, montage, captions, readable text, logos, watermark, speech, or added soundtrack.
\end{enumerate}

\vspace{6pt}
\textbf{Figure 11 -- Case Study.}
\begin{enumerate}[leftmargin=1.2em,itemsep=2pt]
  \item integrated multimodal description: [Shot 1] Cinematic, starting with a close-up shot, the camera focuses on crystal-clear blue water violently cascading down a dark, heavily textured rocky cliff face, sending up fine droplets of white spray. The camera steadily zooms out with a smooth, continuous motion, gradually expanding the frame to a wide shot that reveals the full, majestic scale of the towering waterfall. As the view widens, the massive torrent of water is seen plunging from a significant height into a turbulent, frothy pool below. The waterfall is tightly framed by a dense, vibrant green forest, with thick moss, leafy ferns, and towering trees clinging to the steep gorge walls in a completely remote wilderness setting. Bright, natural daylight filters down from the sky above, illuminating the rushing water and creating a soft, glowing haze within the airborne mist that hovers around the base of the falls.
    \newline
    overall soundscape: A continuous, loud roar of cascading water dominates the foreground, layered with crisp, distinct splashing and a steady hiss from the airborne spray. As the view expands, the deep, resonant boom of the heavy water impacting the pool below becomes clearly heard, complemented by a faint, subtle rustling of wind through the surrounding dense foliage.
    \newline
    non diegetic music: A slow-tempo, ambient orchestral track featuring a sustained, low cello drone and a gradual, subtle swell of airy strings that enhances the majestic scale of the landscape without overpowering the natural sounds.

  \item integrated multimodal description: [Shot 1] Cinematic, medium-wide static shot. A man in his thirties with short dark hair, wearing a vibrant yellow short-sleeved cotton shirt and a silver metallic wristwatch on his left wrist, stands on a paved backyard path. He holds a dark green rubber garden hose with both hands, directing a steady, high-pressure stream of water downward onto a heavy-duty rectangular metal grate resting flat on the concrete. The camera holds a static shot while the man systematically sweeps the hose back and forth to rinse dark sediment from the metal slats. In the background, a lush green grassy lawn stretches out, framed by a bright green plastic trash can standing near an exterior wall where a white, weathered air conditioning unit is mounted. Natural daylight illuminates the scene from above, casting soft, diffuse shadows on the ground.
    \newline
    overall soundscape: The dominant sound is the rhythmic, forceful hiss of water spraying from the nozzle, layered with the clear metallic clatter of the stream striking the metal grate. Distant suburban ambient noises of light wind rustling through the grass and a faint, muffled hum of the air conditioning unit provide a consistent background texture.
    \newline
    non diegetic music: N/A
\end{enumerate}

\vspace{6pt}
\textbf{Figure 12 -- Case Study.}
\begin{enumerate}[leftmargin=1.2em,itemsep=2pt]
  \item integrated multimodal description: [Shot 1] Cinematic, wide shot, high angle, tracking shot. The camera tracks forward at a steady speed, matching the pace of a glossy black sedan driving down the exact center of a dark asphalt road. The car, gleaming under the bright, direct sunlight of a cloudless blue sky, is the sole moving object in the vast landscape. The road stretches perfectly straight toward the vanishing point, bisecting a sprawling, arid desert. The surrounding terrain is covered in patches of golden-brown dry grass, punctuated only by a few scattered, low-lying, dusty green trees with gnarled branches. Heat waves subtly shimmer off the pavement in the far distance. The black car maintains a smooth, unwavering trajectory, its dark metallic surface reflecting the endless sky above, as the camera continuously follows its path through the desolate, completely landmark-free environment.
    \newline
    overall soundscape: The low, steady hum of a car engine is clearly heard in the foreground, accompanied by the continuous, rhythmic friction of rubber tires rolling across dry asphalt. A steady, dry wind continuously rushes past the microphone, lightly rustling the sparse desert grass in the background.
    \newline
    non diegetic music: Slow, rhythmic acoustic guitar strumming layered over a low, sustained electric bass drone, maintaining a steady, sparse tempo with no percussion.

  \item integrated multimodal description: [Shot 1] Cinematic, the camera holds a static medium close-up shot on a large bathroom vanity mirror, capturing the direct reflection of a young adult woman positioned in the center of the frame. The woman has pale skin, a focused expression, and dark brown hair pulled back into a neat ponytail, and she is wearing a casual black and white horizontally striped cotton shirt. Behind her in the bright reflection, the bathroom walls are completely covered in pristine white glossy tiles, and a white-framed window on the left allows soft, natural daylight to stream in, evenly illuminating her face and the clean space. The woman begins with her hands raised, actively massaging a visible dollop of thick white styling cream into the trailing length of her ponytail. She then drops her right hand briefly out of the bottom edge of the frame and immediately brings up a black bristled paddle brush. Maintaining steady, unwavering eye contact with her own reflection, she proceeds to pull the black brush rhythmically down through her cream-coated hair. Her shoulders shift and dip slightly with each deliberate downward stroke of the brush.
    \newline
    overall soundscape: The faint, hollow room tone of a reverberant tiled bathroom establishes the acoustic space. In the foreground, the distinct, wet squishing friction of thick cream being rubbed into hair is clearly heard. A soft, muffled plastic clack occurs as the brush is picked up, which seamlessly transitions into the loud, prominent, coarse scraping sound of rigid bristles repeatedly gliding through the dense, wet ponytail.
    \newline
    non diegetic music: N/A
\end{enumerate}

\vspace{6pt}
\textbf{Figure 14 -- Case Study.}
\begin{enumerate}[leftmargin=1.2em,itemsep=2pt]
  \item integrated multimodal description: [Shot 1] Cinematic, a wide shot from a low angle at the ocean surface looking across a vast expanse of turquoise water. A group of four swimmers, two men and two women in their late twenties, wearing colorful nylon swimsuits in shades of navy, bright coral, and seafoam green, are bobbing in the water. The sun, positioned high in the clear azure sky, casts brilliant, glinting highlights across the rolling surface of the sea. White-capped waves crash rhythmically around the group, causing the water to splash and churn in the foreground. The camera holds a static shot, capturing the natural buoyancy of the swimmers as they bob up and down with the gentle swells, their hair matted and wet with saltwater, while the horizon line remains steady in the upper third of the frame.
    \newline
    overall soundscape: The constant, rhythmic sound of crashing surf dominates the atmosphere, with the wet, hollow thuds of breaking waves clearly heard against the group. The sound of water splashing and bubbling around the swimmers is audible, accompanied by the muffled, rhythmic breathing of the group as they tread water, providing a constant, textured background to the powerful, rolling ocean swells.
    \newline
    non diegetic music: N/A

  \item integrated multimodal description: [Shot 1] Cinematic, a wide shot captures a solitary circular tent centered in a vast, snow-covered clearing at night, the structure illuminated from within by a warm, glowing yellow light that radiates through its white, heavy-canvas exterior walls, while the dark, towering silhouettes of pine trees border the frame against a deep navy-blue sky where thousands of stars appear as elongated, arcing white streaks indicating a long-exposure effect, as the camera holds a static shot throughout.
    \newline
    overall soundscape: A low-frequency, muffled wind hums steadily across the frozen landscape, accompanied by the distinct, soft crunch of settling snow and an occasional faint, sharp crack of freezing wood from the distant treeline.
    \newline
    non diegetic music: A minimal, ambient synth pad with a low-register drone and delicate, crystalline high-frequency chimes that slowly shimmer and sustain throughout.

  \item integrated multimodal description: [Shot 1] Cinematic, close-up shot, static camera. A young child with small, fair-skinned hands and fingers wears a short-sleeved cotton light blue shirt. The child is focused on a textured green painted wooden table. On the table, a high-quality wooden train set features interlocking track pieces. The child's right hand moves a small blue wooden engine with a painted white circle containing the number "1" on its front, which is coupled by a small magnetic hitch to a sleek silver-painted wooden carriage behind it. The hand guides the train set smoothly along the dark-grooved wooden tracks. In the soft-focus background, the warm glow of a desk lamp provides gentle, diffuse side lighting that highlights the wood grain of the toys and the texture of the child's skin.
    \newline
    overall soundscape: The soft, rhythmic clatter of wooden wheels rolling against wooden tracks is clearly heard, punctuated by the faint, distinctive magnetic clicking sound as the two train cars shift slightly while moving. Subtle room tone hums underneath the foreground action of the wooden train set traversing the table surface.
    \newline
    non diegetic music: N/A

  \item integrated multimodal description: [Shot 1] Cinematic, a low-angle static shot looking straight up through a dense canopy of towering, vibrant green deciduous trees. The camera slowly tilts up towards the zenith of the sky, capturing the interplay of light and shadow. Sunbeams, bright and sharp, pierce through the overlapping layers of emerald and lime-green leaves, creating a shimmering, dancing pattern of golden light known as light dapple on the foliage. The branches sway rhythmically in a gentle breeze, causing the leaves to flutter and collide. The composition remains focused on the organic textures of the bark and the translucent quality of the sun-drenched leaves as they fill the frame, culminating in a concentrated, high-contrast view of the brilliant white-gold sunburst peering through the center of the canopy foliage.
    \newline
    overall soundscape: The ambient sound of wind rustling through dense tree branches is constant, with the rhythmic, soft clatter of overlapping leaves audible in the foreground. A distinct, light high-pitched whistling of wind passing through the narrow gaps between branches is heard throughout the shot, punctuated by the occasional faint snap of a dry twig shifting in the canopy.
    \newline
    non diegetic music: A delicate, ambient soundscape featuring a single ethereal synthesizer pad at a slow, sustaining tempo, accompanied by the subtle, glassy resonance of a crystal singing bowl that slowly fades in and out to match the visual luminosity.

  \item integrated multimodal description: [Shot 1] Cinematic, a side-angle medium shot, the camera tracks alongside a young athletic woman riding a sleek black track bicycle at high speed. She is dressed in a tight-fitting black and white spandex cycling suit, complete with a white aerodynamic teardrop helmet and dark tinted sports sunglasses. Her body is hunched low over the drop handlebars in an aggressive, aerodynamic racing tuck, and her legs drive the pedals in a rapid, continuous blur. Her visible lower face shows intense concentration, with her jaw set firmly as she breathes rhythmically. Bright overhead stadium lighting casts sharp, crisp highlights across the smooth surface of her helmet and the glossy frame of the bike. Behind her, the background is heavily blurred with a shallow depth of field, revealing the sloped wooden boards of an indoor velodrome zipping past, along with indistinct, out-of-focus streaks of seated spectators in the sidelines. She maintains her furious pedaling pace, leaning slightly inward as the camera steadily holds her centered in the frame throughout the sprint.
    \newline
    overall soundscape: A continuous, loud whirring from the bicycle's aerodynamic wheels slicing through the air dominates the foreground, layered with the rapid, pronounced clicking of the bike's drivetrain and chain. Beneath this, an audible, low-pitched rumble reverberates from the thin tires rolling fast across the wooden track. A steady wash of muffled, echoing crowd cheers and ambient stadium murmurs fills the distant background, continuously blending with a sharp, rushing whoosh of wind passing by.
    \newline
    non diegetic music: A driving, high-energy electronic synthesizer bassline paired with a rapid, pulsing drum machine beat, fast tempo, driving relentless forward momentum and intense athletic focus.

  \item integrated multimodal description: [Shot 1] Cinematic, extreme close-up, static shot. A large, vibrant red octopus with distinctive white circular spots across its mantle occupies the center of the frame, its eight textured tentacles undulating rhythmically against the coarse, black mesh of a fishing net. The net is stretched taut, secured by fraying blue nylon rope to the corner of a textured blue plastic container visible in the blurred foreground. The lighting is crisp and cool, suggesting an overhead industrial LED source that catches the glistening moisture on the octopus's skin and the sharp weave of the net. As the cephalopod shifts, its suckers contract and release against the mesh. At the bottom center of the frame, a block of white, sans-serif foreign language text reads: "OCTOPUS VULGARIS".
    \newline
    overall soundscape: The wet, rhythmic slapping of tentacles against the plastic container is clearly heard, followed by the faint, dry rasp of the coarse black net sliding against the blue plastic surface. A constant, low-frequency hum of ambient water filtration and bubbles underscores the movement.
    \newline
    non diegetic music: A low-tempo, ambient soundscape featuring a single, sustained deep synth bass note and occasional rhythmic water-drop percussion, providing a sense of depth and submerged atmosphere.

  \item integrated multimodal description: [Shot 1] Cinematic, a wide shot from a slightly high angle, the camera slowly trucks right to follow the movement of a small brown rhesus monkey underwater. The monkey is in the center of the frame, limbs splayed as it paddles its arms and kicks its legs in a rhythmic, swimming motion to navigate the clear, turquoise water. Bubbles stream from its nose and coat its brown fur, which ripples slightly in the current. The background reveals the tiled blue walls and floor of an indoor pool, with the soft, refracted sunlight filtering from above, creating shifting caustic light patterns across the monkey's back and the pool floor. The monkey blinks its eyes, looking toward the camera briefly before continuing its underwater breaststroke.
    \newline
    overall soundscape: The underwater environment is dominated by a muffled, low-frequency hum of circulating water. The rhythmic splashing of the monkey's limbs is audible as distinct, dampened thuds and bubbly swishing sounds. Tiny, crisp clinking sounds of bubbles popping occur intermittently near the surface of the pool.
    \newline
    non diegetic music: N/A
\end{enumerate}

\vspace{6pt}
\textbf{Figure 15 -- Case Study.}
\begin{enumerate}[leftmargin=1.2em,itemsep=2pt]
  \item integrated multimodal description: [Shot 1] Cinematic, a medium side-profile shot captures a massive, solitary black gorilla moving steadily on all fours across a vibrant, well-maintained lush green field. The camera executes a tracking shot to follow the creature's smooth, rhythmic gait from left to right. The gorilla's thick, coarse black fur creates soft highlights under the bright, natural overhead sunlight that bathes the grass. Its large knuckles press firmly into the short, manicured blades with each step, showcasing a calm and relaxed demeanor as it traverses the open space. The background consists of soft-focus greenery that blends into a horizon line, ensuring the gorilla remains the sole focus of the scene.
    \newline
    overall soundscape: The audible, heavy thudding of the gorilla's knuckles impacting the packed earth and grass is clearly heard with each step. This is accompanied by the pronounced, crisp rustle of long green blades brushing against the animal's thick fur. A gentle, continuous sound of a light breeze passing through the open field lingers in the background.
    \newline
    non diegetic music: A low-tempo, deep percussive bass pulse plays to emphasize the heavy weight and steady movement of the gorilla, with no melody to maintain a naturalistic documentary tone.

  \item integrated multimodal description: [Shot 1] Cinematic, medium shot with a slow Push In. In a brightly lit outdoor garden bed, a young girl wearing a light blue cotton dress and a bright yellow hair clip tying back her dark hair kneels in the center foreground. She is positioned next to a large, robust plant with vibrant, broad green leaves, growing directly out of a layer of dark brown wood mulch. Standing slightly behind her to the right in the midground is another young child, wearing a red-and-white striped short-sleeve shirt and denim shorts. Warm, natural afternoon sunlight shines down, casting soft, dappled shadows across the mulch and illuminating the translucent edges of the large leaves. The kneeling girl gently touches the wide green leaves with her fingers, leaning her head forward and tilting her chin to examine the textured veins closely. The child in the striped shirt shifts their weight slightly from foot to foot, quietly observing her from a few steps away. Several other lush green plants blur softly in the background as the camera inches closer, emphasizing the girl's careful, quiet inspection of the foliage.
    \newline
    overall soundscape: A tranquil outdoor ambience featuring the gentle, airy rustling of background foliage in a light breeze and the distinct, high-pitched chirping of nearby songbirds. In the foreground, the audible, crisp friction of the thick green leaf is clearly heard as the girl's fingers trace its surface, accompanied by a soft, dry crunch of wood mulch as the standing child subtly shifts their footing.
    \newline
    non diegetic music: Solo acoustic guitar, slow tempo, playing a gentle and bright pastoral melody with soft, rhythmic fingerpicking.

  \item integrated multimodal description: [Shot 1] Cinematic, a macro close-up holds a static shot on a person's hand gently supporting a vibrant green leaf. The shallow depth of field precisely focuses on a plump caterpillar with striking yellow and black stripes resting on the leaf's surface. The pale, unadorned fingers of the hand remain perfectly steady in the foreground, anchoring the composition. The caterpillar moves slowly, its segmented body undulating as it creeps forward along the leaf's central vein. Soft, diffused natural daylight illuminates the scene from above, catching the subtle textures of the caterpillar's skin and the delicate network of plant veins. Behind this highly detailed foreground, the background is heavily blurred into smooth bokeh, displaying the warm, rich brown tones and linear grain of a wooden surface.
    \newline
    overall soundscape: A very quiet outdoor ambience features the gentle, continuous whisper of a soft breeze and isolated, distant bird chirps. A delicate, highly microscopic dry rustling sound is faintly audible in the extreme foreground, synchronized with the caterpillar's tiny legs shifting against the crisp surface of the leaf.
    \newline
    non diegetic music: A solo acoustic guitar plays a slow, minimal, and warm melody with sustained, softly plucked notes, accompanied by a very faint, airy ambient drone.

  \item integrated multimodal description: [Shot 1] Cinematic, close-up shot, static camera framing a person's hands holding a small, round, white dough ball in the center of the frame. The hands, with pale skin and clean fingernails, belong to an adult, and the person wears a dark blue cotton sweater sleeve partially visible at the wrists. The background is a soft, out-of-focus indoor space with warm ambient light coming from the top left, suggesting a kitchen or dining area. The person's fingers gently press into the soft, matte-white surface of the dough. Suddenly, the hands pull outward, tearing the dough in half to reveal a bright, textured, yellow, crumbly filling inside. As the two halves are pulled further apart, thin, sticky strands of the yellow substance stretch between them, catching the light as they elongate. The camera remains fixed on the texture and the stretching motion until the end of the clip.
    \newline
    overall soundscape: The soft, muffled sound of fabric rustling against fabric is heard as the hands move, followed by a faint, wet, squishing sound as the dough is torn apart. A delicate, sticky, snapping sound is audible as the yellow filling stretches and separates, trailing off into the quiet ambient room tone.
    \newline
    non diegetic music: N/A

  \item integrated multimodal description: [Shot 1] Cinematic, close-up, the camera holds a static shot on a smooth black surface where baking preparation is underway. A clear glass mixing bowl sits on the right, and a glass measuring cup filled with fine white flour rests on the left. The fair-skinned right hand of an off-screen person, with the cuff of a dark grey cotton sweater visible, enters the frame holding a bright red plastic spoon. The hand dips the red spoon into the measuring cup, scoops up a heaping mound of the white flour, and steadily carries it over to the mixing bowl. The wrist twists to tilt the spoon, smoothly pouring the powdery flour into the bowl, where it forms a soft white peak. Warm overhead lighting casts soft, curved reflections on the glass rims and vividly highlights the stark red of the spoon and the bright white flour against the dark background.
    \newline
    overall soundscape: A quiet ambient room tone is present. A distinct, dry rustle is clearly heard as the red plastic spoon scoops into the powdery flour, accompanied by a light, sharp scrape of plastic against the glass measuring cup. This transitions into a soft, breathy swoosh and a gentle patter as the flour is poured from the spoon and settles into the glass bowl.
    \newline
    non diegetic music: N/A

  \item integrated multimodal description: [Shot 1] Cinematic, a close-up shot pushes in slowly on a thick wooden cutting board resting on a countertop. An adult's hands dominate the center frame; the left hand is protected by a thick, heavy-duty white cotton glove, while the bare right hand tightly grips the dark wooden handle of a heavy steel kitchen cleaver. The gloved left hand firmly stabilizes a large, bright green durian with a fiercely spiky exterior. The right hand wedges the sharp edge of the cleaver into a seam at the top of the fruit. With a deliberate, forceful downward twist of the knife blade, the person splits the durian in half. The thick, prickly green rind breaks outward and separates, smoothly revealing the plump, creamy yellow pods of durian flesh securely nested inside. The background is heavily blurred by a shallow depth of field, but the soft, out-of-focus shapes of warm gray kitchen backsplash tiles and wooden cabinetry clearly suggest a home kitchen setting. Soft, warm overhead lighting illuminates the workspace, casting a sharp metallic gleam along the flat of the cleaver and highlighting the glossy, rich texture of the newly exposed yellow fruit.
    \newline
    overall soundscape: A sharp, heavy metallic thunk is clearly heard as the steel cleaver wedges into the durian, transitioning immediately into a pronounced, fibrous cracking and deep tearing noise as the thick, spiky rind is forcefully pried apart. A faint, moist rustle accompanies the exposure of the sticky yellow flesh, all set against the continuous, subtle low-frequency room hum of a quiet kitchen.
    \newline
    non diegetic music: N/A

  \item integrated multimodal description: [Shot 1] Cinematic, in a medium-wide tracking shot at a low angle, the camera tracks a dusty, matte-black off-road jeep as it navigates a rugged wilderness environment. The jeep, heavily coated in a thick layer of fine brown dust along its side panels and wheel wells, drives slowly and carefully forward along a narrow, uneven dirt road. Flanking the path on both sides are massive, jagged grey boulders. The surrounding landscape is dense with tall green coniferous trees and leafy underbrush. Bright, natural sunlight filters down from above, casting dappled, moving shadows across the rocky path and the vehicle's hood. The jeep's heavy-tread tires grip the loose, rocky surface, visibly compressing the suspension as the chassis tilts slightly to maneuver over a protruding boulder. A small cloud of dry dust kicks up from behind the rear wheels as the vehicle maintains its slow, methodical crawl forward through the wild terrain.
    \newline
    overall soundscape: A deep, steady low-end rumble of a heavy vehicle engine dominates the foreground, accompanied by the loud, distinct crunching of thick rubber tires rolling and slipping over loose gravel and dry dirt. As the chassis tilts, a pronounced metallic creak from the heavy-duty suspension is clearly heard, backed by the soft rustle of dry brush and a faint, continuous breeze blowing through the surrounding pine trees.
    \newline
    non diegetic music: A slow, rhythmic acoustic guitar riff played over a steady, low-frequency floor tom drum beat, keeping a sparse and rugged instrumental arrangement with no dramatic swells.
\end{enumerate}

\vspace{6pt}
\textbf{Figure 16 -- Case Study.}
\begin{enumerate}[leftmargin=1.2em,itemsep=2pt]
  \item integrated multimodal description: [Shot 1] Cinematic, low-angle POV shot tracking the feet and lower legs of a person walking across uneven rocky terrain. The person wears black rubber sandals with sturdy straps and dark navy blue cotton-blend shorts that end above the knee. The ground is composed of jagged, moss-flecked gray stones and scattered patches of dark, reflective rainwater puddles. The camera performs a steady forward-moving Tracking Shot, keeping the rhythmic movement of the feet center-frame as they carefully navigate the slippery rocks. Each step is cautious, with the person shifting their weight to find stable footing while water splashes slightly around the edges of the sandals upon contact.
    \newline
    overall soundscape: The audio is dominated by the distinct, wet crunch of rubber sandals against grit and stone, followed by the soft, rhythmic splashing sounds as the feet step into shallow water puddles. A faint, ambient wind whistles across the open terrain, audible as a low-frequency hum throughout the duration of the clip.
    \newline
    non diegetic music: N/A

  \item integrated multimodal description: [Shot 1] Cinematic, medium shot, the camera pans right slightly to follow the movement. A woman (early 30s, slim build, brown hair pulled into a casual bun) wearing a crisp white button-down shirt and a black pleated skirt stands in the center of a cluttered but tidy laundry room. The walls behind her are covered in a vintage floral-patterned wallpaper in shades of cream and sage green. The space is illuminated by soft, natural daylight streaming from an unseen window to the left, casting gentle shadows across the room. In the left background, a small wooden stool sits beside a stiff-bristled broom leaning against the wall, while a neat pile of brown cardboard boxes occupies the back right corner. The woman bends her knees slightly, grasping the handles of a full, white woven laundry basket resting on the floor. She lifts the basket with both hands, straightening her posture, and pivots to her right. Approaching a glossy white washing machine in the right midground, she carefully hoists the basket and places it squarely on top of the appliance. As the basket makes contact, her shoulders drop in a brief moment of relaxation, and she lightly rests her hands on the basket's rim, gazing down at the machine's control panel.
    \newline
    overall soundscape: A quiet interior room tone establishes the setting, accompanied by the clear rustle of cotton clothing as the woman bends and moves. The pronounced, strained creak of woven plastic is audible as she lifts the heavy laundry basket, followed by a subtle rubbery squeak of a shoe pivoting on a hard floor. The audio culminates in a distinct, hollow metallic thud mixed with a brief plastic scrape as the basket is set firmly down onto the washing machine.
    \newline
    non diegetic music: Solo acoustic guitar, moderate tempo, playing a sparse and gentle fingerpicked melody with a warm, continuous resonance.

  \item integrated multimodal description: [Shot 1] Cinematic, a MWS of a lush, vibrant green savanna landscape under bright, natural daylight. A small brown baby rhinoceros, characterized by its wrinkled skin and two small nub-like horns, is captured mid-gallop in the foreground, kicking up faint dust as it charges energetically across the grass. In the soft-focus midground to the left, a large adult rhinoceros with textured, slate-gray skin stands stoically, its head bowed as it grazes on the tall blades of grass. Behind it, a second adult rhinoceros stands alert in the background, facing the camera with calm, steady eyes while observing the movements of the baby. The field extends toward a dense cluster of acacia trees and low-lying shrubs in the far distance, bathed in the warmth of the midday sun. The camera performs a smooth tracking shot as it moves right, keeping the playful baby rhinoceros centered in the frame while maintaining the adult rhinoceroses in the peripheral background, capturing the natural interaction within the habitat.
    \newline
    overall soundscape: The crisp, rhythmic thudding of the baby rhinoceros's hooves against the dry earth is clearly heard, punctuated by the soft, audible tearing of grass stems as the adult rhinoceros grazes in the midground. A faint, constant breeze rustles through the dry leaves of the distant trees, accompanied by the subtle, low-frequency drone of savanna insects that remains consistent throughout the scene.
    \newline
    non diegetic music: N/A

  \item integrated multimodal description: [Shot 1] Cinematic, a wide shot from a low angle on a dense woodland path, the camera performs a tracking shot as it steadily retreats in front of a dirt bike approaching at high speed. The rider (S1) is clad in a dirt-stained matte black motocross helmet, a reinforced charcoal-grey Kevlar jacket, and dark protective gloves, sitting upright on a weathered orange and black dirt bike. The bike’s circular halogen headlight emits a crisp, piercing beam that cuts through the dappled shadows of the tall, moss-covered oak trees and thick hazelnut bushes lining the narrow trail. The forest floor is blanketed in a dense layer of dry, amber-brown autumn leaves that scatter into the air as the bike's thick, treaded rear tire catches the loose soil and kicks up a cloud of fine, sun-dusted earth. The rider skillfully leans the bike into a slight curve, the engine vibrating audibly as they maintain momentum, with the camera continuously retreating along the uneven path until the bike passes close by in a blur of motion.
    \newline
    overall soundscape: The deep, rhythmic thrum of the dirt bike's combustion engine is dominant, transitioning into a sharp, high-pitched mechanical whine as the rider accelerates. The distinct crunch and rustle of dry leaves being crushed under heavy rubber tires is heard clearly, followed by the crisp sound of dry soil and debris spraying against low-hanging shrubbery as the bike speeds past.

  \item integrated multimodal description: [Shot 1] Cinematic, wide shot, the camera executes a smooth arc shot around a towering lighthouse on a rugged coastline. The lighthouse is painted brilliant white with bold black horizontal stripes, topped with a glass lantern room and a dark metal dome. It stands prominently on dark, jagged coastal rocks dotted with patches of vibrant green grass and low coastal shrubs, all set against a clear, cloudless blue sky. Natural, bright sunlight illuminates the scene, casting sharp, distinct shadows across the uneven terrain. In the foreground, the deep blue ocean swells and recedes, with gentle waves continuously crashing against the rocky shore, sending up bursts of fine white sea spray. As the camera smoothly arcs counterclockwise around the structure, the shifting perspective reveals different angles of the striped tower and a sweeping, comprehensive view of the vast oceanic horizon in the background.
    \newline
    overall soundscape: The continuous, loud crash of ocean waves hitting the rocks dominates the foreground, transitioning into the distinct hissing and splashing of sea spray and receding water. A steady, audible coastal wind sweeps through the scene, accompanied by the distant, sharp chirps and cries of seagulls.
    \newline
    non diegetic music: Slow-tempo, sustained ambient strings with a gentle, majestic swell, providing a serene atmospheric backdrop with no percussion.

  \item integrated multimodal description: [Shot 1] Cinematic, medium wide shot, slightly low angle, the camera executes a smooth tracking shot, moving alongside and slightly ahead of a bright yellow tandem kayak gliding down a wide, calm river. In the front seat sits a woman in her early thirties with shoulder-length brown hair, wearing a vibrant green windbreaker jacket and oversized tortoiseshell sunglasses. Behind her in the rear seat is an athletic man of a similar age with short dark hair, dressed in a bright red short-sleeved t-shirt, black athletic pants, and dark aviator sunglasses. The river is flanked by dense, lush green pine trees, with towering rocky mountains rising majestically in the background beneath a pristine, clear blue sky. Bright, natural midday sunlight illuminates the scene, casting sparkling, diamond-like reflections across the gently rippling water. The man firmly grips a black carbon-fiber double-bladed paddle, actively and rhythmically rowing by dipping the blades deep into the water on alternating sides. As the kayak smoothly propels forward, the woman relaxes her posture, turning her head slightly to beam a warm, joyful smile directly at the camera lens. The fabric of her jacket shifts in the gentle breeze, while the man's shoulders twist with each powerful, deliberate stroke of the paddle.
    \newline
    overall soundscape: The rhythmic, distinct splashing of the paddle blades breaking the water's surface is clearly heard in the foreground, accompanied by the gentle, continuous lapping of the river against the plastic hull of the kayak. A soft breeze creates a subtle rustle in the woman's windbreaker fabric, while distant, serene birds chirping and the faint rustling of the surrounding forest leaves fill the ambient background.
    \newline
    non diegetic music: Acoustic guitar and light percussion, moderate tempo, playing a bright, uplifting, and serene melody with no sudden swells.

  \item integrated multimodal description: [Shot 1] Cinematic, a medium shot in a lush, dense forest with sunlight filtering through the canopy, showing a group of four volunteers in beige cotton uniforms and dark green baseball caps bending over to pick up plastic litter from a ground layer of brown autumn leaves and twigs. To the left, a man in a matching uniform and cap holds a heavy-duty black trash bag open, while the others (S1, S2, S3) deposit handfuls of debris into it. In the background right, a fifth volunteer (S4) in the same attire picks up a crushed aluminum can, turning briefly to look toward the man with the bag. The camera tracks slowly backward, maintaining a steady eye-level perspective as the group continues their clean-up task amidst the towering oak trees. A man standing slightly apart in the mid-ground, dressed in a plain grey vest over his uniform, watches the group with his hands clasped behind his back, remaining silent as he observes their progress.
    \newline
    overall soundscape: The crisp crunch of dry leaves underfoot is clearly heard as the volunteers move, followed by the distinct rustle of plastic being gathered and the crinkle of discarded bags being stuffed into the main black trash bag. Soft, ambient forest chirping is audible throughout, with the occasional dull thud of a hand-held plastic item hitting the bottom of the bag, punctuated by the faint, muffled sound of fabric brushing against bark.
    \newline
    non diegetic music: A light, acoustic folk guitar melody with a moderate tempo and bright, plucked strings plays softly in the background, maintaining a consistent, cheerful rhythm that ends with the clip.
\end{enumerate}

\vspace{6pt}
\textbf{Figure 17 -- Case Study.}
\begin{enumerate}[leftmargin=1.2em,itemsep=2pt]
  \item integrated\_multimodal\_description: [Shot 1] Cinematic, wide shot, natural daylight, the camera tracks right alongside a procession of three camels walking across a fine-grained, golden sand dune landscape. The camels are adorned with ornate, woven saddle blankets in vibrant hues of magenta, teal, and saffron. On their backs, three riders in flowing, traditional linen tunics—one in crimson, one in azure, and one in dusty violet—sway rhythmically with the camels' gait. In the blurred background, distant sun-bleached adobe dwellings with flat roofs stand under a clear, pale cerulean sky. Along the right side of the frame, a small group of local bystanders, dressed in neutral-toned cotton robes, stand on a patch of hardened desert floor, watching the camels pass; one child in a white shirt points toward the caravan. The bright, high-noon sunlight creates sharp, dark silhouettes beneath the camels' feet, and the camera maintains a steady, smooth tracking motion throughout the sequence.
    \newline
    overall\_soundscape: The rhythmic, low-frequency thud of heavy camel hooves pressing into soft sand is clearly heard, layered with the soft, persistent rustle of fabric tunics flapping in the light breeze. A faint, ambient murmur of the bystanders talking can be heard in the background, punctuated by the occasional dry crackle of shifting sand grains.
    \newline
    non\_diegetic\_music: N/A

  \item integrated\_multimodal\_description: [Shot 1] Cinematic, a tight close-up shot captures a person’s hands clad in translucent, form-fitting vinyl gloves, holding a long, smooth wooden skewer. The camera maintains a static framing over a professional stainless steel deep fryer filled with dark, shimmering vegetable oil. Several ring-shaped doughnuts, already developing a rich golden-brown color on their submerged surfaces, float amidst lively, hissing bubbles. With precise control, the person uses the tip of the skewer to gently nudge and flip one doughnut, revealing the pale, uncooked side before pushing it back into the sizzling heat. Warm, directional overhead lighting catches the gloss of the frying dough and the texture of the oil, while soft steam shimmers against the darkened, out-of-focus kitchen background.
    \newline
    overall\_soundscape: The dominant sound is the intense, continuous hissing and bubbling of the hot oil, providing a constant bed of ambient noise. This is punctuated by the sharp, rhythmic 'clack' of the wooden skewer lightly tapping against the metal rim and wire mesh of the fryer basket, followed by the soft, liquid 'splosh' as the doughnut settles back into the oil.
    \newline
    non\_diegetic\_music: N/A

  \item integrated\_multimodal\_description: [Shot 1] Cinematic, CU, static shot of a small, cylindrical camping stove constructed from perforated stainless steel mesh. A matte black cast-iron pot sits balanced on the stove's top rim. Bright, orange-yellow flames are visible through the mesh, flickering intensely within the combustion chamber. Wisps of grey, translucent steam curl upward from the edges of the pot lid, catching the dappled, natural morning sunlight filtering through a soft-focus background of dense pine trees and forest floor litter. The stove stands on a bed of dry, brown pine needles. The camera captures the steady vibration of the flames and the slow, rhythmic rise of the steam without any movement, maintaining a tight focus on the thermal interaction between the fire and the vessel.
    \newline
    overall\_soundscape: The crisp, high-pitched crackle of dry wood burning is dominant, accompanied by a low, consistent hiss of escaping steam. Distant ambient forest sounds, including a faint, rhythmic chirp of a bird, provide a natural backdrop that blends with the crackling fire.
    \newline
    non\_diegetic\_music: N/A

  \item integrated\_multimodal\_description: [Shot 1] 3D CG, a medium-full shot captures a fluffy, cream-white polar bear with deep, obsidian-black eyes standing atop a jagged, moss-covered gray rock in the center of a dense, sun-dappled forest. Tall, verdant pine trees with textured bark surround the clearing, while a sparkling, crystalline river flows calmly in the soft-focus background, catching glints of filtered daylight. The camera performs a slow tracking shot as the bear pivots its heavy head to look around the forest, its thick, plush fur rippling with every subtle shift of its muscles. After a brief pause, the bear shifts its weight onto its thick paws and begins to walk deliberately away from the rock toward the dense tree line in the background, its movements fluid and naturally weighted.
    \newline
    overall\_soundscape: The ambient forest soundscape consists of a constant, gentle rustle of leaves in the breeze, accompanied by the distinct, rhythmic babbling of the river in the background. The sound of the bear's heavy paws making contact with the rock is audible, followed by soft, rhythmic thuds against the damp earth as it moves away into the forest.
    \newline
    non\_diegetic\_music: A light, minimal ambient score consisting of delicate, airy flute notes and a steady, low-frequency string drone, creating a serene and naturalistic atmosphere.

  \item integrated\_multimodal\_description: [Shot 1] Cinematic, a low-angle medium close-up, the camera executes a steady Tracking Shot to the right, keeping pace with a tortoise exploring a small enclosure. The tortoise features a prominently domed shell patterned with intricate brown and tan geometric scutes, and its thick, leathery limbs and neck are deeply wrinkled. It occupies the center foreground, moving deliberately across a textured floor of loose, dark dirt scattered with vibrant patches of fresh green grass. In the back right corner of the enclosure, a jagged, layered red rock structure stands out against the earthy tones. Warm, directional overhead lighting bathes the scene, resembling a basking lamp, which highlights the subtle gloss on the tortoise's shell and casts soft shadows behind the red rock. As the camera tracks, the tortoise lumbers forward, lifting its stout, scaled front legs and planting its claws firmly into the soil. The heavy shell gently bends the blades of grass as it pushes through the patches. The tortoise extends its neck, slowly turning its head to the left and then to the right, its small dark eyes blinking as it closely inspects the terrain, fully engaged in its slow, rhythmic exploration of the space.
    \newline
    overall\_soundscape: A quiet, subdued room tone establishes a tranquil atmosphere. In the foreground, the pronounced, rhythmic scuffing and scratching of the tortoise's claws digging into the loose dirt is clearly heard with every slow step. This is accompanied by the continuous, dry rustling of stiff grass blades brushing against the hard keratin of its shell. A subtle, muffled thud registers each time a heavy, scaled foot makes contact with the ground.
    \newline
    non\_diegetic\_music: N/A

  \item integrated\_multimodal\_description: [Shot 1] Cinematic, a medium shot in a dimly lit, high-end 1940s cocktail lounge. A woman (S1) in a vibrant red silk slip dress and a matching wide-brimmed felt hat stands by a polished mahogany bar, one hand resting on the smooth wood surface. Beside her, a man (S2) in a sharp black military-style wool uniform featuring ornate gold-braided stripes on the cuffs stands with a peaked officer’s cap held in his left hand. The camera slowly arcs around them, maintaining focus on their faces as they maintain gentle eye contact. The woman (S1) gracefully takes a seat on a velvet-topped brass bar stool, while the man (S2) places his cap down on the bar. The woman (S1) then leans forward and plants a soft kiss on the man's cheek, causing the man (S2) to look at her and break into a warm, genuine smile. The background features amber-toned backlit glass shelves stocked with crystal decanters and soft golden pendant lighting hanging from the ceiling.
    \newline
    overall\_soundscape: The soft clink of a glass on the bar surface is clearly heard as the man places his cap down, followed by the faint, muffled hum of ambient lounge chatter and the clinking of ice against crystal glassware in the distance. The rhythmic, soft fabric rustle of the woman's silk dress is audible as she shifts to sit on the stool.
    \newline
    non\_diegetic\_music: A slow-tempo, melancholic solo jazz trumpet melody plays softly in the background with a light brush-drum percussion rhythm underneath.

  \item integrated\_multimodal\_description: [Shot 1] Cinematic, a wide shot capturing a bustling stretch of a sun-drenched sandy beach under a clear, bright blue sky. A diverse crowd of people of varying ages, genders, and ethnicities fill the midground, with some individuals in vibrant summer attire—flowered shirts, denim shorts, and sun hats—strolling casually along the water's edge, while others stand in small clusters engaged in conversation. The camera slowly tracks right, moving parallel to the shoreline to reveal more of the group's natural, unscripted interactions. In the background, the vast, shimmering turquoise ocean stretches toward the horizon with gentle, rhythmic white-capped waves rolling onto the light tan sand. The lighting is natural and high-contrast, characteristic of a cloudless, warm midday sun casting soft shadows beneath the beachgoers.
    \newline
    overall\_soundscape: The ambient sound of consistent, rhythmic waves crashing against the sand dominates the audio landscape. This is layered with the low-volume, diffuse murmur of a crowd chatting, punctuated by the faint, distinct sound of bare feet shuffling on sand and the occasional rhythmic splash of water receding from the shoreline.
    \newline
    non\_diegetic\_music: N/A
\end{enumerate}

\vspace{6pt}
\textbf{Figure 18 -- Case Study.}
\begin{enumerate}[leftmargin=1.2em,itemsep=2pt]
  \item integrated\_multimodal\_description: [Shot 1] Cinematic, close-up shot with a slow Push In, focusing on a clear glass bowl resting on a pristine, light oak wooden table. Inside the bowl, thick, bright white, creamy milk forms a smooth base. Arranged meticulously in a circular pattern around the inner rim of the bowl are freshly sliced kiwi fruits; their flesh is a vibrant, translucent bright green, dotted with distinct, small black seeds clustered in the center of each slice. Soft, diffused natural morning daylight streams from the upper left, casting a crisp, bright reflection on the curved glass and catching the metallic gleam of the tableware. A person's right hand, adorned with a simple, polished gold ring on the ring finger, holds a smooth silver spoon and steadily stirs the milk in the center of the bowl. As the silver spoon moves in a rhythmic, continuous circle, the creamy white milk visibly swirls and forms gentle ripples, lapping softly against the stationary green kiwi slices while the camera continues to physically move forward, magnifying the rich, contrasting textures.
    \newline
    overall\_soundscape: The continuous, audible thick, liquid swishing of the creamy milk being stirred dominates the foreground, punctuated by the pronounced, sharp, and resonant clinking of the silver spoon occasionally tapping against the inner edge of the clear glass bowl. A quiet, airy room tone runs smoothly underneath the crisp, close-up physical Foley.
    \newline
    non\_diegetic\_music: N/A

  \item integrated\_multimodal\_description: [Shot 1] Cinematic, a medium shot from a low angle follows a young girl with voluminous curly brown hair as she dances through a sunlit living room. She wears a vibrant pink cotton dress that flutters slightly as she spins. In her small hands, she clutches a sturdy canvas bag featuring bold red and blue geometric patterns and a thick, rigid blue handle. She holds the bag at shoulder height, pivoting it to inspect the weave of the fabric with a joyful expression. The camera tracks her movement across the frame, moving right to reveal a classic brown leather couch in the midground and a plush, cream-colored wool carpet beneath her feet. Soft, natural light streams in from an unseen window to the left, casting gentle highlights on the texture of the bag and her curls. As she skips toward the center of the room, she shifts the bag to her side, swinging it rhythmically while she maintains a bright, focused gaze on the object in her play.
    \newline
    overall\_soundscape: The soft, rhythmic thud of the girl's footsteps on the carpet is heard in the background, accompanied by the distinct, crisp rustle of the sturdy canvas fabric as the bag is handled. A faint, airy swish of the pink dress fabric occurs with each turn, grounding the movement in the quiet, ambient atmosphere of the living room.
    \newline
    non\_diegetic\_music: A playful, lighthearted instrumental track featuring a plucked acoustic guitar and a faint, rhythmic woodblock percussion, maintaining a consistent, cheerful tempo throughout.

  \item integrated\_multimodal\_description: [Shot 1] Cinematic, close-up shot of a tan adult hand in the foreground holding a rough, black-and-white patterned clam. The clam’s textured, jagged surface glistens with fresh water droplets. In the soft-focus background, a calm, grey-blue river flows, bordered by a dense, blurry treeline of deep green pines under an overcast sky. The camera remains in a static shot as the hand slowly and carefully rotates the clam, exposing different angles of its irregular shape and mottled color, while faint daylight catches the moisture on the shell.
    \newline
    overall\_soundscape: The rhythmic, low-frequency sound of calm water lapping against the shore is clearly heard, layered with the subtle, faint rustle of wind through the distant trees.
    \newline
    non\_diegetic\_music: N/A

  \item integrated\_multimodal\_description: [Shot 1] Cinematic, medium shot, the camera tracks the movement of an athletic man (S1) in his 30s with short dark hair, who is steadily rappelling down a craggy, sun-dappled rock face. He wears a sturdy white climbing helmet, a vibrant purple technical shell jacket, black nylon climbing pants, and durable black trekking shoes. A coiled climbing rope is visible secured to his harness at his waist, trailing taut against the stone as his gloved hands grip the textured, lichen-covered granite. In the lush background, out-of-focus deep green foliage and towering pine trees are bathed in dappled natural daylight. As he descends, the camera tilts down to maintain his focus, showing his boots finding purchase on a narrow ledge while he shifts his weight with precision.
    \newline
    overall\_soundscape: The dry, gritty sound of rubber soles scraping against textured stone is heard prominently, accompanied by the distinct metallic clink of a carabiner shifting against the rock. A rhythmic, soft rustle of fabric is audible as the man descends, followed by the faint, ambient sound of wind whistling through the distant tree canopy.
    \newline
    non\_diegetic\_music: A minimalist, rhythmic percussion track features a steady, low-tempo beat played on a wooden block with light, ambient synth chords sustained in the background.

  \item integrated\_multimodal\_description: [Shot 1] Cinematic, medium shot, the camera utilizes a slow push in on an elderly man (S1) with a long, greying beard standing amidst a heavy winter snowfall. The man wears a navy blue wool beanie and a thick, dark-olive canvas winter jacket, his beard and the shoulders of his jacket lightly frosted with clusters of crystalline snowflakes. He cradles a small, short-haired black dog against his chest, both of his gloved hands gently stroking the dog's back. The dog, its black fur dusted with white flecks of snow, leans into the contact, wagging its tail and periodically licking the man’s weathered cheek, prompting the man to offer a soft, rhythmic hum of affection. In the slightly out-of-focus background, the dark wood slats of a weathered fence and the muted, blurry silhouette of a rustic wooden shed are obscured by the thick, swirling curtain of falling snow.
    \newline
    overall\_soundscape: The sound of heavy, muffled snowfall landing on fabric is dominant, accompanied by the distinct, soft rhythmic crunch of boots shifting slightly in packed snow. The dog's low, content whimpering is clearly heard, punctuated by the faint, wet sound of a tongue lapping against skin.
    \newline
    non\_diegetic\_music: A slow, sparse arrangement featuring a solo cello with a deep, resonant tone, maintaining a steady, melancholic tempo that blends into the ambient wind.

  \item integrated\_multimodal\_description: [Shot 1] Cinematic, a medium shot featuring a slow Push In on a modern kitchen interior. In the center, a woman in her late twenties with long brown hair, wearing a vibrant blue dress, stands attentively at a stovetop. Behind her, a large panoramic window reveals a luminous evening cityscape background with clustered, out-of-focus building lights. On the pristine counter in the immediate foreground, a green ceramic bowl, a bright yellow sponge, and a solid white mug sit neatly arranged. Warm, soft light from overhead recessed fixtures directly illuminates the cooking area, while cool blue ambient light drifts in from the city outside. The woman smoothly pours a thin, steady stream of golden oil into a dark metal pan resting on the burner. As the last drops of oil fall, she reaches down and firmly picks up a wrapped stick of butter with her right hand. Simultaneously, her left hand lifts slightly into view, securely gripping a bright red ketchup bottle. She briefly dips her shoulder and tilts her head downward, focusing her gaze intently on the gathered ingredients in front of her.
    \newline
    overall\_soundscape: A steady, low ambient hum of interior ventilation blends with distant, muffled city traffic. In the near foreground, the distinct, resonant trickling splash of viscous oil hitting a solid metallic pan rings out clearly. This liquid sound is immediately followed by a sharp, pronounced crinkling noise of a foil wrapper as the stick of butter is grasped, alongside a subtle, dull plastic creak from the ketchup bottle being tightly gripped.
    \newline
    non\_diegetic\_music: Solo acoustic guitar and a lightly brushed snare drum, playing at a slow, steady tempo with a sparse, repetitive chord progression and no dynamic swell.

  \item integrated\_multimodal\_description: [Shot 1] 3D-animated, medium wide shot with the camera executing a Push In at slow speed. In the center of a rustic wooden barn, a cheerful pink pig character sits atop a bright orange wooden rocking horse. The plump pig, featuring bright eyes and a wide, joyful smile, is dressed in a vibrant blue coat and a rounded pink hat. The barn's interior is detailed with rough-hewn wooden planks; several large wooden barrels and scattered items rest in the dimly lit background, while wisps of yellow straw dot the floor. Warm sunlight filters through gaps in the barn walls, illuminating dust motes in the air and casting soft, golden highlights on the pig and the horse. The pig actively rides the rocking horse, leaning its body back and forth in rhythm with the toy's motion. The curved wooden legs of the orange horse rock up and down continuously on the wooden floorboards. The pig maintains a bright smile, its shoulders dipping and rising happily as the blue coat shifts slightly with the momentum of the rhythmic rocking.
    \newline
    overall\_soundscape: A distinct, rhythmic wooden creaking and a solid clatter sound loudly in the foreground each time the rocking horse tilts back and forth on the floorboards. The subtle rustling of the pig's blue coat is clearly heard during the movement, accompanied by a soft, playful snort.
    \newline
    non\_diegetic\_music: A lighthearted, playful acoustic guitar and xylophone melody, medium tempo, with a bouncy rhythm that perfectly matches the continuous rocking motion.
\end{enumerate}

\vspace{6pt}
\textbf{Prompt Used for Head Selection.}
\begin{enumerate}[leftmargin=1.2em,itemsep=2pt]
  \item A close-up documentary shot of an elderly watchmaker with a thick white beard and deep facial wrinkles, calmly saying a short sentence while looking toward the interviewer. Soft workshop daylight, a static camera, natural room ambience and clear speech.
  \item Two friends in plain sports clothes pass an orange basketball once between them on an outdoor court. A medium wide static shot shows both people and the full ball trajectory. Natural afternoon light, audible bounce and footsteps, no logos or writing.
  \item A still wide shot of a quiet lake at dawn, pale mist drifting over the water and slender reeds swaying gently in the foreground. Soft pink sky reflected in the lake. Gentle water and bird sounds, no people or text.
  \item A wet river otter sits on a mossy rock and rubs its cheeks with both front paws before lowering them. Medium close shot, fixed camera, detailed wet fur and whiskers, a softly flowing stream behind it with natural water sounds.
  \item A fixed close-up shows a tailor threading a needle, with loose red fibers visible in window light.
  \item A freckled woman reads one line aloud in a static portrait lit softly from the side.
  \item A potter presses a pattern into clay, with fingerprints visible along the rim in a fixed close-up.
  \item An overhead shot shows hands folding a paper crane, its sharp creases casting thin shadows.
  \item A baker brushes flour from a loaf, revealing fine crumbs and toasted blisters in a fixed close-up.
  \item A woman in round glasses sits beside a rain-streaked window, with her reflection faintly visible.
  \item Hands slide a brass key into a carved box, with tiny scratches visible around the lock.
  \item An embroiderer pulls blue thread through linen, revealing the weave and each stitch in close-up.
  \item A violin maker tilts a varnished instrument slightly, catching light on the fine wood grain.
  \item A florist trims a single stem in a fixed shot framed by rough leaves and speckled vases.
  \item A cook scores dough once, with the narrow blade and scattered flour visible in a fixed close-up.
  \item A painter mixes two colors on a palette, surrounded by dried ridges of paint.
  \item A barista says a few words as steam rises beside a patterned cup in a static portrait.
  \item A bookbinder pulls thread through a folded page, with rough paper edges visible in close-up.
  \item A man adjusts his knitted scarf, with individual fibers visible near his face.
  \item Fingertips arrange small colored tiles on black cloth, with chipped corners visible from above.
  \item A woman closes one eye while applying makeup, with fine skin texture visible in warm light.
  \item A hand polishes a silver spoon, with small dents catching the light from a kitchen window.
  \item A fixed shot frames chipped enamel bowls and a linen towel on a sunlit wooden shelf.
  \item A woman sketches a lemon, with pencil marks and paper texture visible in soft window light.
  \item A man speaks quietly in a tiled hallway, with patterned glass behind him and the camera still.
  \item Fingertips tie a silk ribbon around a gift, showing the fine weave in a fixed close-up.
  \item A fixed close-up shows worn piano keys and the felt strip between them under warm light.
  \item A cobbler pulls a stitch through worn leather, with scuff marks and waxed thread clearly visible.
  \item Static close-up of a tree frog resting on a wet leaf, with fine pores and clear droplets.
  \item A barn owl holds still and blinks once, revealing layered facial feathers in soft window light.
  \item A tortoise pauses beside a stone, its patterned shell filling the frame as its head turns slightly.
  \item A gray cat rests on a woven blanket, its whiskers catching the light as it breathes.
  \item A chameleon grips a narrow branch, showing tiny scales and a slowly rotating eye in close-up.
  \item Close-up of a moth resting on bark, its patterned wings and fuzzy antennae sharply visible.
  \item A ladybug pauses near a leaf vein, with its glossy shell and speckled surface in focus.
  \item A sea star rests on wet sand, with granular skin and tiny shells visible in a fixed close-up.
  \item A mushroom cluster stands on a fallen log, showing gill texture and glistening moss.
  \item A fixed macro shot shows frost crystals on a fern, with a single droplet trembling at the tip.
  \item A fly rests on a peach, its translucent wings contrasting with the fine fuzz on the fruit.
  \item A close-up shows cracked clay beside a shallow puddle, with tiny pebbles along the edge.
  \item A fixed shot frames a pinecone on snow, with individual scales and ice grains visible.
  \item An empty tide pool reflects clouds, with sharp shells and pebbles visible beneath the surface.
  \item A pink orchid fills the frame, with speckled petals and soft shadows in a static shot.
  \item A cluster of clear bubbles clings to a submerged stone, with tiny reflections in each bubble.
  \item A closed chestnut burr lies on dark soil, its fine spines clearly visible in side light.
  \item A weathered seashell lies on coarse sand, with delicate ridges visible in a static close-up.
  \item A fixed overhead shot shows neatly arranged river stones with distinct stripes and grain patterns.
  \item A cracked porcelain cup rests on linen, with hairline fractures and loose threads visible.
  \item A fixed close-up frames a copper pipe joint, showing patches of green patina and rough solder.
  \item A woven straw basket sits beside a window, its interlaced fibers and curled ends clearly visible.
  \item A stack of sea glass catches soft daylight, with frosted edges and scratches visible in close-up.
  \item A static close-up frames a pine knot, showing growth rings, black resin, and rough wood grain.
  \item A child rolls a yellow ball to another child across a tiled patio in a fixed wide shot.
  \item Two tennis players exchange one shot over a low net, with both players and the ball visible throughout.
  \item Two runners exchange a red relay baton while jogging side by side in a fixed wide shot.
  \item A woman tosses an apple to a friend across a kitchen counter in a static medium-wide shot.
  \item Two skaters glide past each other on a rink, their full paths visible from a fixed rinkside camera.
  \item Two children turn a jump rope while a third jumps twice, all visible in a fixed wide frame.
  \item A shopkeeper slides a paper bag along the counter to a customer in a fixed side view.
  \item A player pushes a red shuffleboard puck across a table, its whole path visible from directly above.
  \item A server sets down a glass of water, then a seated guest pulls it closer in a fixed shot.
  \item Two gardeners lift a potted plant together and carry it a few steps in a fixed wide shot.
  \item A goalkeeper dives sideways to catch a low soccer shot, with the kicker and ball both in frame.
  \item Two children on a seesaw rise and fall in turn, shown from a fixed side angle.
  \item A bowler rolls a blue ball down a short lane, with the release and pins visible in one shot.
  \item Two dancers approach each other and turn once together in a fixed full-body shot.
  \item A dock worker passes a coil of rope to a partner on a small boat in a fixed wide shot.
  \item A librarian pushes a book cart down an aisle while a visitor steps aside, seen from a fixed camera.
  \item A drummer hands a drumstick to a partner, who taps a single beat in a fixed medium shot.
  \item Two players hit a white shuttlecock across a garden net, with its full flight visible in a fixed frame.
  \item A child throws a paper airplane down a hallway and a friend catches it in a fixed wide shot.
  \item Two workers slide a wooden crate between them across a workbench in a fixed side view.
  \item A volleyball player bumps the ball up and a teammate catches it, both visible in a fixed wide shot.
  \item A cyclist coasts between two orange cones and stops beside a friend in a fixed wide shot.
  \item A florist passes a bouquet across a market stall and the customer lifts it, both visible in one shot.
  \item Two friends roll bocce balls one after the other on a short court in a fixed wide shot.
  \item In a fixed wide shot, a fox trots between two fence posts and pauses at the second.
  \item A green parakeet hops across three branches, each landing visible in a fixed medium shot.
  \item A snail crosses a narrow strip of slate, leaving a glistening trail behind it.
  \item A goat steps onto a low rock, briefly balances, then jumps back down in a stationary shot.
  \item A sheepdog guides three sheep through a gate in a wide shot that keeps them all visible.
  \item A duckling climbs a small ramp, slips back a step, then reaches the top.
  \item A goldfish swims a figure eight around two stones in a locked-off view of its tank.
  \item A crab sidesteps from a shell to a rock, pauses, then reverses along the same path.
  \item Two pigeons circle a shallow dish, then trade places as one takes a drink.
  \item A woodpecker climbs a trunk, stops beside a knot, and pecks twice in a fixed shot.
  \item A lizard darts across flat stones and disappears beneath the last one, all in a single wide shot.
  \item A squirrel carries a nut along a fence rail and leaps onto an adjacent post.
  \item A butterfly moves between two flowers and lands on the second, with both flowers visible.
  \item A rabbit makes three short hops across a path, then stops under a shrub.
  \item A row of five dominoes falls from left to right, seen from directly above.
  \item A yellow toy car rolls down a shallow track, rounds a curve, and stops against a foam block.
  \item Two colored marbles roll down separate channels and reach the same tray one after the other.
  \item A small paper boat floats from one end of a gutter to the other in a fixed overhead shot.
  \item A red pendulum swings left and right against a plain wall in a steady frontal shot.
  \item An ice cube slides across a tilted metal tray and knocks a second cube into a bowl.
  \item Three dry leaves drift across a paved courtyard, briefly bunching together before blowing apart.
  \item A spool unwinds along a wooden floor, leaving a straight thread behind it in a fixed wide shot.
  \item Two water droplets slide down a window, merge, and continue downward as one.
  \item A soap bubble drifts past a dark doorway and bursts beside a plant, with the full path visible.
\end{enumerate}

\end{tcolorbox}



{
    \small
\begin{thebibliography}{35}
\providecommand{\natexlab}[1]{#1}
\providecommand{\url}[1]{\texttt{#1}}
\expandafter\ifx\csname urlstyle\endcsname\relax
  \providecommand{\doi}[1]{doi: #1}\else
  \providecommand{\doi}{doi: \begingroup \urlstyle{rm}\Url}\fi

\bibitem[Chen et~al.(2025)Chen, Zhao, Yu, Chu, Chen, et~al.]{chen2025sanavideo}
Junsong Chen, Yuyang Zhao, Jincheng Yu, Ruihang Chu, Junyu Chen, et~al.
\newblock Sana-video: Efficient video generation with block linear diffusion
  transformer.
\newblock \emph{arXiv preprint arXiv:2509.24695}, 2025.

\bibitem[{Echo Team @ Joy Future Academy, JD}(2026)]{joy2026echo}
{Echo Team @ Joy Future Academy, JD}.
\newblock Joyai-echo: Pushing the frontier of long audio-visual generation.
\newblock Technical report, Joy Future Academy, JD, 2026.

\bibitem[Ghafoorian et~al.(2026)Ghafoorian, Korzhenkov, and
  Habibian]{attentionsurgery2026}
Mohsen Ghafoorian, Denis Korzhenkov, and Amirhossein Habibian.
\newblock Attention surgery: An efficient recipe to linearize your video
  diffusion transformer.
\newblock In \emph{Proceedings of the IEEE/CVF Conference on Computer Vision
  and Pattern Recognition}, pages 32915--32925, 2026.

\bibitem[HaCohen et~al.(2024)HaCohen, Chiprut, Brazowski, Shalem, Moshe,
  Richardson, Levin, Shiran, Zabari, Gordon, Panet, Weissbuch, Kulikov,
  Bitterman, Melumian, and Bibi]{hacohen2024ltxvideo}
Yoav HaCohen, Nisan Chiprut, Benny Brazowski, Daniel Shalem, Dudu Moshe, Eitan
  Richardson, Eran Levin, Guy Shiran, Nir Zabari, Ori Gordon, Poriya Panet,
  Sapir Weissbuch, Victor Kulikov, Yaki Bitterman, Zeev Melumian, and Ofir
  Bibi.
\newblock {LTX-Video}: Realtime video latent diffusion.
\newblock \emph{arXiv preprint arXiv:2501.00103}, 2024.

\bibitem[Han et~al.(2026)Han, Yang, Mei, Hu, Jiang, and Qi]{han2026veda}
Shihao Han, Hao Yang, Xiaofeng Mei, Xinting Hu, Yi Jiang, and Xiaojuan Qi.
\newblock Veda: Scalable video diffusion via distilled sparse attention.
\newblock In \emph{Proceedings of the 43rd International Conference on Machine
  Learning}, pages 40189--40205. PMLR, 2026.

\bibitem[Hassani et~al.(2023)Hassani, Walton, Li, Li, and
  Shi]{hassani2023neighborhood}
Ali Hassani, Steven Walton, Jiachen Li, Shen Li, and Humphrey Shi.
\newblock Neighborhood attention transformer.
\newblock In \emph{Proceedings of the IEEE/CVF Conference on Computer Vision
  and Pattern Recognition}, pages 6185--6194, 2023.

\bibitem[Hong et~al.(2022)Hong, Ding, Zheng, Liu, and Tang]{hong2022cogvideo}
Wenyi Hong, Ming Ding, Wendi Zheng, Xinghan Liu, and Jie Tang.
\newblock Cogvideo: Large-scale pretraining for text-to-video generation via
  transformers.
\newblock \emph{arXiv preprint arXiv:2205.15868}, 2022.

\bibitem[Huang et~al.(2024)Huang, He, Yu, Zhang, Si, Jiang, Zhang, Wu, Jin,
  Chanpaisit, Wang, Chen, Wang, Lin, Qiao, and Liu]{huang2024vbench}
Ziqi Huang, Yinan He, Jiashuo Yu, Fan Zhang, Chenyang Si, Yuming Jiang, Yuanhan
  Zhang, Tianxing Wu, Qingyang Jin, Nattapol Chanpaisit, Yaohui Wang, Xinyuan
  Chen, Limin Wang, Dahua Lin, Yu Qiao, and Ziwei Liu.
\newblock {VBench}: Comprehensive benchmark suite for video generative models.
\newblock In \emph{Proceedings of the IEEE/CVF Conference on Computer Vision
  and Pattern Recognition}, pages 21807--21818, 2024.

\bibitem[Kong et~al.(2024)Kong, Tian, Zhang, Min, Dai,
  et~al.]{kong2024hunyuanvideo}
Weijie Kong, Qi Tian, Zijian Zhang, Rox Min, Zuozhuo Dai, et~al.
\newblock Hunyuanvideo: A systematic framework for large video generative
  models.
\newblock \emph{arXiv preprint arXiv:2412.03603}, 2024.

\bibitem[Li et~al.(2025)Li, Li, Cai, Xi, Yang, Lin, Zhang, Yang, Hu, Peng,
  Agrawala, Stoica, Keutzer, and Han]{li2025radial}
Xingyang Li, Muyang Li, Tianle Cai, Haocheng Xi, Shuo Yang, Yujun Lin, Lvmin
  Zhang, Songlin Yang, Jinbo Hu, Kelly Peng, Maneesh Agrawala, Ion Stoica, Kurt
  Keutzer, and Song Han.
\newblock Radial attention: {$\mathcal{O}(n\log n)$} sparse attention with
  energy decay for long video generation.
\newblock \emph{arXiv preprint arXiv:2506.19852}, 2025.

\bibitem[Li et~al.(2026)Li, Yu, Chen, Li, Xue, Liu, Luo, Han, and
  Xie]{li2026solh3}
Yitong Li, Jincheng Yu, Junsong Chen, Haopeng Li, Shuchen Xue, Haozhe Liu, Ping
  Luo, Song Han, and Enze Xie.
\newblock Sol-h3: Recursive self-improvement for minimax-h3 inference
  acceleration on sol-engine across cloud and edge.
\newblock \emph{arXiv preprint arXiv:2609.35110}, 2026.

\bibitem[Liu et~al.(2021)Liu, Lin, Cao, Hu, Wei, Zhang, Lin, and
  Guo]{liu2021swin}
Ze Liu, Yutong Lin, Yue Cao, Han Hu, Yixuan Wei, Zheng Zhang, Stephen Lin, and
  Baining Guo.
\newblock Swin transformer: Hierarchical vision transformer using shifted
  windows.
\newblock In \emph{Proceedings of the IEEE/CVF International Conference on
  Computer Vision}, pages 10012--10022, 2021.

\bibitem[{Meituan LongCat Team} et~al.(2025){Meituan LongCat Team}, Cai, Huang,
  Kang, Li, et~al.]{longcat2025}
{Meituan LongCat Team}, Xunliang Cai, Qilong Huang, Zhuoliang Kang, Hongyu Li,
  et~al.
\newblock Longcat-video technical report.
\newblock \emph{arXiv preprint arXiv:2510.22200}, 2025.

\bibitem[Meng et~al.(2025)Meng, Luo, Li, Jiang, and Zhang]{meng2025polaformer}
Weikang Meng, Yadan Luo, Xin Li, Dongmei Jiang, and Zheng Zhang.
\newblock {PolaFormer}: Polarity-aware linear attention for vision
  transformers.
\newblock In \emph{The Thirteenth International Conference on Learning
  Representations}, 2025.

\bibitem[{MiniMax AI}(2026)]{minimax2026h3}
{MiniMax AI}.
\newblock {MiniMax-H3}: A 33b audio-video generation model, 2026.
\newblock Model release.

\bibitem[{NVIDIA}(2026)]{nvidia2026cosmos3}
{NVIDIA}.
\newblock Cosmos 3: Omnimodal world models for physical {AI}.
\newblock \emph{arXiv preprint arXiv:2606.02800}, 2026.

\bibitem[Ravi et~al.(2024)Ravi, Gabeur, Hu, Hu, Ryali, Ma, Khedr, R{\"a}dle,
  Rolland, Gustafson, Mintun, Pan, Alwala, Carion, Wu, Girshick, Doll{\'a}r,
  and Feichtenhofer]{ravi2024sam2}
Nikhila Ravi, Valentin Gabeur, Yuan-Ting Hu, Ronghang Hu, Chaitanya Ryali,
  Tengyu Ma, Haitham Khedr, Roman R{\"a}dle, Chloe Rolland, Laura Gustafson,
  Eric Mintun, Junting Pan, Kalyan~Vasudev Alwala, Nicolas Carion, Chao-Yuan
  Wu, Ross Girshick, Piotr Doll{\'a}r, and Christoph Feichtenhofer.
\newblock Sam 2: Segment anything in images and videos.
\newblock \emph{arXiv preprint arXiv:2408.00714}, 2024.

\bibitem[{Team Wan} et~al.(2025){Team Wan}, Wang, Ai, Wen, Mao,
  et~al.]{wan2025wan}
{Team Wan}, Ang Wang, Baole Ai, Bin Wen, Chaojie Mao, et~al.
\newblock Wan: Open and advanced large-scale video generative models.
\newblock \emph{arXiv preprint arXiv:2503.20314}, 2025.

\bibitem[Wu et~al.(2025{\natexlab{a}})Wu, Zou, Li, Huang, Yang,
  et~al.]{wu2025hunyuanvideo15}
Bing Wu, Chang Zou, Changlin Li, Duojun Huang, Fang Yang, et~al.
\newblock Hunyuanvideo 1.5 technical report.
\newblock \emph{arXiv preprint arXiv:2511.18870}, 2025{\natexlab{a}}.

\bibitem[Wu et~al.(2026{\natexlab{a}})Wu, Cheng, He, and
  Liu]{wu2026vibeultrahighresolutionvideosynthesis}
Yunfeng Wu, Hongying Cheng, Zihao He, and Songhua Liu.
\newblock ViBe: Ultra-high-resolution video synthesis born from pure images.
\newblock In \emph{Computer Vision -- ECCV 2026}, pages 337--353. Springer, 2026.
\newblock DOI: \url{https://doi.org/10.1007/978-3-032-37167-6_19}.

\bibitem[Wu et~al.(2026{\natexlab{b}})Wu, Song, Tan, He, and
  Liu]{wu2025freeswimrevisitingslidingwindowattention}
Yunfeng Wu, Jiayi Song, Zhenxiong Tan, Zihao He, and Songhua Liu.
\newblock FreeSwim: Revisiting sliding-window attention mechanisms for
  training-free ultra-high-resolution video generation.
\newblock In \emph{Computer Vision -- ECCV 2026}, pages 76--93. Springer, 2026.
\newblock DOI: \url{https://doi.org/10.1007/978-3-032-37602-2_5}.

\bibitem[Xi et~al.(2025{\natexlab{a}})Xi, Yang, Zhao, Xu, Li, Li, Lin, Cai,
  Zhang, Li, Chen, Stoica, Keutzer, and Han]{svg2025}
Haocheng Xi, Shuo Yang, Yilong Zhao, Chenfeng Xu, Muyang Li, Xiuyu Li, Yujun
  Lin, Han Cai, Jintao Zhang, Dacheng Li, Jianfei Chen, Ion Stoica, Kurt
  Keutzer, and Song Han.
\newblock Sparse video-gen: Accelerating video diffusion transformers with
  spatial-temporal sparsity.
\newblock In \emph{Proceedings of the 42nd International Conference on Machine
  Learning}, pages 68208--68224. PMLR, 2025{\natexlab{a}}.

\bibitem[Xi et~al.(2025{\natexlab{b}})Xi, Yang, Zhao, Xu, Li, Li, Lin, Cai,
  Zhang, Li, et~al.]{xi2025sparsevideogen}
Haocheng Xi, Shuo Yang, Yilong Zhao, Chenfeng Xu, Muyang Li, Xiuyu Li, Yujun
  Lin, Han Cai, Jintao Zhang, Dacheng Li, et~al.
\newblock Sparse videogen: Accelerating video diffusion transformers with
  spatial-temporal sparsity.
\newblock \emph{arXiv preprint arXiv:2502.01776}, 2025{\natexlab{b}}.

\bibitem[Xi et~al.(2026)Xi, Xie, Zhao, Zhang, Liu, Creavin, Keutzer, Li, Lv,
  Xu, and Feng]{xi2026videodeltanet}
Haocheng Xi, Yiming Xie, Hexu Zhao, Yiwen Zhang, Michael Liu, Thomas Creavin,
  Kurt Keutzer, Xiuyu Li, Zhaoyang Lv, Chenfeng Xu, and Haiwen Feng.
\newblock Video deltanet: A video-native hybrid attention for livestream video
  generation.
\newblock \emph{arXiv preprint arXiv:2609.20744}, 2026.

\bibitem[Xie et~al.(2025)Xie, Chen, Chen, Cai, Tang, Lin, Zhang, Li, Zhu, Lu,
  and Han]{xie2025sana}
Enze Xie, Junsong Chen, Junyu Chen, Han Cai, Haotian Tang, Yujun Lin, Zhekai
  Zhang, Muyang Li, Ligeng Zhu, Yao Lu, and Song Han.
\newblock {SANA}: Efficient high-resolution text-to-image synthesis with linear
  diffusion transformers.
\newblock In \emph{International Conference on Learning Representations}, 2025.

\bibitem[Yang et~al.(2025{\natexlab{a}})Yang, Xi, Zhao, Li, Zhang, Cai, Lin,
  Li, Xu, Peng, Chen, Han, Keutzer, and Stoica]{yang2025svg2}
Shuo Yang, Haocheng Xi, Yilong Zhao, Muyang Li, Jintao Zhang, Han Cai, Yujun
  Lin, Xiuyu Li, Chenfeng Xu, Kelly Peng, Jianfei Chen, Song Han, Kurt Keutzer,
  and Ion Stoica.
\newblock Sparse videogen2: Accelerate video generation with sparse attention
  via semantic-aware permutation.
\newblock In \emph{Advances in Neural Information Processing Systems},
  2025{\natexlab{a}}.

\bibitem[Yang et~al.(2025{\natexlab{b}})Yang, Teng, Zheng, Ding, Huang,
  et~al.]{yang2025cogvideox}
Zhuoyi Yang, Jiayan Teng, Wendi Zheng, Ming Ding, Shiyu Huang, et~al.
\newblock Cogvideox: Text-to-video diffusion models with an expert transformer.
\newblock In \emph{International Conference on Learning Representations},
  2025{\natexlab{b}}.

\bibitem[Zhang et~al.(2025{\natexlab{a}})Zhang, Xiang, Huang, Wei, Xi, Zhu, and
  Chen]{zhang2025spargeattn}
Jintao Zhang, Chendong Xiang, Haofeng Huang, Jia Wei, Haocheng Xi, Jun Zhu, and
  Jianfei Chen.
\newblock {SpargeAttention}: Accurate and training-free sparse attention
  accelerating any model inference.
\newblock In \emph{Proceedings of the 42nd International Conference on Machine
  Learning}, pages 76397--76413, 2025{\natexlab{a}}.

\bibitem[Zhang et~al.(2026{\natexlab{a}})Zhang, Wang, Jiang, Yang, Zheng, Xi,
  Wang, Zhu, Zhao, Stoica, Gonzalez, Chen, and Zhu]{zhang2025sla}
Jintao Zhang, Haoxu Wang, Kai Jiang, Shuo Yang, Kaiwen Zheng, Haocheng Xi,
  Ziteng Wang, Hongzhou Zhu, Min Zhao, Ion Stoica, Joseph~E. Gonzalez, Jianfei
  Chen, and Jun Zhu.
\newblock {SLA}: Beyond sparsity in diffusion transformers via fine-tunable
  sparse-linear attention.
\newblock In \emph{International Conference on Learning Representations},
  2026{\natexlab{a}}.

\bibitem[Zhang et~al.(2026{\natexlab{b}})Zhang, Wang, Jiang, Zheng, Jiang,
  Stoica, Chen, Zhu, and Gonzalez]{zhang2026sla2}
Jintao Zhang, Haoxu Wang, Kai Jiang, Kaiwen Zheng, Youhe Jiang, Ion Stoica,
  Jianfei Chen, Jun Zhu, and Joseph~E. Gonzalez.
\newblock {SLA2}: Sparse-linear attention with learnable routing and
  quantization-aware training.
\newblock \emph{arXiv preprint arXiv:2602.12675}, 2026{\natexlab{b}}.

\bibitem[Zhang et~al.(2025{\natexlab{b}})Zhang, Chen, Huang, Lin, Liu, Stoica,
  Xing, and Zhang]{zhang2025vsa}
Peiyuan Zhang, Yongqi Chen, Haofeng Huang, Will Lin, Zhengzhong Liu, Ion
  Stoica, Eric~P. Xing, and Hao Zhang.
\newblock Faster video diffusion with trainable sparse attention.
\newblock \emph{arXiv preprint arXiv:2505.13389}, 2025{\natexlab{b}}.

\bibitem[Zhang et~al.(2025{\natexlab{c}})Zhang, Chen, Huang, Lin, Liu, Stoica,
  Xing, and Zhang]{vsa2025}
Peiyuan Zhang, Yongqi Chen, Haofeng Huang, Will Lin, Zhengzhong Liu, Ion
  Stoica, Eric~P. Xing, and Hao~Helen Zhang.
\newblock Faster video diffusion with trainable sparse attention.
\newblock In \emph{Advances in Neural Information Processing Systems},
  2025{\natexlab{c}}.

\bibitem[Zhang et~al.(2025{\natexlab{d}})Zhang, Chen, Su, Ding, Stoica, Liu,
  and Zhang]{zhang2025sta}
Peiyuan Zhang, Yongqi Chen, Runlong Su, Hangliang Ding, Ion Stoica, Zhengzhong
  Liu, and Hao Zhang.
\newblock Fast video generation with sliding tile attention.
\newblock In \emph{Proceedings of the 42nd International Conference on Machine
  Learning}, pages 74714--74731. PMLR, 2025{\natexlab{d}}.

\bibitem[Zheng et~al.(2026)Zheng, Lu, Xia, and Wan]{zheng2026hilberta}
Shaoyi Zheng, Wenbo Lu, Yuxuan Xia, and Shenji Wan.
\newblock {HilbertA}: Hilbert-curve--aligned sparse attention for {2D}
  structured data.
\newblock In \emph{Proceedings of the 43rd International Conference on Machine
  Learning}, pages 163439--163462. PMLR, 2026.

\bibitem[Zheng et~al.(2025)Zheng, Peng, Lou, Shen, Young,
  et~al.]{zheng2025opensora2}
Zangwei Zheng, Xiangyu Peng, Yuxuan Lou, Chenhui Shen, Tom Young, et~al.
\newblock {Open-Sora 2.0}: Training a commercial-level video generation model
  in {\$}200k.
\newblock \emph{arXiv preprint arXiv:2503.09642}, 2025.

\end{thebibliography}
}
\end{document}